\documentclass{article}
\usepackage{iclr2027_conference,times}
\iclrfinalcopy

\usepackage{amsmath,amsfonts,bm}

\def\eqref#1{Eq.~\ref{#1}}
\def\Eqref#1{Eq.~\ref{#1}}

\def\1{\bm{1}}

\DeclareMathAlphabet{\mathsfit}{\encodingdefault}{\sfdefault}{m}{sl}
\SetMathAlphabet{\mathsfit}{bold}{\encodingdefault}{\sfdefault}{bx}{n}

\usepackage{xcolor}
\usepackage{hyperref,url,booktabs,amsmath,amssymb,amsthm,graphicx,wrapfig}
\hypersetup{hidelinks}
\usepackage{array}%
\usepackage[ruled,vlined]{algorithm2e}
\usepackage[font=small,skip=4pt]{caption}

\newcommand{\revision}[1]{#1}

\newtheorem{theorem}{Theorem}
\newtheorem{proposition}{Proposition}
\newtheorem{corollary}{Corollary}
\newtheorem{remark}{Remark}

\title{Whether to Distill Across Modalities:\\ An Exact Gain Identity and a Decision Rule}
\author{
  Dae Ung Jo\\
  Kyungpook National University\\
  \texttt{daeung.jo@knu.ac.kr}
  \And
  Daeho Um\thanks{Corresponding author.}\\
  University of Seoul\\
  \texttt{daehoum@uos.ac.kr}
}

\AtBeginDocument{\addtocontents{toc}{\protect\setcounter{tocdepth}{-1}}}
\begin{document}
\maketitle

\begin{abstract}
Cross-modal knowledge distillation trains a student in one modality using a teacher in another, but teacher accuracy alone does not determine whether distillation helps. Although mixing teacher outputs with labels can reduce the effect of noise in the training labels, teacher outputs may also introduce variation unexplained by the student's input and alter the student's bias.
To characterize this trade-off, we derive an exact gain identity for students with a fixed linear solution map under squared loss. The gain over supervised training on labels alone is quadratic in the mixing weight, and we identify conditions under which six scalars determine the gain curve and optimal weight.
We further prove that criteria which ignore the student's labels do not determine whether distillation is beneficial.
We therefore develop a gain estimator that reuses the student's existing labeled data together with unlabeled pairs to decide whether and how much to distill, without additional labels or a validation sweep.
Experiments on six real-world multi-modal datasets show that existing distillation methods can degrade student performance, whereas our gain-based rule reduces that degradation and, in our main policy comparison, improves on supervised training on average.
Our code is available at \textcolor{magenta}{\url{https://github.com/dwjo/whether-to-distill}}.
\end{abstract}

\section{Introduction}
\label{sec:intro}

Cross-modal knowledge distillation (CMKD) trains a student in one modality using a teacher in another, while requiring only the student modality at inference~\citep{gupta2016}.
We consider mixing labels with teacher outputs~\citep{hinton2015}, where $\lambda\in[0,1]$ controls the teacher's contribution and $\lambda=0$ gives supervised training on labels alone.
Although teacher accuracy provides a natural guide to teacher selection, a more accurate teacher need not produce a better student~\citep{cho2019,mirzadeh2020,xue2023}.
Moreover, an unsuitable mixing weight $\lambda$ can make the student worse than supervised training.
Prior studies have examined when cross-modal transfer is beneficial~\citep{cch2025,kwon2026}.
We characterize the gain as a function of $\lambda$ and identify the information needed to decide whether and how much to distill.

A key difficulty is that the teacher and student can rely on different information.
For example, a video teacher may use visual cues that improve prediction but cannot be recovered by an audio student.
Although mixing teacher outputs with labels can reduce the effect of noise in the labels~\citep{menon2021}, teacher outputs may also introduce variation unexplained by the student's input.
Moreover, the systematic discrepancy between labels and teacher outputs within the student's own view can either offset or amplify the bias already present under supervised training.
Consequently, teacher accuracy alone is insufficient to assess the benefit of CMKD.

To characterize these effects, we derive an exact gain identity for students with a fixed linear solution map under squared loss, expressing the reduction in population risk relative to supervised training as a quadratic in $\lambda$.
We identify conditions under which six scalars determine the gain curve and optimal weight $\lambda^{*}$ (Propositions~\ref{prop:cond} and~\ref{prop:suff}).
We further show that the teacher's risk and the label noise do not determine whether CMKD is beneficial (Theorem~\ref{thm:lower}).
Even a \emph{label-blind} criterion, which may use everything except the labels, cannot determine it (Theorem~\ref{thm:lower2}).

We therefore develop a gain estimator that reuses the student's existing labeled data together with unlabeled pairs in which both modalities are observed.
The resulting rule selects $\lambda$ while accounting for estimation uncertainty and returns $\lambda=0$ when no improvement is predicted.
The procedure requires no additional labels and no validation sweep.

We evaluate the analysis and decision rule on six real-world multi-modal datasets.
The experiments support the gain analysis and show that fixed $\lambda$ values and existing distillation methods can degrade student performance.
In the main policy comparison, our rule reduces degradation from distillation with a fixed $\lambda$ and yields positive average gains over supervised training.
The gain-based decision also reduces performance degradation when applied to the evaluated distillation objectives.

Our contributions are summarized as follows.
\begin{enumerate}
    \item We derive an exact gain identity and a six-scalar characterization of the gain curve and optimal weight under explicit conditions. We extend the analysis to smooth losses through a local quadratic surrogate.
    \item We prove two impossibility results: the teacher's risk and the label noise do not determine whether CMKD is beneficial, and a label-blind criterion cannot determine it.
    \item We develop a gain-based decision rule requiring no additional labels or validation sweep and evaluate the rule on six multi-modal datasets.
\end{enumerate}

\section{Related Work}
\label{sec:related}

\paragraph{Statistical perspectives.}
Teacher accuracy and fidelity do not fully explain student generalization~\citep{cho2019,mirzadeh2020,stanton2021}.
\citet{menon2021} study class-probability estimation and bias--variance trade-offs, while \citet{dao2021} develop cross-fitting and loss correction through semiparametric inference.
Their fixed teachers have no output variation given the shared input, whereas our gain identity includes teacher-output variation unexplained by the student's input, its covariance with label noise, and changes in student bias.
\revision{\citet{das2023understanding} and \citet{borup2021even} analyze self-distillation in ridge and kernel ridge regression, respectively, and derive a closed-form weight between labels and teacher outputs.
Their teachers share the student's input and vary only through the student's own labels.}
\citet{safaryan2023} derive a closed-form weight minimizing a term controlling the SGD convergence neighborhood, while PPI++ tunes a correction weight to minimize the asymptotic variance of statistical estimates~\citep{angelopoulos2023}.
Our exact gain identity instead targets the fitted student's population risk under squared loss with a fixed linear solution map.

\vspace{-3mm}
\paragraph{Distillation objectives.}
Methods match intermediate features~\citep{romero2015,tian2020} or modify output matching and weighting~\citep{zhao2022,huang2022,li2023,sun2024,zhou2021}.
WTTM uses sample-adaptive matching of transformed teacher outputs~\citep{zheng2024}, while PLD incorporates labels into a ranking objective~\citep{bassam2025}.
Selective CMKD also limits unreliable transfer using uncertainty or reliability estimates~\citep{ding2026,hou2026}, or the teacher's probability of the true label when the modalities are unpaired~\citep{tran2026cross}.
Our rule sets the mixing weight from the estimated gain rather than introducing another matching objective.

\vspace{-3mm}
\paragraph{Teacher selection and transfer criteria.}
The modality focusing hypothesis emphasizes task-relevant teacher information shared across modalities~\citep{xue2023}, while NTDH examines teacher--student disagreement on non-target classes~\citep{ntdh2024}.
CCH compares teacher--student and student--label mutual information to analyze when CMKD helps in a Gaussian asymptotic setting~\citep{cch2025}.
Teacher-ranking methods use logit ratios~\citep{ratio2026} or gradient-based scores~\citep{panigrahi2026}.
Teacher quality is also studied in adversarial distillation~\citep{lee2026}, language-model pretraining~\citep{lu2026}, and reasoning distillation~\citep{yang2026}.
We adapt ranking scores to distill-or-not decisions and score a gradient-covariance proxy in GRACE's spirit rather than GRACE itself (Section~\ref{sec:exp-criteria} and Appendix~\ref{app:setup}).

\vspace{-3mm}
\paragraph{Privileged information and cross-modal transfer.}
Learning with privileged information uses training-only inputs~\citep{vapnik2009,lopezpaz2016}, while CMKD transfers supervision through paired modalities~\citep{gupta2016}.
Recent methods construct surrogate targets~\citep{xia2024} or jointly train teachers and students~\citep{shi2026}.
Closer to our setting, \citet{kwon2026} analyze when conditional-mean transfer from unlabeled pairs and residual correction with target labels improve prediction.
For cross-modal fine-tuning, \citet{tran2026rethinking} explain negative transfer with a bound on the target error.

We do not claim conditional-mean projection, cross-fitting, or label-based correction as new~\citep{dao2021,angelopoulos2023,kwon2026}.
The weight-selection results above choose a weight to minimize a stated quantity, and the nearest analyses of cross-modal transfer give conditions under which it helps, asymptotically \citep{cch2025} or for the conditional-mean transfer above.
Selective objectives and error bounds~\citep{ding2026,hou2026,tran2026cross,tran2026rethinking} reduce harmful transfer during training, whereas our rule decides before training whether the student gains from the teacher at all.
Our focus is the information needed to make that choice.
We characterize the gain for a fitted student, establish which information cannot determine whether CMKD is beneficial, and develop an estimator using the student's existing labels.

\section{The Distillation Gain Identity}
\label{sec:identity}

\paragraph{Training data and student.}
Over $n$ training samples observed in both modalities, let $X^{b}\in\mathbb{R}^{n\times d}$ collect the student's inputs and let $X^{a}$ collect the teacher's inputs.
Write $y,t\in\mathbb{R}^{n}$ for the labels and the teacher's outputs, each teacher output computed from its row of $X^{a}$.
The student has a linear solution map
\[
    \hat\theta_{\lambda}=L\big((1-\lambda)y+\lambda t\big),
    \qquad L\in\mathbb{R}^{d\times n},
    \qquad \lambda\in[0,1],
\]
with $L$ depending on $X^{b}$ but not on $y$, $t$ or $\lambda$, as in ridge regression with a fixed penalty.
At $\lambda=0$ the student is trained on labels alone and at $\lambda=1$ on teacher outputs alone.
\revision{Appendix~\ref{app:notation} lists the notation.}

\paragraph{Conditional means and residuals.}
Let $h=y-t$ be the label--teacher difference, so that $\hat\theta_{\lambda}=L(y-\lambda h)$.
We hold $X^{b}$ and the teacher fixed, which also fixes $L$.
Expectations are then over $y$ and $t$.
Here $t$ is random despite the fixed teacher, because it depends on $X^{a}$, which $X^{b}$ does not determine.
Split $y$ and $h$ into their means and residuals, $y=m_y+u_y$ and $h=m_h+u_h$ with $m_y=\mathbb{E}[y]$ and $m_h=\mathbb{E}[h]$.
The second moments are $\Omega_{yy}=\mathbb{E}[u_yu_y^{\top}]$, $\Omega_{hh}=\mathbb{E}[u_hu_h^{\top}]$ and $\Omega_{yh}=\mathbb{E}[u_yu_h^{\top}]$.
We assume only that these moments are finite, and allow $u_y$ and $u_h$ to be correlated.

\paragraph{Population risk and gain.}
For a test pair $(x_0^{b},y_0)$, let $\mathcal{R}(\theta)=\mathbb{E}[(y_0-(x_0^{b})^{\top}\theta)^{2}]$ be the risk of the linear predictor $\theta$, averaged over the test pair.
Let $\theta^{*}$ be the best linear predictor minimizing $\mathcal{R}$.
The expected risk of the fitted student $\hat\theta_{\lambda}$ and its gain over supervised training ($\lambda=0$) are
\[
    R(\lambda)=\mathbb{E}\big[\mathcal{R}(\hat\theta_{\lambda})\big],
    \qquad G(\lambda)=R(0)-R(\lambda),
\]
where the expectation runs over $y$ and $t$, on which $\hat\theta_{\lambda}$ depends.
A positive gain means that distillation improves on the supervised baseline.
Let $\Sigma=\mathbb{E}[x_0^{b}(x_0^{b})^{\top}]$ be the test-input second moment and write $\|\cdot\|_{\Sigma}$ for the norm it induces.
The supervised student has mean $Lm_y$, so let $b=Lm_y-\theta^{*}$ be its bias, and write $K=L^{\top}\Sigma L$.
Excess risk is a squared distance, $\mathcal{R}(\theta)-\mathcal{R}(\theta^{*})=\|\theta-\theta^{*}\|_{\Sigma}^{2}$, so $R(\lambda)=\mathcal{R}(\theta^{*})+\mathbb{E}\|\hat\theta_{\lambda}-\theta^{*}\|_{\Sigma}^{2}$ and $\mathcal{R}(\theta^{*})$ cancels in $G$ (Appendix~\ref{app:proofs}).

\begin{proposition}[The gain in matrix form]
\label{prop:cond}
The supervised excess risk $R_0$ and the gain $G(\lambda)$ are
\begin{gather}
R_0=R(0)-\mathcal{R}(\theta^{*})=b^{\top}\Sigma b+\operatorname{tr}(K\Omega_{yy}),\\
G(\lambda)=2\lambda A-\lambda^{2}D,\label{eq:gain}\\
A=b^{\top}\Sigma Lm_h+\operatorname{tr}(K\Omega_{yh}),\qquad
D=m_h^{\top}Km_h+\operatorname{tr}(K\Omega_{hh})\geq0 .
\end{gather}
Cauchy--Schwarz gives $A^{2}\le R_0D$, so $D=0$ forces
$A=0$ and every weight has zero gain, in which case we select $\lambda^{*}=0$.
For $D>0$ the optimal weight on $[0,1]$ is $\lambda^{*}=[A/D]_{[0,1]}$.
\end{proposition}

Appendix~\ref{app:proofs} gives the proof.
The identity is exact rather than a local approximation, so $\lambda^{*}$ is exactly the clipped ratio of $A$ to $D$.
It also holds coordinatewise for multiple outputs, with a single shared weight determined by the summed $A$ and $D$.

The mean discrepancy is $m_h=m_y-q$, where $q=\mathbb{E}[t\mid X^{b}]$ is the teacher's output projected onto the student's view.
Write $u_t=t-q$ for the part of the teacher's output that $X^{b}$ does not explain, so that $u_h=u_y-u_t$.
Suppose the residuals are uncorrelated across samples, with the same moments in each sample $i$, $\sigma_y^{2}=\operatorname{Var}(u_{y,i})$, $\sigma_t^{2}=\operatorname{Var}(u_{t,i})$ and $\sigma_{yt}=\operatorname{Cov}(u_{y,i},u_{t,i})$.
Then $\Omega_{yy}=\sigma_y^{2}I$ and, since $u_h=u_y-u_t$, $\Omega_{yh}=(\sigma_y^{2}-\sigma_{yt})I$ and $\Omega_{hh}=(\sigma_y^{2}-2\sigma_{yt}+\sigma_t^{2})I$.
Let $T=\operatorname{tr}(K)$ and let $\psi=Lm_h$ be the mean discrepancy filtered through the learner $L$, giving
\begin{equation}
\begin{gathered}
 A=T(\sigma_y^{2}-\sigma_{yt})+\beta,\qquad
 D=T(\sigma_y^{2}-2\sigma_{yt}+\sigma_t^{2})+\delta,\\
 \beta=b^{\top}\Sigma\psi,\qquad \delta=\psi^{\top}\Sigma\psi .
\end{gathered}
 \label{eq:kd}
\end{equation}
\revision{%
\paragraph{Interpretation in terms of knowledge transfer.}
Distillation helps when the teacher's outputs reduce the noise in the student's targets or offset the student's bias, and it hurts when they carry information the student cannot observe or errors the student learns.
\Eqref{eq:kd} separates these effects.
The label residual $u_y$ is the part of the label that the student's input cannot predict.
Distillation reduces this noise and thus raises the gain through $\sigma_y^{2}$.
The teacher residual $u_t$ comes from the teacher's modality, which the student does not observe, and acts as noise for the student.
As a result, $\sigma_t^{2}$ lowers the gain.
The covariance $\sigma_{yt}$ lowers it further when the teacher repeats the label residual.
The student learns the discrepancy $\psi$ as a systematic error, which lowers the gain through $\delta$.
Its alignment $\beta$ with the student's own bias raises the gain when this error offsets that bias and lowers the gain when it enlarges that bias.
Section~\ref{sec:exp-noise} and Appendices~\ref{app:noise} and~\ref{app:teachernoise} test the effects of the label residual, the teacher residual and the systematic error in controlled experiments.
}
\begin{corollary}[Conditions for a beneficial weight]
\label{cor:sign}
Under the conditions of Proposition~\ref{prop:cond}, let $D>0$.
By \eqref{eq:gain}, a beneficial weight $\lambda$ exists exactly when $A>0$, while a given $\lambda>0$ is beneficial exactly when $2A>\lambda D$.
\end{corollary}

\begin{remark}[The normalized gain]
\label{prop:asym}
Let $D>0$, $\lambda^{*}=A/D\in(0,1]$ and let $z=\lambda/\lambda^{*}$ be the normalized weight.
Rearranging \eqref{eq:gain} gives the normalized gain $G(\lambda)/G(\lambda^{*})=2z-z^{2}$.
\end{remark}

\begin{proposition}[A six-scalar characterization of the gain]
\label{prop:suff}
Under the conditions of Proposition~\ref{prop:cond} and the per-sample moment
conditions for \eqref{eq:kd}, the six scalars $(T,\sigma_y^{2},\sigma_{yt},\sigma_t^{2},\beta,\delta)$
determine the gain curve $G$ and the optimal weight $\lambda^{*}$, taking $\lambda^{*}=0$ at $D=0$.
That is, problems that share all six have the same $G$ and $\lambda^{*}$.
\end{proposition}

\begin{corollary}[The same-view case]
\label{cor:sameview}
Under the conditions of Proposition~\ref{prop:suff}, suppose the teacher is a
function of the student's view, with $T\sigma_y^{2}>0$, $\delta>0$.
Then $q=\mathbb{E}[t\mid X^{b}]=t$, the teacher's residual is $u_t=t-q=0$, $\sigma_t^{2}=\sigma_{yt}=0$ and the mean discrepancy is $m_h=m_y-t$.
\Eqref{eq:kd} then gives
\begin{equation}
  \lambda^{*}=\Big[\tfrac{T\sigma_y^{2}+\beta}{T\sigma_y^{2}+\delta}\Big]_{[0,1]},
  \qquad \psi=Lm_h=L(m_y-t).
\end{equation}
For a fixed student, $\lambda^{*}$ depends on the teacher only through $\psi$.
\end{corollary}

Appendix~\ref{app:proofs} proves this, and shows there that the weight does not rise when the discrepancy is scaled up.
In the same-view setting the teacher's squared risk on the training design is $\sigma_y^{2}+n^{-1}\|m_h\|^{2}$, which involves $m_h$ only through its magnitude, while $\lambda^{*}$ depends on $\beta=b^{\top}\Sigma\psi$, which involves its direction.
Reversing $m_h$ keeps the risk unchanged and flips the sign of $\beta$.
Therefore two teachers of identical squared risk and accuracy can have optimal weights $0$ and $1$, already in the setting of \citet{menon2021} and \citet{safaryan2023}.
In the CMKD setting even the same $\psi$ is not enough, since two teachers can still differ in $\sigma_{yt}$ and $\sigma_t^{2}$, on which $A$ and $D$ also depend (Appendix~\ref{app:intuition}).

\paragraph{Regret and the decision to distill.}
$A$ and $D$ must themselves be estimated, since the six scalars of Proposition~\ref{prop:suff} are population quantities.
Call $G(\lambda^{*})-G(\lambda)$ the \emph{regret} of a weight $\lambda$.
For $\lambda^{*}=A/D\in(0,1]$, completing the square in \eqref{eq:gain} gives
\begin{equation}
 G(\lambda^{*})-G(\lambda)=D(\lambda-\lambda^{*})^{2},
 \label{eq:regret}
\end{equation}
an exactly quadratic penalty on the weight error.
Not distilling is the weight $\lambda=0$, with regret $G(\lambda^{*})=D\lambda^{*2}$, whereas $\lambda=(1+\varepsilon)\lambda^{*}$ has regret $\varepsilon^{2}D\lambda^{*2}$ (Proposition~\ref{prop:price}).
We show that an estimate $\hat\lambda$ is worse in expectation than not distilling exactly when $\mathbb{E}[(\hat\lambda-\lambda^{*})^{2}]>\lambda^{*2}$ (Proposition~\ref{prop:shrink}).
Appendix~\ref{app:extend} proves both propositions.

\paragraph{Fixed and estimated weights.}
Propositions~\ref{prop:price} and~\ref{prop:shrink} quantify regret on the gain curve.
Selecting the weight from the student's training data introduces covariance terms those results do not cover\revision{, and these terms vanish when the weight is independent of the labels and teacher outputs the student trains on (Corollary~\ref{cor:split})}.
Section~\ref{sec:method} therefore gives a decision rule for this setting, which Section~\ref{sec:exp} evaluates on real tasks.

\section{The Information a Criterion Needs}
\label{sec:limits-free}

Section~\ref{sec:identity} identifies the quantities determining the optimal weight and reduces the decision to distill to the sign of $A$ (Corollary~\ref{cor:sign}).
From \eqref{eq:kd}, $A$ splits into two terms, $T(\sigma_y^{2}-\sigma_{yt})$ for how much noise distilling removes and $\beta=b^{\top}\Sigma\psi$ for which way distilling shifts the student's bias.
Distilling shifts the fitted student by $-\lambda\psi$ in expectation, moving its bias to $b-\lambda\psi$.
$\beta$ is positive exactly when that shift points back toward $\theta^{*}$, a matter of the direction of $b$ rather than its size.
We now ask whether a selection criterion can reach $\beta$, and answer with two impossibility results.

To make that question precise, we restrict attention to criteria that use no additional labels, since those would allow a validation sweep.
Within that restriction, a \emph{label-blind} criterion is a function of $(X^{a},X^{b},t)$ alone, using no labels and nothing fitted to them.

\paragraph{Impossibility when sharing the risk and the discrepancy.}
On a balanced design $x\in\{-1,+1\}$ with a ridge slope, we construct two problems that share the teacher's risk, the label noise $\sigma_y^{2}$, the mean teacher--label mismatch $\delta_{\mathrm{raw}}=n^{-1}\|m_h\|_{2}^{2}$, the supervised excess risk $R_0$ and the filtered discrepancy $\psi$ itself.
They differ in the sign of the labels' dependence on $x$ and in the teacher, which flips the direction of $b$ while leaving $\psi$ unchanged.
Their optimal weights $\lambda^{*}$ are then $0$ and $1$, and the shared quantities therefore do not determine whether to distill.
A selector reading only them must answer the same way in both.

\begin{theorem}[Indistinguishable summaries]
\label{thm:lower}
For every even $n>3$ there exist two problems that share the filtered
discrepancy $\psi$, the teacher risk, the supervised excess risk $R_0$ and
$(T,\sigma_y^{2},\sigma_{yt},\sigma_t^{2},\delta_{\mathrm{raw}})$.
They differ in $\beta$, and their optimal weights are $0$ and $1$. Let
$\hat\lambda$ be any selector reading only the shared quantities, randomized or
not, and write $G_{+}$ for $G(\lambda^{*})$ in the problem with $\lambda^{*}=1$.
In the worse of the two problems its expected regret satisfies
\[
  \frac{\mathbb{E}\big[G(\lambda^{*})-G(\hat\lambda)\big]}{G_{+}}
  \;\ge\; \frac{9(n-1)^{2}}{16n^{2}} .
\]
\end{theorem}

Appendix~\ref{app:proofs} gives the proof.
The bound is $43\%$ at $n=8$ and rises with $n$ toward $9/16\approx56\%$.
Roughly half of the gain that was available is lost, whatever the criterion answers.

\paragraph{Impossibility when sharing the teacher and the inputs.}
The teachers of Theorem~\ref{thm:lower} have different outputs, so a criterion reading the teacher directly would separate its problems.
On the three-point design $x\in\{-1,0,1\}$ with a ridge slope, we construct two problems in which one teacher reads the same inputs as the student, $X^{a}=X^{b}=X$, so the joint distribution of $(X^{a},X^{b},t)$ is identical in both and a label-blind criterion sees nothing that separates them.
They differ only in the means of their Bernoulli labels, which moves $\beta$ and $\delta$.
Their optimal weights $\lambda^{*}$ are again $0$ and $1$, and no function of $(X^{a},X^{b},t)$ therefore determines whether to distill.

\begin{theorem}[Indistinguishable teachers]
\label{thm:lower2}
There exist two problems that share the entire joint distribution of $(x,t)$,
together with the supervised excess risk $R_0$, the teacher risk, the noise term
$\operatorname{tr}(K\Omega_{yy})$ and $(T,\bar\sigma_y^{2},\sigma_{yt},\sigma_t^{2},\delta_{\mathrm{raw}})$,
where $\bar\sigma_y^{2}$ is the conditional variance averaged over samples rather than a
common one. They differ in $\beta$ and in $\delta$, and their optimal weights are $0$
and $1$. Let $\hat\lambda$ be any selector reading only these shared quantities
and write $G_{+}$ for $G(\lambda^{*})$ in the problem with $\lambda^{*}=1$. In the
worse of the two its expected regret satisfies
\[
  \frac{\mathbb{E}\big[G(\lambda^{*})-G(\hat\lambda)\big]}{G_{+}}
  \;\ge\; \frac{68131-1533\sqrt{1302}}{20628}\approx0.621 .
\]
\end{theorem}

Appendix~\ref{app:proofs} gives the proof, the shared values and the constant in closed form.
Here $\beta$ and $\delta$ both differ, and the shared $\delta_{\mathrm{raw}}$ does not determine either.
A criterion that may read everything except the labels, however many unlabeled pairs it draws, still loses $62\%$ of the available gain.

\paragraph{What a criterion needs.}
The two results show what is missing from the information they fix, and our rule uses the student's existing labels to estimate $\beta$ and the other scalars of \eqref{eq:kd}.
Reaching $\beta$ needs the discrepancy $m_h$, which the labels supply.
Cross-modality adds $\sigma_{yt}$ and $\sigma_t^{2}$, which the same-view case sets to zero (Corollary~\ref{cor:sameview}) and teacher accuracy does not disentangle.
Of the three, $\sigma_t^{2}=\mathbb{E}[\operatorname{Var}(t\mid X^{b})]$ is free of the labels and the other two are not.
Section~\ref{sec:method} proposes such a criterion, reading the labels the student already trains on.

\section{A Gain-Based Rule for Whether to Distill}
\label{sec:method}

Section~\ref{sec:limits-free} motivates using the student's labels to estimate the gain, and the bias alignment $\beta$ in particular.
Since $\beta$ is a population quantity, we estimate it, together with the other five scalars of \eqref{eq:kd}, using the student's $n$ labeled samples and separate unlabeled pairs.
Our rule therefore needs no additional labels, and returns a weight, or $0$ when the estimated $A$ is not positive.
Algorithm~\ref{alg:rule} gives the rule in pseudocode, Appendix~\ref{app:alg} states it in full, and the rest of this section explains it.

\begin{algorithm}[th!]\footnotesize
\caption[Pseudocode of the proposed rule]{Pseudocode of the proposed rule, stated in full in Appendix~\ref{app:alg}}
\label{alg:rule}
\SetAlgoLined
\LinesNumbered
\DontPrintSemicolon
\SetAlgoNoEnd
\SetNlSty{}{}{:}
\SetAlgoNlRelativeSize{-1}
\newcommand{\algcmt}[1]{{\scriptsize\textit{#1}}}\SetCommentSty{algcmt}
\SetKwInput{KwIn}{\hspace*{-\algomargin}Input}\SetKwInput{KwOut}{\hspace*{-\algomargin}Output}
\KwIn{labeled samples $(X_\ell,y)$ with the teacher's outputs $t_\ell$ on them,
 and unlabeled pairs $X_u$ with the teacher's outputs $t_u$}
\KwOut{a weight in the swept grid $\Lambda\subset[0,1]$}
\tcp{\textbf{estimate} the scalars that \eqref{eq:kd} needs}
$\hat q\leftarrow$ ridge of $t_u$ on $X_u$;\quad
 $\hat\sigma_t^{2}\leftarrow$ residual of that fit\quad\tcp*[h]{the bridge, no labels}\;
$\hat\sigma_y^{2},\hat\sigma_{yt},\hat\delta_{\mathrm{raw}}\leftarrow$ cross-fitted on
 $(X_\ell,y,t_\ell)$ with $\hat q$\;
$\hat m_h\leftarrow$ cross-fitted regression of $y-t_\ell$ on $X_\ell$;\quad
 $\hat\beta\leftarrow\hat b^{\top}\Sigma L\hat m_h$\quad\tcp*[h]{$\hat b$ is the student's bias}\;
$T\leftarrow\operatorname{tr}(L^{\top}\Sigma L)$ in closed form, by a ridge proxy, or by
 half-fits\quad\tcp*[h]{the student's variance factor}\;
\tcp{\textbf{decide} whether any weight is beneficial}
$\hat A\leftarrow T(\hat\sigma_y^{2}-\hat\sigma_{yt})+\hat\beta$;\quad
 $\hat D\leftarrow T(\hat\sigma_y^{2}-2\hat\sigma_{yt}+\hat\sigma_t^{2})+\hat\delta_{\mathrm{raw}}$
 \quad\tcp*[h]{\eqref{eq:kd}}\;
\lIf{$\hat D\le0$ or $\hat A\le0$}{\Return $0$\quad\tcp*[h]{do not distill}}
\tcp{\textbf{choose} the weight, then discount it for its own noise}
$\hat\lambda\leftarrow\big[\hat A/\hat D\big]_{[0,1]}$\;
\If{the teacher's targets go on the unlabeled pairs}{
 $\hat w\leftarrow\big[\hat A/(\hat D+\gamma\hat A)\big]_{[0,9]}$;\quad
 $\hat\lambda\leftarrow\hat w/(1+\hat w)$\;
}
$\hat s\leftarrow\hat A^{2}/(\hat A^{2}+\hat\sigma_{\mathrm{j}}^{2}+\hat b_{\mathrm{j}}^{2})$
 \quad\tcp*[h]{the shrinkage, by jackknife}\;
\Return the nearest point of the swept grid $\Lambda$ to $\hat s\hat\lambda$\quad
 \tcp*[h]{the shrunk weight}\;
\end{algorithm}

\vspace{-2mm}
\paragraph{Estimation of the scalars.}
Cross-fitted ridges on the fixed student view $X^{b}$ give $\hat m_y$ for $m_y=\mathbb{E}[y]$ and $\hat m_h$ for the mean discrepancy $m_h=\mathbb{E}[y-t]=\mathbb{E}[y-t\mid X^{b}]$.
$\hat\beta$ follows from $\hat m_h$ and the student's bias $\hat b$ by \eqref{eq:kd}.
The unlabeled pairs provide the bridge $\hat q$ for $q=\mathbb{E}[t\mid X^{b}]$, which gives $\hat\sigma_t^{2}$ and $\hat\sigma_{yt}$ through the residual $t-\hat q$ and $\hat\delta_{\mathrm{raw}}$ through $\hat m_y-\hat q$.
Therefore every quantity comes from the $n$ labeled samples, or from unlabeled pairs and teacher outputs.

\vspace{-2mm}
\paragraph{Compute and constants.}
Our rule trains the student once, or five times where $T$ is measured, while a validation sweep trains one student per point of its weight grid, seven points in our runs.
On a ridge student that difference narrows, since a fixed linear map makes the weight path affine and two fits generate the whole grid, but the sweep still takes its validation split out of the same $n$ the student trains on, which our rule leaves to training.
Against those savings, our rule has \emph{one} constant, the ridge penalty $\rho_b$ of the bridge $\hat q$, set to $100$ throughout, with the fold counts fixed rather than tuned.
Appendix~\ref{app:bridge} sweeps it over four decades and the mean gain stays positive at every value, and the constant therefore does not carry the result, although the tail does move.
The student's own penalty $\rho_s$ is not counted, since it defines the learner whose risk the identity describes.

\vspace{-2mm}
\paragraph{The rule and the alarm.}
We call \emph{the rule} the shrunk weight $\hat s\hat\lambda$ that Algorithm~\ref{alg:rule} returns after projecting it onto the grid, and Section~\ref{sec:exp} reports it as our policy.
\revision{The projection serves the evaluation, which trains the student only at the points of the grid, and the rule can also return the continuous weight $\hat s\hat\lambda$ directly.}
An associated \emph{alarm} is the sign test $\hat G(\lambda)=2\lambda\hat A-\lambda^{2}\hat D<0$ (Corollary~\ref{cor:sign}), which indicates whether to distill at a chosen weight.
Section~\ref{sec:exp} measures it on its own.

\vspace{-2mm}
\paragraph{What the rule substitutes.}
The shrinkage needs the mean squared error of $\hat\lambda$ about $\lambda^{*}$, which the rule cannot evaluate, so it uses a jackknife contrast as a proxy for that error (Proposition~\ref{prop:shrink}).
The denominator uses $\delta_{\mathrm{raw}}=n^{-1}\|m_h\|_{2}^{2}$ in place of $\delta$, which changes the mean by $0.012$ points against the unbiased alternative of Appendix~\ref{app:denom}.
The identity conditions on $q$ while the procedure estimates it, which the disjoint folds make legitimate, and that buys separation and not accuracy, since every nuisance error remains.
Whether the estimates still decide well is therefore a matter of measurement, and Section~\ref{sec:exp} measures it on six datasets.

\section{Experiments}
\label{sec:exp}

\paragraph{Experimental settings.}
We evaluate on UCI-HAR \citep{anguita2013}, RAVDESS \citep{livingstone2018}, NYU-Depth v2 \citep{silberman2012}, VGGSound \citep{chen2020}, MIMIC-CXR \citep{johnson2019} and Parkinsons telemonitoring \citep{tsanas2010}, spanning audio, video, image, radiology text, depth and inertial sensing, and contributing sixteen teacher-to-student directions with both directions of every dataset included.
Unless stated otherwise a gain is the reduction in test squared error relative to supervised training, as a percentage of that baseline.
The cross-entropy and published-objective comparisons are in accuracy percentage points.
A \emph{cell}, or \emph{setting}, is one configuration of direction, teacher, student, label budget and seed.
Every cell is swept over the whole weight grid, with a separately trained student at each weight, and $n$ counts \emph{student} labels throughout.
Appendix~\ref{app:setup} gives the full setup and the populations, Appendix~\ref{app:alg} lists our rule's variants by run, and Appendix~\ref{app:floats} collects the tables this section cites but does not present.

\vspace{-2mm}
\paragraph{Experimental questions.}
We ask first how the gain distillation offers compares with the loss a fixed weight risks, whether Section~\ref{sec:identity}'s curve describes that trade in the data, and whether teacher accuracy locates the settings where the loss falls (Section~\ref{sec:exp-bet}).
We then ask how well the sign of the estimated gain decides, and whether criteria without labels or published objectives match it (Section~\ref{sec:exp-criteria}).
Finally we ask whether acting on that sign beats the customary weight and a validation sweep (Section~\ref{sec:exp-policy}), \revision{whether the rule follows label noise added in a controlled way (Section~\ref{sec:exp-noise}),} and how far that holds outside the pooled design (Section~\ref{sec:exp-beyond}).

\subsection{The Asymmetry and the Limits of Teacher Accuracy}
\label{sec:exp-bet}

\begin{wrapfigure}{r}{0.45\textwidth}
\vspace{-\intextsep}
\centering
\includegraphics[width=0.43\textwidth]{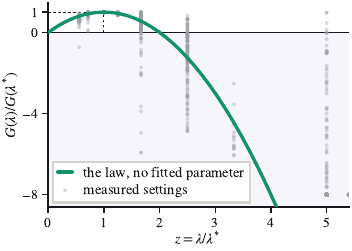}
\caption[The predicted curve against the measurements]{\textbf{The predicted
curve against the measurements.} The line is Remark~\ref{prop:asym}, with no
fitted parameter, and the measurements are normalized by each setting's grid
optimum. Each of the $1{,}048$ settings sits at the customary
$\lambda=0.5$, and the $170$ settings past the frame are drawn on its edge.}
\label{fig:asymmetry}
\end{wrapfigure}

We first measure the gain at the best weight, chosen per setting by a full grid search, and at the customary $\lambda=0.5$.
Table~\ref{tab:asymmetry} reports both in six regimes, which vary the student, its size, the teacher family and the teacher's label budget.
The best weight gains little, from $+1.7\%$ to $+6.0\%$ of the student's risk across the six regimes, with a median of $+1.12\%$ over their $1{,}504$ cells.
The fixed weight loses several times as much, $-11\%$ to $-37\%$, and degrades the student on average in every one of the six regimes.
In every regime the loss at $\lambda=0.5$ is at least $2.0\times$ the gain at the best weight.
We call this gap the \emph{asymmetry}, and it is not particular to one student, teacher or budget.

\begin{table}[t]
\setlength{\tabcolsep}{6pt}\centering\footnotesize
\begin{tabular}{lcccc}
\toprule
Regime & Cells & Best $\lambda$ & $\lambda{=}0.5$ & Ratio\\
\midrule
linear student (ridge) & 340 & $+2.26\%$ & $-17.35\%$ & $7.7\times$\\
neural student ($512$--$256$ MLP) & 120 & $+5.40\%$ & $-10.99\%$ & $2.0\times$\\
teacher family varied (five classes) & 420 & $+1.73\%$ & $-36.94\%$ & $21.3\times$\\
student size varied ($23$K--$2.8$M) & 160 & $+5.02\%$ & $-12.75\%$ & $2.5\times$\\
teacher label budget varied ($40$--$1280$) & 360 & $+2.09\%$ & $-19.68\%$ & $9.4\times$\\
end-to-end student (1D CNN, raw signals) & 104 & $+6.00\%$ & $-18.95\%$ & $3.2\times$\\
\bottomrule
\end{tabular}

\caption[The gain at the best weight and at the customary $\lambda=0.5$]{\textbf{The
gain at the best weight and at the customary $\lambda=0.5$.} One row per
regime, each entry averaging $100(R_{\mathrm{sup}}-R)/R_{\mathrm{sup}}$ over
that regime's cells, with $R$ the unclipped squared error. \emph{Ratio} is the
size of the loss against the gain, from $2.0$ to $22.7$ times here and in the
two pair settings of Table~\ref{tab:pairs}, with a median of $8.6$.
Appendix~\ref{app:setup} gives the regimes in full
and Appendix~\ref{app:clipped} repeats the comparison under clipped
predictions.}
\label{tab:asymmetry}
\end{table}

Section~\ref{sec:identity} accounts for that asymmetry, and we test it directly.
Remark~\ref{prop:asym} writes the gain as $2z-z^{2}$ of its own maximum, where $z=\lambda/\lambda^{*}$.
The gain is therefore capped at that maximum, while beyond $2\lambda^{*}$ the loss can greatly exceed it.
The curve has no fitted parameter, and over the $1{,}048$ cells of these six regimes in which some weight helps, the predicted and the measured gains agree in rank at Spearman $0.953$ (Figure~\ref{fig:asymmetry} and Table~\ref{tab:law}).
On the $144$ paired cells that meet its premise exactly, a ridge student taking the teacher's targets on its own samples (Appendix~\ref{app:setup}), the measured and the predicted curves agree to $R^{2}=1.000$ (Table~\ref{tab:pairs}).

A more accurate teacher does not make distilling safe.
The customary weight degrades the student in $37\%$ of the $605$ cells whose teacher is more accurate than the student (Table~\ref{tab:whyharm}), and teacher accuracy does not identify which cells those are.
Over the $113$ cells whose teacher is $10$ to $40\%$ more accurate, the gain at $\lambda=0.5$ runs from $-8.7\%$ to $+35.2\%$ (Table~\ref{tab:band}), and nine matched pairs of teachers have outcomes of opposite sign (Figure~\ref{fig:pairs}).
By Section~\ref{sec:identity} the bias alignment $\beta$ can change the decision even at equal teacher risk, and computing it needs the labels.
Section~\ref{sec:exp-criteria} measures how far criteria without labels can stand in.

\subsection{Empirical Limits of Label-Blind Criteria}
\label{sec:exp-criteria}

\paragraph{Decision criteria.}
We next ask which signals decide whether to distill.
Table~\ref{tab:labelfree} compares our alarm with twelve baselines by AUC on the same $144$ cells, each asked whether distilling at $\lambda=0.5$ will make the student worse.
Our alarm, the sign of the estimated gain, scores best at $0.834$ among all thirteen, including the five published criteria it is scored against.
The second best is the plain ``is the teacher more accurate than the student'' baseline, at $0.775$.
The alarm also reaches $0.863$ over all $802$ cells, beyond the $144$ on which every criterion can be computed.

\begin{table}[t]
\setlength{\tabcolsep}{6pt}\centering\footnotesize
\begin{tabular}{lc@{\qquad}lc}
\toprule
Generic signal & AUC & Published criterion & AUC\\
\midrule
teacher $/$ student risk & 0.775 & secondary soft probs.\ (SSP) \citep{tan2024} & 0.742\\
view similarity (CKA) & 0.742 & gradient covariance, GRACE-like \citep{panigrahi2026} & 0.718\\
teacher confidence & 0.711 & NTDH \citep{ntdh2024} & 0.724\\
prediction correlation & 0.699 & CCH \citep{cch2025} & 0.693\\
teacher--student agreement & 0.638 & Ratio 1-2 \citep{ratio2026} & 0.526\\
teacher margin & 0.636 & \multicolumn{2}{l}{}\\[-4pt]
\cmidrule(l){3-4}
teacher output spread & 0.600 & \textbf{ours: $\hat G(0.5)$} & 0.834\\
\bottomrule
\end{tabular}

\caption[Evaluation of decision criteria]{\textbf{Evaluation of decision
criteria.} The same $144$ cells and one question, whether distilling at
$\lambda=0.5$ will make the student worse. AUC needs a continuous score, so
ours is $-\hat G(0.5)$ rather than its sign, and each baseline is scored in the
direction, high or low, that predicts the loss better.}
\label{tab:labelfree}
\end{table}

Section~\ref{sec:limits-free} proved that teacher accuracy cannot determine the decision, and here it is the second best signal, which is not a contradiction.
Theorem~\ref{thm:lower} is a worst-case construction, while Remark~\ref{rem:betabound} shows, in the same-view case, how a small discrepancy bounds $|\beta|$, the term that can flip the sign of $A$.
Teacher accuracy is therefore a usable signal where the discrepancy is small, and this paper adds the reason it fails elsewhere.
The accuracy threshold has to be measured somewhere, and its quality tracks the labels it is given, $0.775$ on a labeled test set, $0.602$ on the only fold a cross-modal practitioner has, and $0.738$ when bought at $20\%$ of the student's labels (Table~\ref{tab:labelcost}).
Our alarm reads the labels the student already trains on, and its $0.834$ spends none of them.
This ordering is consistent with Theorem~\ref{thm:lower2}, since every label-blind criterion in the table scores below our alarm.
On the $340$ main-ridge settings, removing $\hat\beta$ reduces the alarm's AUC from $0.831$ to $0.804$ and the unshrunk policy's mean gain by $0.70$ points (Table~\ref{tab:betaworth}).

\vspace{-2mm}
\paragraph{Published objectives.}
A better distillation objective does not supply the decision either.
We implement seven published objectives at a common temperature, with one exception, and unit scale (Appendix~\ref{app:setup}), and every one is worse than not distilling on all six directions, by $3.69$ to $22.77$ accuracy points (Table~\ref{tab:modern}).
Picking the best weight for each cell after the fact does not repair the average.
PLD \citep{bassam2025} carries no distillation weight at all, and it too makes the student worse in all six directions.
What these methods lack is therefore a decision rather than a better weight.
Applied on top of them, our alarm reduces the loss in every case, though never into a gain (Appendix~\ref{app:floats}).

\subsection{Policy Evaluation of the Decision Rule}
\label{sec:exp-policy}

\begin{table}[t]
\setlength{\tabcolsep}{5pt}\centering\footnotesize
\begin{tabular}{lc ccc ccc}
\toprule
& & \multicolumn{3}{c}{$544$ live settings} & \multicolumn{3}{c}{all $802$}\\
\cmidrule(lr){3-5}\cmidrule(l){6-8}
Policy & Fits & Mean & Worst dir. & Hurt & Mean & Worst dir. & Hurt\\
\midrule
always, $\lambda=0.5$ & 1 & $-3.72\%$ & $-89.78\%$ & 5/16 & $-26.47\%$ & $-172.50\%$ & 11/16\\
never distill & 1 & $+0.00\%$ & $+0.00\%$ & 0/16 & $+0.00\%$ & $+0.00\%$ & 0/16\\
skip if $\hat G(0.5)<0$ & 1 & $+1.55\%$ & $-2.20\%$ & 1/16 & $+0.61\%$ & $-1.89\%$ & 6/16\\
\textbf{ours, shrunk} & \textbf{1} & $+1.55\%$ & $+0.00\%$ & 0/16 & $+0.89\%$ & $-0.47\%$ & 4/16\\
best per cell, grid search & 8 & $+3.64\%$ & $+0.75\%$ & 0/16 & $+2.47\%$ & $+0.32\%$ & 0/16\\
\bottomrule
\end{tabular}

\caption[Policy comparison]{\textbf{Policy comparison.} \emph{Mean} and
\emph{worst dir.}\ are the change in the student's risk, averaged over the
cells and the worst of the sixteen directions, \emph{hurt} counts the
harmed directions, and \emph{fits} the student trainings each policy needs.
\textbf{Left:} the $544$ of $802$ settings in which some weight beats the supervised student, a restriction that conditions on the oracle. \textbf{Right:} all $802$.
 Appendix~\ref{app:setup} states how that population
is composed.}
\label{tab:policy}
\end{table}

We now run our rule as a policy, declining when $\hat A$ is not positive and otherwise distilling at the weight it returns, as Algorithm~\ref{alg:rule} states.
Table~\ref{tab:policy} compares it with distilling always at $\lambda=0.5$, with never distilling, and with the best weight per cell from a full grid search.
Over the $802$ cells distilling at $\lambda=0.5$ raises the student's risk by $26.47\%$ on average.
Distilling at $\lambda=0.5$ only when $\hat G(0.5)>0$ lifts that average to $+0.61\%$, and our rule, which also chooses the weight and shrinks it, reaches $+0.89\%$.
Paired comparisons across these cells also favour our rule, with Wilcoxon signed-rank $p=6.9\times10^{-52}$ against always distilling and $p=6.5\times10^{-36}$ against never distilling.
Cells within a dataset are not independent draws, so we read these $p$-values as consistency checks, and a bootstrap over the six source datasets puts the mean at $[+0.29,+2.15]$ (Appendix~\ref{app:tests}).

The average is not a guarantee, and our rule still loses on $147$ of the $802$ cells and on four of the sixteen directions.
Nevertheless the positive average is not the work of one dataset or one weighting, since weighting the six datasets equally rather than the cells still gives $+1.39\%$ and deleting a dataset or a teacher family at a time leaves the sign unchanged (Appendix~\ref{app:tests}).
Restoring every cell the pooled design excludes leaves the pooled mean at \revision{$+0.88\%$} (Table~\ref{tab:poolsens}).
\revision{Appendix~\ref{app:cited} compares our rule with policies implemented from \citet{menon2021}, \citet{das2023understanding}, \citet{borup2021even} and PPI++~\citep{angelopoulos2023}.}

\paragraph{Against a validation sweep.}
The natural alternative to a fixed $\lambda=0.5$ is a sweep over the same grid on a validation split.
At a matched label budget that split comes out of the student's $n$ labels, and over three budgets the sweep loses $1.67$ points to our rule ($p=1.7\times10^{-13}$, Table~\ref{tab:sweep}).
Given those labels back and a refit, the sweep draws level on the mean, $-0.14$ points at $p=0.554$, which we read as a small observed difference rather than as equivalence.
Even then its worst cell is more than twice as bad, $-20.77\%$ against our $-9.69\%$.
The fit counts in the table are what our implementation runs, not what a sweep requires, since the weight path is affine on this student (Section~\ref{sec:method}).
The split size is a further choice, worth up to $1.69$ points and made with no labels left to make it on (Table~\ref{tab:sweepsplit}).
What a sweep costs and our rule does not is therefore the split and its size, with extra fits where the solution map is not affine.

\vspace{-2mm}
\paragraph{Decision against weight.}
The value comes from the decision more than from the weight.
Replacing our weight with the best one lifts the mean to $87\%$ of what an oracle decision and an oracle weight reach together, while replacing our decision instead reaches $64\%$, against $43\%$ for the rule as deployed (Table~\ref{tab:decompose}).
Each swap repairs every error in the half it replaces, so the split between the two depends on which half is repaired first (Appendix~\ref{app:weight}).

\subsection{\revision{Controlled Label Noise}}
\label{sec:exp-noise}

\begin{wrapfigure}{r}{0.40\textwidth}
\vspace{-\intextsep}
\centering
\revision{%
\includegraphics[width=0.35\textwidth]{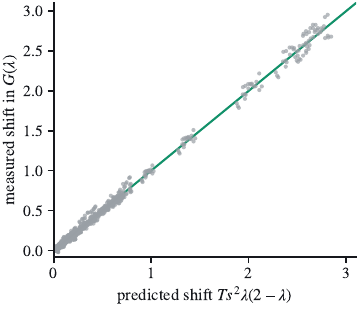}
\caption[The exact noise shift, measured]{\revision{\textbf{The exact noise shift,
measured.} Each point is one setting, noise level and weight, and the line is the prediction of \eqref{eq:kd}, with no fitted parameter.}}
\label{fig:noiseshift}}
\vspace{-\intextsep}
\end{wrapfigure}

\leavevmode\revision{To test the noise-reduction effect directly, we add Gaussian noise with $c\in\{0.5,1,2\}$ times the standard deviation of the labels to the student's labels alone, on the sixteen cross-modal directions, while the teacher's outputs and the test labels stay clean (Appendix~\ref{app:noise}).
This raises $\sigma_y^{2}$ alone, and \eqref{eq:kd} predicts that the gain curve shifts by $Ts^{2}\lambda(2-\lambda)$, with no fitted parameter.
On the ridge student, the measured shift matches this prediction with a slope of $1.002$ and $R^{2}=0.997$ (Figure~\ref{fig:noiseshift}).
As the noise grows, the optimal weight rises, our weight before shrinkage follows it, and the gain of our rule rises with the gain at the best weight (Table~\ref{tab:noise}).
The MLP student of Table~\ref{tab:policy} shows the same trend, although the identity is not exact for it.}

\begin{table}[t]
\revision{%
\centering\footnotesize
\begin{tabular}{llcccc}
\toprule
Student & Label noise $c$ & $0$ & $0.5$ & $1$ & $2$\\
\midrule
ridge & optimal weight $\lambda^{*}$ & $0.30$ & $0.37$ & $0.51$ & $0.72$\\
 & our weight before shrinkage & $0.34$ & $0.43$ & $0.55$ & $0.72$\\
 & \textbf{ours} & $+1.24\%$ & $+2.47\%$ & $+6.69\%$ & $+21.57\%$\\
 & best weight per cell & $+2.79\%$ & $+4.15\%$ & $+8.74\%$ & $+25.47\%$\\
\midrule
MLP & optimal weight $\lambda^{*}$ & $0.34$ & --- & $0.52$ & $0.72$\\
 & our weight before shrinkage & $0.27$ & --- & $0.48$ & $0.62$\\
 & \textbf{ours} & $+1.25\%$ & --- & $+4.41\%$ & $+8.17\%$\\
 & best weight per cell & $+4.98\%$ & --- & $+7.41\%$ & $+13.31\%$\\
\bottomrule
\end{tabular}

\caption[Distillation under added label noise]{\revision{\textbf{Distillation
under added label noise.} Gaussian noise with $c$ times the standard deviation
of the labels is added to the student's labels only. Gains are against the
supervised student trained on the same noisy labels, and the test labels stay
clean. For the ridge student, the optimal and best weights are continuous; for
the MLP student, they come from the grid search, and the dash marks a noise level
not run.}}
\label{tab:noise}}
\end{table}

\subsection{Scope and Boundary Conditions}
\label{sec:exp-beyond}

Table~\ref{tab:scorecard} asks how far the policy claim of Table~\ref{tab:policy} reaches beyond its pooled design.
Several regimes outside that design retain positive gains, while two incur losses.
In those two our rule distills and loses, though it limits the damage, $-10.32\%$ against $-35.76\%$ for $\lambda=0.5$ in the worse of the two, where the teacher is $3.26\times$ worse than the student.
In the adversarial-teacher regime the deployed weight sits well above the grid optimum, and the loss there is one of magnitude rather than of the decision to distill.
Appendix~\ref{app:tworegimes} reports both in full.

Cross-modal work usually labels the \emph{unlabeled pairs} rather than the student's own samples.
Doing so roughly doubles the asymmetry, raising the gain available and the damage together, and our alarm transfers unchanged.
Weighting the pairs by $w=\lambda/(1-\lambda)$ makes the design move with the weight, and Proposition~\ref{prop:pair}(i) gives the matrix law that replaces the quadratic (Appendix~\ref{app:pairregime}).

No direction was dropped after seeing an outcome, and restoring the one regime scoped out after its result was known (Appendix~\ref{app:withheld}) gives $+0.79\%$ (Table~\ref{tab:poolsens}).

\section{Conclusion}
\label{sec:conclusion}

We study the decision of whether to distill in the cross-modal setting and at what weight.
First, under a fixed linear solution map and squared loss, we derive the exact gain identity $G(\lambda)=2\lambda A-\lambda^{2}D$ and show that six scalars, $(T,\sigma_y^{2},\sigma_{yt},\sigma_t^{2},\beta,\delta)$, determine that curve (Propositions~\ref{prop:cond} and~\ref{prop:suff}).
The decision is therefore determined by the sign of $A$, and the optimal weight is the clipped ratio $A/D$.
We identify $\beta$ as the term of $A$ that carries the direction of the student's bias rather than its size, and that can flip that sign.
Then, two impossibility results show that the sign is underdetermined by the teacher's risk and the label noise (Theorem~\ref{thm:lower}), and by any criterion that reads no labels (Theorem~\ref{thm:lower2}), since both leave $\beta$ unidentified.
We therefore propose a decision rule (Algorithm~\ref{alg:rule}) that estimates $\beta$ and the remaining scalars from the labels the student already trains on together with unlabeled pairs, and returns a weight, or zero when no weight is predicted to help.
On six multi-modal datasets the measurements support the analysis, and our estimated gain decides whether to distill better than the published criteria and the label-blind baselines.
The practical consequence is to estimate the gain before training and distill only at the weight the rule returns, or not at all.

\vspace{-2mm}
\paragraph{Limitations and future work.}
The gain identity of Proposition~\ref{prop:cond} is exact under a fixed linear solution map and squared loss, and smooth losses only through the local quadratic surrogate of Proposition~\ref{prop:metric}.
In practice the estimator built on it still decides well on the neural students we evaluate, though deriving the identity under weaker assumptions is a natural next step.
The proposed rule returns a weight as well as a decision, and while that weight improves on the customary one, estimating it more tightly remains open.
It is also estimated on the same data the student then trains on, which our regret analysis does not cover.
\revision{A weight estimated on an additional labeled fold} yields similar gains (Appendix~\ref{app:reuse}).

\label{endofmaintext}

\section*{Acknowledgments}
This research was supported by the Glocal 30 program of Kyungpook National University, funded by the Ministry of Education (MOE).
This work was supported by the National Research Foundation of Korea (NRF) grant funded by the Korea government (MSIT) (RS-2026-25495369).

\section*{AI Use Statement}
An LLM-based assistant supported coding, running and aggregating experiments, formatting LaTeX tables, checking proofs for correctness, and editing the manuscript.
All experimental results, mathematical arguments and proofs were verified independently by the authors, who take full responsibility for the final content.

\section*{Ethics statement}
MIMIC-CXR is credentialed clinical data released under a data use agreement.
No data or artifact derived from it is redistributed.
The other five datasets are public benchmarks, and the paper raises no further ethical concern.

\section*{Reproducibility statement}
Appendix~\ref{app:proofs} proves the identity, the normalized gain, the corollary and both theorems.
Appendices~\ref{app:extend} and~\ref{app:denom} carry the arguments for the extensions where they are stated.
Appendix~\ref{app:setup} gives the experimental details, including the datasets, the models and the budgets.
Appendix~\ref{app:alg} states Algorithm~\ref{alg:rule} in full as Algorithm~\ref{alg:rulefull}.
Reproducing the MIMIC-CXR experiments requires the reader's own PhysioNet credentials.

\bibliography{refs_scholar}

@article{hinton2015,
  title={Distilling the knowledge in a neural network},
  author={Hinton, Geoffrey and Vinyals, Oriol and Dean, Jeff},
  journal={arXiv preprint arXiv:1503.02531},
  year={2015}
}

@inproceedings{romero2015,
  title={{FitNets}: Hints for thin deep nets},
  author={Romero, Adriana and Ballas, Nicolas and Kahou, Samira Ebrahimi and
          Chassang, Antoine and Gatta, Carlo and Bengio, Yoshua},
  booktitle={Proceedings of the International Conference on Learning Representations (ICLR)},
  year={2015}
}

@article{tian2020,
  title={Contrastive representation distillation},
  author={Tian, Yonglong and Krishnan, Dilip and Isola, Phillip},
  journal={arXiv preprint arXiv:1910.10699},
  year={2019}
}

@article{stanton2021,
  title={Does knowledge distillation really work?},
  author={Stanton, Samuel and Izmailov, Pavel and Kirichenko, Polina and Alemi, Alexander A and Wilson, Andrew G},
  journal={Advances in neural information processing systems},
  volume={34},
  pages={6906--6919},
  year={2021}
}

@inproceedings{cho2019,
  title={On the efficacy of knowledge distillation},
  author={Cho, Jang Hyun and Hariharan, Bharath},
  booktitle={2019 IEEE/CVF International Conference on Computer Vision (ICCV)},
  pages={4793--4801},
  year={2019},
  organization={IEEE}
}

@inproceedings{mirzadeh2020,
  title={Improved knowledge distillation via teacher assistant},
  author={Mirzadeh, Seyed Iman and Farajtabar, Mehrdad and Li, Ang and Levine, Nir and Matsukawa, Akihiro and Ghasemzadeh, Hassan},
  booktitle={Proceedings of the AAAI conference on artificial intelligence},
  volume={34},
  number={04},
  pages={5191--5198},
  year={2020}
}

@inproceedings{menon2021,
  title={A statistical perspective on distillation},
  author={Menon, Aditya K and Rawat, Ankit Singh and Reddi, Sashank and Kim, Seungyeon and Kumar, Sanjiv},
  booktitle={International Conference on Machine Learning},
  pages={7632--7642},
  year={2021},
  organization={PMLR}
}

@article{dao2021,
  title={Knowledge distillation as semiparametric inference},
  author={Dao, Tri and Kamath, Govinda M and Syrgkanis, Vasilis and Mackey, Lester},
  journal={arXiv preprint arXiv:2104.09732},
  year={2021}
}

@article{safaryan2023,
  title={Knowledge distillation performs partial variance reduction},
  author={Safaryan, Mher and Peste, Alexandra and Alistarh, Dan},
  journal={Advances in Neural Information Processing Systems},
  volume={36},
  pages={75229--75258},
  year={2023}
}

@article{zhou2021,
  title={Rethinking soft labels for knowledge distillation: A bias-variance tradeoff perspective},
  author={Zhou, Helong and Song, Liangchen and Chen, Jiajie and Zhou, Ye and Wang, Guoli and Yuan, Junsong and Zhang, Qian},
  journal={arXiv preprint arXiv:2102.00650},
  year={2021}
}

@inproceedings{zhao2022,
  title={Decoupled knowledge distillation},
  author={Zhao, Borui and Cui, Quan and Song, Renjie and Qiu, Yiyu and Liang, Jiajun},
  booktitle={2022 IEEE/CVF Conference on Computer Vision and Pattern Recognition (CVPR)},
  pages={11943--11952},
  year={2022},
  organization={IEEE}
}

@article{huang2022,
  title={Knowledge distillation from a stronger teacher},
  author={Huang, Tao and You, Shan and Wang, Fei and Qian, Chen and Xu, Chang},
  journal={Advances in neural information processing systems},
  volume={35},
  pages={33716--33727},
  year={2022}
}

@inproceedings{li2023,
  title={Curriculum temperature for knowledge distillation},
  author={Li, Zheng and Li, Xiang and Yang, Lingfeng and Zhao, Borui and Song, Renjie and Luo, Lei and Li, Jun and Yang, Jian},
  booktitle={Proceedings of the AAAI conference on artificial intelligence},
  volume={37},
  number={2},
  pages={1504--1512},
  year={2023}
}

@inproceedings{sun2024,
  title={Logit standardization in knowledge distillation},
  author={Sun, Shangquan and Ren, Wenqi and Li, Jingzhi and Wang, Rui and Cao, Xiaochun},
  booktitle={2024 IEEE/CVF Conference on Computer Vision and Pattern Recognition (CVPR)},
  pages={15731--15740},
  year={2024},
  organization={IEEE}
}

@inproceedings{gupta2016,
  title={Cross modal distillation for supervision transfer},
  author={Gupta, Saurabh and Hoffman, Judy and Malik, Jitendra},
  booktitle={Proceedings of the IEEE conference on computer vision and pattern recognition},
  pages={2827--2836},
  year={2016}
}

@article{lopezpaz2016,
  title={Unifying distillation and privileged information},
  author={Lopez-Paz, David and Bottou, L{\'e}on and Sch{\"o}lkopf, Bernhard and Vapnik, Vladimir},
  journal={arXiv preprint arXiv:1511.03643},
  year={2015}
}

@article{vapnik2009,
  title={A new learning paradigm: Learning using privileged information},
  author={Vapnik, Vladimir and Vashist, Akshay},
  journal={Neural networks},
  volume={22},
  number={5-6},
  pages={544--557},
  year={2009},
  publisher={Elsevier}
}

@article{kwon2026,
  title={Black-Box Knowledge Transfer across Distinct Feature Sets},
  author={Kwon, Oh-Ran and Ham, Daeyoung},
  journal={arXiv preprint arXiv:2608.12403},
  year={2026}
}

@article{ntdh2024,
  title={Non-target divergence hypothesis: Toward understanding domain gaps in cross-modal knowledge distillation},
  author={Chen, Yilong and Xu, Zongyi and Huang, Xiaoshui and Zhao, Shanshan and Jiang, Xinqi and Gao, Xinyu and Gao, Xinbo},
  journal={arXiv preprint arXiv:2409.02438},
  year={2024}
}

@article{cch2025,
  title={Information-Theoretic Criteria for Knowledge Distillation in Multimodal Learning},
  author={Xie, Rongrong and Xu, Yizhou and Sanguinetti, Guido},
  journal={arXiv preprint arXiv:2510.13182},
  year={2025}
}

@article{ratio2026,
  title={How to Choose Your Teacher for Fine Grained Image Recognition},
  author={Gosal, Oswin and Rios, Edwin Arkel and Surya, Augusto Christian and Mikael, Fernando and Lai, Bo-Cheng and Hu, Min-Chun},
  journal={arXiv preprint arXiv:2605.15689},
  year={2026}
}

@inproceedings{panigrahi2026,
  title={In good GRACEs: Principled teacher selection for knowledge distillation},
  author={Panigrahi, Abhishek and Liu, Bingbin and Malladi, Sadhika and Kakade, Sham and Goel, Surbhi},
  booktitle={International Conference on Learning Representations},
  volume={2026},
  pages={54779--54822},
  year={2026}
}

@article{lee2026,
  title={Toward Understanding Adversarial Distillation: Why Robust Teachers Fail},
  author={Lee, Hongsin and Chung, Hye Won},
  journal={arXiv preprint arXiv:2605.21999},
  year={2026}
}

@inproceedings{yang2026,
  title={Which Reasoning Trajectories Teach Students to Reason Better? A Simple Metric of Informative Alignment},
  author={Yang, Yuming and Lai, Mingyoung and Zhao, Wanxu and Fan, Xiaoran and Xi, Zhiheng and Wu, Mingqi and Huang, Chiyue and Zhao, Jun and Lv, Haijun and Tong, Jian and others},
  booktitle={Proceedings of the 64th Annual Meeting of the Association for Computational Linguistics (Volume 1: Long Papers)},
  pages={42123--42150},
  year={2026}
}

@article{lu2026,
  title={Strong Teacher Not Needed? On Distillation in LLM Pretraining},
  author={Lu, Taiming and Liu, Zhuang},
  journal={arXiv preprint arXiv:2605.23857},
  year={2026}
}

@article{ding2026,
  title={Selective transfer learning of cross-modality distillation for monocular 3D object detection},
  author={Ding, Rui and Yang, Meng and Zheng, Nanning},
  journal={IEEE Transactions on Circuits and Systems for Video Technology},
  volume={34},
  number={10},
  pages={9925--9938},
  year={2024},
  publisher={IEEE}
}

@article{hou2026,
  title={BioKD: Selective Physiology-to-Video Knowledge Distillation via Reliability Gate for Emotion Recognition},
  author={Hou, Bojing and Li, Ruohao and Zhu, Yitong and Liu, Hongjun and Yu, Luwen and Wang, Yuyang},
  journal={arXiv preprint arXiv:2608.06023},
  year={2026}
}

@article{xia2024,
  title={Prediction aided by surrogate training},
  author={Xia, Eric and Wainwright, Martin J},
  journal={arXiv preprint arXiv:2412.09364},
  year={2024}
}

@article{shi2026,
  title={Coupled Training with Privileged Information and Unlabeled Data},
  author={Shi, Jiahao and Hagrass, Omar and Klusowski, Jason M},
  journal={arXiv preprint arXiv:2605.23268},
  year={2026}
}

@article{angelopoulos2023,
  title={Ppi++: Efficient prediction-powered inference},
  author={Angelopoulos, Anastasios N and Duchi, John C and Zrnic, Tijana},
  journal={arXiv preprint arXiv:2311.01453},
  year={2023}
}

@inproceedings{anguita2013,
  title={A public domain dataset for human activity recognition using smartphones.},
  author={Anguita, Davide and Ghio, Alessandro and Oneto, Luca and Parra, Xavier and Reyes-Ortiz, Jorge Luis and others},
  booktitle={Esann},
  volume={3},
  number={1},
  pages={3--4},
  year={2013}
}

@article{livingstone2018,
  title={The Ryerson Audio-Visual Database of Emotional Speech and Song (RAVDESS): A dynamic, multimodal set of facial and vocal expressions in North American English},
  author={Livingstone, Steven R and Russo, Frank A},
  journal={PloS one},
  volume={13},
  number={5},
  pages={e0196391},
  year={2018},
  publisher={Public Library of Science San Francisco, CA USA}
}

@inproceedings{silberman2012,
  title={Indoor segmentation and support inference from rgbd images},
  author={Silberman, Nathan and Hoiem, Derek and Kohli, Pushmeet and Fergus, Rob},
  booktitle={European conference on computer vision},
  pages={746--760},
  year={2012},
  organization={Springer}
}

@inproceedings{chen2020,
  title={Vggsound: A large-scale audio-visual dataset},
  author={Chen, Honglie and Xie, Weidi and Vedaldi, Andrea and Zisserman, Andrew},
  booktitle={ICASSP 2020-2020 IEEE International Conference on Acoustics, Speech and Signal Processing (ICASSP)},
  pages={721--725},
  year={2020},
  organization={IEEE}
}

@article{johnson2019,
  title={MIMIC-CXR, a de-identified publicly available database of chest radiographs with free-text reports},
  author={Johnson, Alistair EW and Pollard, Tom J and Berkowitz, Seth J and Greenbaum, Nathaniel R and Lungren, Matthew P and Deng, Chih-ying and Mark, Roger G and Horng, Steven},
  journal={Scientific data},
  volume={6},
  number={1},
  pages={317},
  year={2019},
  publisher={Nature Publishing Group UK London}
}

@article{tsanas2010,
  title={Accurate telemonitoring of Parkinson’s disease progression by non-invasive speech tests},
  author={Tsanas, Athanasios and Little, Max and McSharry, Patrick and Ramig, Lorraine},
  journal={Nature Precedings},
  pages={1--1},
  year={2009},
  publisher={Nature Publishing Group UK London}
}

@inproceedings{deng2009,
  title={Imagenet: A large-scale hierarchical image database},
  author={Deng, Jia and Dong, Wei and Socher, Richard and Li, Li-Jia and Li, Kai and Fei-Fei, Li},
  booktitle={2009 IEEE conference on computer vision and pattern recognition},
  pages={248--255},
  year={2009},
  organization={Ieee}
}

@inproceedings{he2016,
  title={Deep residual learning for image recognition},
  author={He, Kaiming and Zhang, Xiangyu and Ren, Shaoqing and Sun, Jian},
  booktitle={Proceedings of the IEEE conference on computer vision and pattern recognition},
  pages={770--778},
  year={2016}
}

@inproceedings{zheng2024,
  title={Knowledge distillation based on transformed teacher matching},
  author={Zheng, Kaixiang and Yang, En-Hui},
  booktitle={International Conference on Learning Representations},
  volume={2024},
  pages={44963--44979},
  year={2024}
}

@article{bassam2025,
  title={PLD: A choice-theoretic list-wise knowledge distillation},
  author={Bassam, Ejafa and Zhu, Dawei and Bian, Kaigui},
  journal={Advances in Neural Information Processing Systems},
  volume={38},
  pages={136090--136112},
  year={2026}
}

@article{xue2023,
  title={The modality focusing hypothesis: Towards understanding crossmodal knowledge distillation},
  author={Xue, Zihui and Gao, Zhengqi and Ren, Sucheng and Zhao, Hang},
  journal={arXiv preprint arXiv:2206.06487},
  year={2022}
}

@article{tan2024,
  title={Improving knowledge distillation with a customized teacher},
  author={Tan, Chao and Liu, Jie},
  journal={IEEE Transactions on Neural Networks and Learning Systems},
  volume={35},
  number={2},
  pages={2290--2299},
  year={2022},
  publisher={IEEE}
}

@inproceedings{das2023understanding,
  title={Understanding self-distillation in the presence of label noise},
  author={Das, Rudrajit and Sanghavi, Sujay},
  booktitle={International Conference on Machine Learning},
  pages={7102--7140},
  year={2023},
  organization={PMLR}
}

@article{borup2021even,
  title={Even your teacher needs guidance: Ground-truth targets dampen regularization imposed by self-distillation},
  author={Borup, Kenneth and Andersen, Lars N},
  journal={Advances in Neural Information Processing Systems},
  volume={34},
  pages={5316--5327},
  year={2021}
}

@article{tran2026cross,
  title={Cross-Modal Knowledge Distillation without Paired Data: Theoretical Foundation and Algorithm},
  author={Tran, Trong Khiem and Chu, Anh Duc and Pham, Quang Hung and Nguyen, Phi Le and Hoang, Trong Nghia},
  journal={arXiv preprint arXiv:2606.10504},
  year={2026}
}

@article{tran2026rethinking,
  title={Rethinking cross-modal fine-tuning: Optimizing the interaction between feature alignment and target fitting},
  author={Tran, Trong Khiem and Dao, Manh Cuong and Nguyen, Phi Le and Truong, Thao Nguyen and Hoang, Trong Nghia},
  journal={arXiv preprint arXiv:2601.18231},
  year={2026}
}
\bibliographystyle{iclr2027_conference}

\newpage
\appendix
\addtocontents{toc}{\protect\setcounter{tocdepth}{2}}
\renewcommand{\contentsname}{Appendix}
\newpage

\section{The rule in full}
\label{app:alg}

Algorithm~\ref{alg:rule} in the main text names each step, and the version below gives the estimator used for it, including the two penalties, the branch that measures $T$ on the deployed student, and the design correction for the pair setting.

The fold counts are fixed rather than tuned: three for the cross-fitted scalars, five two-fold splits averaged for $\beta$, and five for the jackknife.
They set the precision of an estimate rather than what is estimated.

\begin{algorithm}[h]\footnotesize
\caption[The rule in full]{The rule in full, the estimator behind each line of Algorithm~\ref{alg:rule}}
\label{alg:rulefull}
\SetAlgoLined
\LinesNumbered
\DontPrintSemicolon
\SetAlgoNoEnd
\SetNlSty{}{}{:}
\SetAlgoNlRelativeSize{-1}
\newcommand{\algcmtb}[1]{{\scriptsize\textit{#1}}}\SetCommentSty{algcmtb}
\SetKwInput{KwIn}{\hspace*{-\algomargin}Input}\SetKwInput{KwOut}{\hspace*{-\algomargin}Output}
\KwIn{labeled fold $(X_\ell,y)$ of $n$ samples with the teacher's outputs
 $t_\ell$ on them; unlabeled pairs $X_u$ with the teacher's outputs $t_u$;
 bridge penalty $\rho_b$; the student's own ridge penalty $\rho_s$}
\KwOut{a weight in the swept grid $\Lambda\subset[0,1]$, where $0$ means do not distill}
\tcp{\textbf{estimate} the scalars that \eqref{eq:kd} needs}
$\hat q\leftarrow$ ridge of $t_u$ on $X_u$ at $\rho_b$;\quad
 $\hat\sigma_t^{2}\leftarrow$ cross-fitted residual of that fit
 \quad\tcp*[h]{the bridge, no labels}\;
$\hat\sigma_y^{2},\hat\sigma_{yt},\hat\delta_{\mathrm{raw}}\leftarrow$ cross-fitted on
 $(X_\ell,y,t_\ell)$ at $\rho_s$, with $\hat q$\;
$\hat m_h\leftarrow$ cross-fitted ridge of $y-t_\ell$ on $X_\ell$ at $\rho_s$
 \quad\tcp*[h]{$m_h$ directly, never as a difference of two fits}\;
$\hat\beta\leftarrow\hat b^{\top}\Sigma\hat\psi$ with
 $M=(X_\ell^{\top}X_\ell+\rho_s P)^{-1}$, $\hat b=-\rho_s MP\hat\theta$ and
 $\hat\psi=MX_\ell^{\top}\hat m_h$
 \quad\tcp*[h]{$P$ zeroes the intercept}\;
\uIf{the run takes $T$ in closed form or from the ridge proxy
 \textnormal{(Table~\ref{tab:variants})}}{
 $T\leftarrow\operatorname{tr}(L^{\top}\Sigma L)$, on the student's own features
 or on the frozen ones\;
}
\Else{
 $f_1,f_2\leftarrow$ the deployed student fit on two disjoint halves, over two
 independent splits\quad\tcp*[h]{four fits}\;
 $T\leftarrow\mathbb{E}\|f_1-f_2\|^{2}/(4\hat\sigma_y^{2})$
 \quad\tcp*[h]{Remark~\ref{prop:dof}}\;
}
\tcp{\textbf{decide} whether any weight is beneficial}
$\hat A\leftarrow T(\hat\sigma_y^{2}-\hat\sigma_{yt})+\hat\beta$;\quad
 $\hat D\leftarrow T(\hat\sigma_y^{2}-2\hat\sigma_{yt}+\hat\sigma_t^{2})+\hat\delta_{\mathrm{raw}}$\;
\lIf{$\hat D\le0$ or $\hat A\le0$}{\Return $0$\quad\tcp*[h]{do not distill}}
\tcp{\textbf{choose} the weight, then discount it for its own noise}
$\tilde\lambda \leftarrow \hat A/\hat D$;\quad
 $\hat\lambda\leftarrow\big[\tilde\lambda\big]_{[0,1]}$
 \quad\tcp*[h]{the jackknife below uses the raw ratio $\tilde\lambda$}\;
\If{the teacher's targets go on the unlabeled pairs}{
 $\gamma\leftarrow$ teacher-weighted mean of the spectrum of $S_u$ against
 $S_\ell+\rho_s P$\quad\tcp*[h]{no labels; weighted by $t_u$}\;
 $\hat w\leftarrow\big[\hat A/(\hat D+\gamma\hat A)\big]_{[0,9]}$;\quad
 $\hat\lambda\leftarrow\hat w/(1+\hat w)$
 \quad\tcp*[h]{Proposition~\ref{prop:pair}(iii), $R_0$ dropped}\;
}
$\hat\sigma_{\mathrm{j}},\hat b_{\mathrm{j}}\leftarrow$ jackknife of
 $\hat A-\tilde\lambda\hat D$ over five folds of the same labeled samples, at the
 full-fit $\tilde\lambda$
 \quad\tcp*[h]{a per-fold $\tilde\lambda$ would vanish}\;
$\hat s\leftarrow\hat A^{2}/(\hat A^{2}+\hat\sigma_{\mathrm{j}}^{2}+\hat b_{\mathrm{j}}^{2})$;\quad
 $\hat\lambda_{\mathrm{cont}}\leftarrow\hat s\hat\lambda$
 \quad\tcp*[h]{\emph{shrunk}; the \emph{gated} variant returns $\hat\lambda$}\;
\Return the nearest point of the swept grid $\Lambda$ to $\hat\lambda_{\mathrm{cont}}$
 \quad\tcp*[h]{this is the policy evaluated}
\end{algorithm}

\paragraph{The estimators.}
Algorithm~\ref{alg:rulefull} names each step, and this paragraph fixes the formulas so that a reader reimplements the same quantities.
Write $\langle a,b\rangle$ for $n^{-1}\sum_i a_i^{\top}b_i$, which sums over outputs and averages over samples, so a shared weight sees the summed $A$ and $D$ of Proposition~\ref{prop:cond}.
$S_\ell,S_u$ are sums of outer products and $g_\ell,g_u$ sums of cross-products, so $w$ weights the extra rows against the labeled ones one for one.

\emph{The bridge and $\hat\sigma_t^{2}$.} $\hat q$ is a ridge of $t_u$ on $X_u$ at $\rho_b$.
For $\hat\sigma_t^{2}$ the pair pool is split three times.
A fifth is held out and two disjoint halves of the rest are fitted, giving $\hat q_a$ and $\hat q_b$.
Then $\hat\sigma_t^{2}=\langle t-\hat q_a,\,t-\hat q_b\rangle$ is scored on the held-out fifth, so neither residual is in-sample.
The three repetitions are averaged.

\emph{The labeled scalars.} The labeled fold is split into $K=3$ folds.
For each evaluation fold, two \emph{disjoint} other folds give ridge fits $\hat m_{y,1},\hat m_{y,2}$ at $\rho_s$.
Writing $\hat u_{y,j}=y-\hat m_{y,j}$ and $\hat u_t=t-\hat q$ on that fold, the three scalars are $\hat\sigma_y^{2}=\langle \hat u_{y,1},\hat u_{y,2}\rangle$, $\hat\sigma_{yt}=\tfrac12(\langle \hat u_{y,1},\hat u_t\rangle+\langle \hat u_{y,2},\hat u_t\rangle)$ and $\hat\delta_{\mathrm{raw}}=\langle \hat m_{y,1}-\hat q,\,\hat m_{y,2}-\hat q\rangle$.
Two disjoint copies remove the variance a single fit squared would carry, and they do not make the product unbiased.
Writing $a_j=\hat m_{y,j}-m_y$ on the evaluation fold, and for samples independent across folds, $\mathbb{E}[(y-\hat m_{y,1})(y-\hat m_{y,2})\mid x,\hat m_{y,1},\hat m_{y,2}] =\operatorname{Var}(y\mid x)+a_1a_2$, so each fit's bias survives as a product.
$\hat\delta_{\mathrm{raw}}$ additionally puts one $\hat q$ into both of its factors, so the bridge's error enters it squared.
$\hat\sigma_t^{2}$ uses the two disjoint copies above instead, so its bridge error enters as a product of two different ones.
These are cross-fitted product estimators, not unbiased ones, and exact enumeration on a small ridge confirms the bias is nonzero.
The three evaluation folds are averaged.

\emph{$\hat\beta$.} $\hat m_h$ is a cross-fitted ridge of $y-t_\ell$ on $X_\ell$ at $\rho_s$, five two-fold splits averaged.
$\Sigma$ is the second moment of the student's view over the whole training pool, which reads $X^{b}$ only and so costs no labels.
$\hat\theta$ is the supervised fit on the labeled fold, and $\hat b=-\rho_s MP\hat\theta$.

\emph{$\gamma$.} With $H_\ell=S_\ell+\rho_s P$ and $S_uv_j=\gamma_jH_\ell v_j$, the eigenvectors normalized as in Proposition~\ref{prop:pair} so that $v_j^{\top}H_\ell v_j=1$, the teacher-weighted mean is $\sum_j\gamma_je_j/\sum_je_j$ with $e_j=\|v_j^{\top}g_u\|^{2}$ the teacher's pull in coordinate $j$.
Without that normalization the weights are not determined, since rescaling $v_j$ rescales $e_j$.
When $\sum_je_j$ underflows the rule falls back to $\operatorname{tr}(S_u)/\operatorname{tr}(H_\ell)$.
It uses the teacher's outputs on the pairs and no labels.

\emph{The jackknife.} Five folds of the labeled samples.
Each deleted fold gives $\hat A^{(k)},\hat D^{(k)}$ by refitting the labeled scalars and $\hat\beta$ on the retained samples, with the bridge and $\Sigma$ held fixed.
With $c_k=\hat A^{(k)}-\tilde\lambda\hat D^{(k)}$ at the full-fit raw ratio $\tilde\lambda=\hat A/\hat D$, $\hat\sigma_{\mathrm{j}}^{2}=\tfrac{K-1}{K}\sum_k(c_k-\bar c)^{2}$ and $\hat b_{\mathrm{j}}=(K-1)(\bar c-c_{\mathrm{full}})$.

\emph{One definition.} The weight the rule returns is computed by a single function that the experiments and the table generator both call: abstain when $\hat D\le0$ or $\hat A\le0$, otherwise clip $\hat A/\hat D$ to $[0,1]$, scale it by $\hat s$, and project onto the swept grid.

\emph{Variants by run.} Table~\ref{tab:variants} is the specification per run, because the exceptions are easier to check than to read.
The pooled comparison uses the corresponding labeled-sample variants.

\begin{table}[h]
\centering\scriptsize
\begin{tabular}{llllll}
\toprule
run & estimates & $T$ & weight & shrink applied to & reports\\
\midrule
main ridge, label budgets & $\hat A,\hat D$ & closed form & $[\hat A/\hat D]_{[0,1]}$ & $\hat\lambda$ & policy\\
teacher families & $\hat A,\hat D$ & closed form & $[\hat A/\hat D]_{[0,1]}$ & $\hat\lambda$ & policy\\
student capacity (MLP) & $\hat A,\hat D$ & ridge proxy & $[\hat A/\hat D]_{[0,1]}$ & $\hat\lambda$ & policy\\
main neural (MLP) & $\hat A,\hat D$ & ridge proxy & $[\hat A/\hat D]_{[0,1]}$ & $\hat\lambda$ & policy\\
VGGSound (own samples) & $\hat A,\hat D$ & measured & $[\hat A/\hat D]_{[0,1]}$ & $\hat\lambda$ & policy\\
VGGSound (pairs) & $\hat A,\hat D,\gamma$ & ridge proxy & design-corrected $\hat w$ & $\hat w/(1+\hat w)$ & policy\\
MIMIC (pairs) & $\hat A,\hat D,\gamma$ & measured, else proxy & design-corrected $\hat w$ & $\hat w/(1+\hat w)$ & policy\\
cross-entropy (Table~\ref{tab:ce}) & $\hat A,\hat D$ & closed form & clipped to the grid & $\cdot$ & policy\\
unlabeled pairs, scorecard & $\hat A,\hat D$ & closed form & fixed $\lambda=0.5$ & $\cdot$ & alarm only\\
pair law (Table~\ref{tab:pairlaw}) & $\hat A,\hat D,\gamma$ & closed form & design-corrected $\hat w$ & $\cdot$ & policy\\
withheld pretrained pairs & $\hat A,\hat D,\gamma$ & closed form & design-corrected $\hat w$ & $\hat w$, then $\hat w/(1+\hat w)$ & policy\\
end-to-end CNNs & $\cdot$ & $\cdot$ & $\cdot$ & $\cdot$ & gain and loss only\\
\bottomrule
\end{tabular}
\caption[The rule's variants, by run]{\textbf{The rule's variants, by run.}
Where shrinkage is applied matters: shrinking $\hat w$ and then converting gives
$\hat s\hat w/(1+\hat s\hat w)$, while shrinking the converted weight gives
$\hat s\hat w/(1+\hat w)$, and at $\hat s=1/2$, $\hat w=1$ those are $1/3$ and
$1/4$. The end-to-end rows estimate no scalars and carry no policy arm.}
\label{tab:variants}
\end{table}

\emph{Edge cases and evaluation.} $\hat D\le0$ returns $0$, as does $\hat A\le0$.
The measured-$T$ branch is undefined when $\hat\sigma_y^{2}$ is at or below zero, and is not attempted below $24$ samples; in either case the rule falls back to the closed-form $T$.
The projection $\Pi_\Lambda$ is part of the policy rather than a reporting convenience.
Every arm in this paper is scored at a grid point, so no student is trained off the grid, and a small positive $\hat\lambda_{\mathrm{cont}}$ can project to $0$ and abstain.
With $\hat A=0.1$, $\hat D=1$ and $\hat\sigma_{\mathrm{j}}^{2}+\hat b_{\mathrm{j}}^{2}=0.04$ the continuous weight is $0.02$ and the deployed one is $0$, while at $\hat D=0.1$ it is $0.2$ and survives.
A continuous weight equidistant from two grid points takes the smaller, so the projection is a function and ties fall toward abstaining.

\emph{Which weight each number reports.} Every risk number in the paper is the projected weight's.
Among the weight statistics, the compression analysis of Appendix~\ref{app:weight} uses $\hat\lambda_{\mathrm{cont}}$, since projection would confound the spread it measures with the grid's, while the decomposition of Table~\ref{tab:decompose} uses the projected weight, which is the one deployed.
The over- and under-distilling counts are reported at each stage separately, because the answer depends on the stage: the clipped proposal $[\hat A/\hat D]_{[0,1]}$, the shrunk continuous weight $\hat s\hat\lambda$, and the projected weight are three different statistics and Appendix~\ref{app:weight} gives all three.

\section{Proofs}
\label{app:proofs}

\paragraph{Proposition~\ref{prop:cond}.}
Since $\theta^{*}$ solves the normal equations $\mathbb{E}[x_0^{b}(y_0-(x_0^{b})^{\top}\theta^{*})]=0$, expanding $\mathcal{R}(\theta)$ about $\theta^{*}$ leaves no cross term, so $\mathcal{R}(\theta)-\mathcal{R}(\theta^{*})=\|\theta-\theta^{*}\|_{\Sigma}^{2}$.
Write the mixed estimator's error as $b+Lu_y-\lambda(Lm_h+Lu_h)$ and expand $\|\cdot\|_{\Sigma}^{2}$.
Taking expectations, the risk is $R(\lambda)-\mathcal{R}(\theta^{*})=R_0-2\lambda A+\lambda^{2}D$ with $R_0=b^{\top}\Sigma b+\operatorname{tr}(K\Omega_{yy})$, $A=b^{\top}\Sigma Lm_h+\operatorname{tr}(K\Omega_{yh})$ and $D=m_h^{\top}Km_h+\operatorname{tr}(K\Omega_{hh})$.
Subtracting from the value at $\lambda=0$ gives \eqref{eq:gain}.
Imposing homoscedastic moments gives \eqref{eq:kd}.
The identity holds coordinatewise for multiple outputs because $\Sigma$ acts on the output index trivially.

\paragraph{Proposition~\ref{prop:suff}.}
\Eqref{eq:kd} writes $A$ and $D$ in the six scalars, so $G(\lambda)=2\lambda A-\lambda^{2}D$ and $\lambda^{*}=[A/D]_{[0,1]}$ are functions of them alone.

\paragraph{Remark~\ref{prop:asym}.}
Completing the square in \eqref{eq:gain} gives \eqref{eq:regret}, which is $G(\lambda^{*})-G(\lambda)=D(\lambda-\lambda^{*})^{2}$, and dividing \eqref{eq:gain} by $G(\lambda^{*})=A^{2}/D$ gives $2z-z^{2}$.

\paragraph{Monotonicity in the scale of the discrepancy.}
Under the conditions of Corollary~\ref{cor:sameview}, replacing $\psi$ by $c\psi$ with $c>1$ does not increase $\lambda^{*}$, since $\beta$ scales with $c$ and $\delta$ with $c^{2}$.
The clip is not cosmetic here: the unclipped ratio rises before it falls whenever $\beta>0$, which is why the statement is about $\lambda^{*}$ and not about $A/D$.
Fix the student, so $a=T\sigma_y^{2}>0$, $b$ and $L$ are fixed, and scale the discrepancy $m_y-t$ along a fixed direction by a size $c>0$.
Because $L$ is linear the filtered discrepancy scales with it, $\psi=c\,\psi_0$ for a fixed $\psi_0$.
Then $\beta=c\beta_0$ with $\beta_0=b^{\top}\Sigma\psi_0$, and $\delta=c^{2}\delta_0$ with $\delta_0=\psi_0^{\top}\Sigma\psi_0>0$, so $\lambda^{*}(c)=[f(c)]_{[0,1]}$ with $f(c)=(a+c\beta_0)/(a+c^{2}\delta_0)$ and $f(0)=1$.

The sign of $f'(c)$ is the sign of $N(c)=a\beta_0-2ac\delta_0-c^{2}\beta_0\delta_0$.
Suppose $0<f(c)<1$, which is where the clip is inactive.
From $f(c)<1$ and $c>0$ we get $\beta_0<c\delta_0$, hence $\beta_0-2c\delta_0<-c\delta_0<0$ and $a(\beta_0-2c\delta_0)<-ac\delta_0$.
Therefore $N(c)<-ac\delta_0-c^{2}\beta_0\delta_0=-c\delta_0\,(a+c\beta_0)$, and $f(c)>0$ makes $a+c\beta_0>0$, so $N(c)<0$.
Thus $f$ is strictly decreasing wherever it lies in $(0,1)$.

It remains to show that the clipped weight cannot return.
If $\beta_0\ge0$ then $a+c\beta_0>0$ for all $c$, so $f>0$ throughout and $f\to0$.
If $\beta_0<0$ then $f$ reaches $0$ at $c=a/|\beta_0|$ and $a+c\beta_0<0$ beyond it, so $f<0$ and the clip holds it at $0$.
With $f(0)=1$, $\lambda^{*}$ is therefore $1$ until $f$ first falls below $1$, strictly decreasing until it reaches $0$, and $0$ after.
The unclipped $f$ is \emph{not} monotone: $N(0)=a\beta_0>0$ whenever $\beta_0>0$, so $f$ rises above $1$ before falling, which is why the statement is about $\lambda^{*}$ and not about $A/D$.

\paragraph{Accuracy is not sufficient even in the same-view case.}
Take a balanced design $x_i\in\{-1,+1\}$ with $n=8$, $Y\mid x\sim\mathrm{Bernoulli}(\tfrac12+\tfrac x4)$, a known intercept $\tfrac12$ and a ridge penalty $8$ on the slope, and compare the two same-view teachers $t_1(x)=\tfrac12+\tfrac x8$ and $t_2(x)=\tfrac12+\tfrac{3x}8$.
Both have squared risk $\tfrac{13}{64}$ and the same accuracy at threshold $\tfrac12$.
Their filtered discrepancies are $\psi_1=\tfrac1{16}$ and $\psi_2=-\tfrac1{16}$, so $\beta_1=-\tfrac1{128}$ and $\beta_2=+\tfrac1{128}$ against a common $T\sigma_y^{2}=\tfrac3{512}$ and $\delta=\tfrac1{256}$, giving $A_1=-\tfrac1{512}$ and $A_2=\tfrac7{512}$ with $D=\tfrac5{512}$.
The optimal weights are $0$ and $1$.
The two discrepancies point in opposite directions, so this is consistent with the monotonicity above, which fixes the direction.

\paragraph{Theorem~\ref{thm:lower}.}
The construction in full.
Take an even balanced design $x_i\in\{-1,+1\}$, a known intercept $1/2$ and a ridge penalty $n$ on the slope, so that the fitted slope is $(2n)^{-1}\sum_i x_i(y_i-1/2)$, with the test covariate balanced as well.
In problem $-$, $Y\mid x\sim\mathrm{Bernoulli}(1/2+x/4)$ and $t=1/2$.
In problem $+$, $Y\mid x\sim\mathrm{Bernoulli}(1/2-x/4)$ and $t=1/2-x/2$.
The teacher, the supervised student and every mixed student predict in $[0,1]$.

Both problems have filtered discrepancy $\psi=1/8$ and baseline slope biases $-1/8$ and $+1/8$.
Substituting into \eqref{eq:kd} gives $A_\mp=\kappa\mp\nu$ and $D=\kappa+\nu$ with $\nu=1/64$ and $\kappa=3/(64n)$, so $A_-<0$ for every even $n>3$ and that problem's optimum is $0$ while the other's is $1$.
The respective regrets at a common decision $\lambda$ are $2(\nu-\kappa)\lambda+(\nu+\kappa)\lambda^{2}$ and $(\nu+\kappa)(1-\lambda)^{2}$.
The former increases and the latter decreases on $[0,1]$, and they intersect at $\lambda_{\dagger}=(1+3/n)/4$, and their common value, $c_n=2(\nu-\kappa)\lambda_{\dagger}+(\nu+\kappa)\lambda_{\dagger}^{2} =9(n-1)^{2}(n+3)/(1024n^{3})$, is the minimax regret, which tends to $9/1024$.
Every selector reading the agreed quantities incurs at least $c_n$ in the worse of the two problems, and the selector that plays $\lambda_{\dagger}$ attains it.
Everything obtainable in the problem whose optimum is $1$ is $G(\lambda^{*})=\nu+\kappa\to1/64$, which is the scale the bound should be read against, and as a share of that gain the bound is $9(n-1)^{2}/(16n^{2})$, tending to $9/16$.
For randomized weights, both expected regrets are at least their values at $\mathbb{E}\lambda$ by convexity.
Teacher risk is $\sigma_y^{2}+\delta_{\mathrm{raw}}=1/4$ in both problems, and the supervised squared bias and variance
also coincide. For $n=8$ the bound is $4851/524288$, which is $43\%$ of the
$\nu+\kappa=11/512$ obtainable there.
That share rises with $n$ and stays below its limit $9/16$ at every finite even $n>3$, because $\nu+\kappa$ approaches $1/64$ from above while the bound approaches $9/1024$.

\paragraph{Theorem~\ref{thm:lower2}.}
The design is $X=(-1,0,1)^{\top}$ with one observation per point and $x_0$ uniform on the same three values, so $\Sigma=\tfrac23$.
The student minimizes $\tfrac13\|y-X\theta\|^{2}+\theta^{2}$, giving $L=(-\tfrac15,0,\tfrac15)$ and $T=\operatorname{tr}(L^{\top}\Sigma L)=\tfrac4{75}$.
The single teacher is $t(x)=(\tfrac15,\tfrac15,\tfrac45)$, and $y\mid x$ is Bernoulli with mean $m_-=(\tfrac12,\tfrac1{20},\tfrac1{20})$ in problem $-$ and $m_+=(\tfrac1{20},\tfrac{19}{20},\tfrac12)$ in problem $+$.

Those means give conditional variances $(\tfrac14,\tfrac{19}{400},\tfrac{19}{400})$ and $(\tfrac{19}{400},\tfrac{19}{400},\tfrac14)$, which are not constant across samples.
The row-moment condition behind \eqref{eq:kd} therefore fails here, and the noise term is computed from $\Omega_{yy}$ directly, as $\operatorname{tr}(K\Omega_{yy})=\tfrac{119}{15000}$ in both problems, rather than as $T\sigma_y^{2}=\tfrac{23}{3750}$.
Everything else follows by direct computation.
Both problems have the row-average conditional variance $\bar\sigma_y^{2}=\tfrac{23}{200}$, written with a bar because it is not the common per-row variance $\sigma_y^{2}$ of Section~\ref{sec:identity}, $\sigma_{yt}=\sigma_t^{2}=0$ because the teacher is a function of $x$, $\delta_{\mathrm{raw}}=\tfrac9{40}$, supervised excess risk $\tfrac{241}{12000}$ and teacher risk $\tfrac{17}{50}$, all identical.
They differ in $\beta$, equal to $-\tfrac{189}{10000}$ and $+\tfrac{27}{10000}$, and in $\delta$, equal to $\tfrac{147}{5000}$ and $\tfrac3{5000}$, so $A=-\tfrac{329}{30000}$ and $+\tfrac{319}{30000}$ against $D=\tfrac{14}{375}$ and $\tfrac{16}{1875}$.
Everything obtainable in problem $+$ is $G(1)=\tfrac{191}{15000}$.
The two problems share the distribution of $(x,t)$ by construction, so any functional of that distribution agrees between them.

The minimax step differs from Theorem~\ref{thm:lower}'s, because here $A/D=319/256>1$ in problem $+$, so that problem's optimum is the clipped weight $1$ and everything obtainable in it is $G(1)=2A-D$ rather than $A^{2}/D$.
The two regrets at a common decision $\lambda$ are $\tfrac{329}{15000}\lambda+\tfrac{14}{375}\lambda^{2}$ and $\tfrac{191}{15000}-\tfrac{319}{15000}\lambda+\tfrac{16}{1875}\lambda^{2}$, both convex, so a randomized weight cannot beat its own mean.
They cross at $\lambda=\sqrt{1302}/36-\tfrac34$, where the common value is
$68131/1620000-511\sqrt{1302}/540000\approx0.007911$, which is $62.1\%$ of
$\tfrac{191}{15000}$.
The students fitted in the two problems have slope means $-\tfrac9{100}$ and $+\tfrac9{100}$, the realized slope taking one of $-\tfrac15,0,\tfrac15$, which is why criteria reading the fitted student are not covered.

\paragraph{Two limits of the theorems.}
The asymptotic statement retains a fixed population regularization, so it is not a lower bound for consistent ridge with a vanishing penalty.
And an algorithm that observes labels, such as a validation sweep, is not restricted to the information shared in these constructions, which is why Section~\ref{sec:exp-policy} compares against a sweep by measurement rather than by theorem.
In the second construction the shared $\delta_{\mathrm{raw}}$ pins neither of the two quantities that separate the problems, and Theorem~\ref{thm:lower} holds $\delta$ equal as well, so there $\beta$ is the only difference.

\section{Extensions}
\label{app:extend}

\begin{proposition}[Regret at a mis-specified weight]
\label{prop:price}
Deciding not to distill when one should costs $D\lambda^{*2}=A^{2}/D$. For any
$\varepsilon$ with $(1+\varepsilon)\lambda^{*}\in[0,1]$, distilling at
$\lambda=(1+\varepsilon)\lambda^{*}$ costs $\varepsilon^{2}A^{2}/D$. Their ratio
is exactly $\varepsilon^{2}$, with no approximation and no condition beyond
$D>0$ and $\lambda^{*}=A/D\in(0,1]$.
\end{proposition}

\begin{remark}[An accurate teacher bounds the term that can flip the decision]
\label{rem:betabound}
Under the conditions of Proposition~\ref{prop:cond}, Cauchy--Schwarz on
$\beta=b^{\top}\Sigma\psi$ gives
\[
  |\beta|\;\le\;\|b\|_{\Sigma}\,\|\psi\|_{\Sigma}
  \;=\;\sqrt{\big(R_0-\operatorname{tr}(K\Omega_{yy})\big)\,\delta},
  \qquad
  \delta=m_h^{\top}Km_h\;\le\;n\|K\|_{2}\,\delta_{\mathrm{raw}} .
\]
In the same-view case of Corollary~\ref{cor:sameview} the teacher's squared risk
on the training design is $\sigma_y^{2}+\delta_{\mathrm{raw}}$, so a teacher whose risk is close to the
label noise has a small $\delta_{\mathrm{raw}}$ and therefore a small $|\beta|$.
Then $A$ lies within that bound of $T(\sigma_y^{2}-\sigma_{yt})$, and its sign
agrees with that term whenever the term's magnitude exceeds the bound.
\end{remark}

Teacher accuracy is therefore informative about the decision without determining it.
Theorem~\ref{thm:lower} lives where the alignment can change the sign of $A$, its two problems sharing the teacher's risk while $\beta$ changes sign.

\begin{proposition}[Declining to distill, and shrinkage as a restricted family]
\label{prop:shrink}
Let $\lambda^{*}=A/D\in(0,1]$ and let
$\mu_\lambda=\mathbb{E}\hat\lambda-\lambda^{*}$ and
$\tau_\lambda^{2}=\mathbb{E}[(\hat\lambda-\lambda^{*})^{2}]$ be the bias and the
mean squared error of the plug-in weight $\hat\lambda=\hat A/\hat D$, assumed
finite. Then (i) distilling at $\hat\lambda$ has expected curve regret
$D\tau_\lambda^{2}$ against an abstain regret of $A^{2}/D$, so declining
dominates exactly when $D\tau_\lambda>|A|$; and (ii) over the family
$\lambda=s\hat\lambda$ with $s$ fixed,
\[
  \mathbb{E}(s\hat\lambda-\lambda^{*})^{2}
  =(1-s)^{2}\lambda^{*2}+s^{2}\tau_\lambda^{2}
   -2s(1-s)\lambda^{*}\mu_\lambda ,
\]
so the first two terms upper-bound the error on $s\in[0,1]$ whenever
$\lambda^{*}$ and $\mu_\lambda$ share a sign, and that bound is minimized at
$s^{\star}=\lambda^{*2}/(\lambda^{*2}+\tau_\lambda^{2})$, which satisfies
$s^{\star}\le1/2$ exactly when declining weakly dominates.
\end{proposition}

\paragraph{Proofs of Propositions~\ref{prop:price} and~\ref{prop:shrink}.}
Both follow from \eqref{eq:regret}.
Setting $\lambda=0$ gives the abstain regret $A^{2}/D$, and setting $\lambda=(1+\varepsilon)\lambda^{*}$ gives $\varepsilon^{2}A^{2}/D$, so the ratio is $\varepsilon^{2}$.
Part (i) is $D\tau_\lambda^{2}$ against $A^{2}/D=D\lambda^{*2}$.
For Proposition~\ref{prop:shrink}(ii), decompose $\mathbb{E}(s\hat\lambda-\lambda^{*})^{2} =s^{2}\operatorname{Var}(\hat\lambda)+\big((s-1)\lambda^{*}+s\mu_\lambda\big)^{2}$ and expand the square, using $\tau_\lambda^{2}=\operatorname{Var}(\hat\lambda)+\mu_\lambda^{2}$.
The subtracted term $2s(1-s)\lambda^{*}\mu_\lambda$ is non-negative on $s\in[0,1]$ when $\lambda^{*}\mu_\lambda\ge0$, since $s(1-s)\ge0$ there, so dropping it leaves an upper bound.
Differentiating the bound in $s$ gives $s^{\star}=\lambda^{*2}/(\lambda^{*2}+\tau_\lambda^{2})$, and $s^{\star}\le1/2$ rearranges to $\lambda^{*2}\le\tau_\lambda^{2}$, which is (i).
This is a statement about a fixed $s$ chosen with $\lambda^{*}$ and $\tau_\lambda$ known.
It motivates the shrinkage form the rule ships, and does not carry over to it, because the shipped factor is random, is computed from the same data, and does not come with $\lambda^{*}\mu_\lambda\ge0$.

The rule cannot evaluate $\tau_\lambda$, and substitutes the jackknife variance $\hat\sigma_{\mathrm{j}}^{2}$ and bias $\hat b_{\mathrm{j}}$ of $\hat A-\tilde\lambda\hat D$ for the raw ratio $\tilde\lambda=\hat A/\hat D$, recomputing $\hat A$ and $\hat D$ on each fold while holding $\tilde\lambda$ at its full-fit value, since a per-fold $\tilde\lambda$ would make the contrast vanish identically.
That substitution gives a hard-gate threshold $|\hat A|<\sqrt{\hat\sigma_{\mathrm{j}}^{2}+\hat b_{\mathrm{j}}^{2}}$ and a shrinkage factor $\hat s=\hat A^{2}/(\hat A^{2}+\hat\sigma_{\mathrm{j}}^{2}+\hat b_{\mathrm{j}}^{2})$, and the deployed rule uses the second, with Table~\ref{tab:gate} measuring it against the first.

Even with the denominator fixed at $D$, so that $D^{2}\tau_\lambda^{2}=\operatorname{Var}(\hat A)+(\mathbb{E}\hat A-A)^{2}$ exactly, a resampling estimate does not recover the second term: a bias shared by every resample, as a persistent nuisance or regularization bias is, is invisible to the jackknife however large its variance estimate.
The jackknife approximates estimation variability and the part of the bias that moves with the sample, and Section~\ref{sec:exp} measures whether the rule using it dominates.

\paragraph{The gap between the curve and the policy.}
Propositions~\ref{prop:price} and~\ref{prop:shrink} are about regret on the gain curve.
Writing $a_{\mathcal{D}}=(Ly-\theta^{*})^{\top}\Sigma Lh$ and $d_{\mathcal{D}}=\|Lh\|_{\Sigma}^{2}$ for the sample quantities whose means are $A$ and $D$, a policy that selects $\hat\lambda$ on the same draw has expected gain $2\mathbb{E}[\hat\lambda a_{\mathcal{D}}]-\mathbb{E}[\hat\lambda^{2}d_{\mathcal{D}}]$, which differs from $\mathbb{E}[G(\hat\lambda)]$ by
\[
  2\operatorname{Cov}(\hat\lambda,a_{\mathcal{D}})
  -\operatorname{Cov}(\hat\lambda^{2},d_{\mathcal{D}}) .
\]
Cross-fitting the nuisances keeps each out of the samples it is applied to, which gives independence when those samples are independent across folds, and does not make this covariance vanish, and nothing here bounds it: the sign of the realized gain can differ from the frozen curve's, which is why Section~\ref{sec:exp} establishes the policy claim by measurement and Appendix~\ref{app:reuse} compares the two protocols directly.

\revision{%
Both covariances vanish when the weight does not depend on the samples the student trains on, and Proposition~\ref{prop:shrink}(i) then holds exactly for the trained student.

\begin{corollary}[Proposition~\ref{prop:shrink}(i) for a weight estimated on independent samples]
\label{cor:split}
Split the student's labeled samples into an estimation set and a training set, and train the student on the training set alone.
Let $A$, $D$ and $G$ be the quantities of Proposition~\ref{prop:cond} for this student, with $D>0$ and $\lambda^{*}=A/D\in(0,1]$.
Let $\hat\lambda\in[0,1]$ be a weight computed without the labels and teacher outputs of the training set, and suppose that, given the training inputs $X^{b}$, these labels and teacher outputs are independent of $\hat\lambda$.
Then the student trained at $\hat\lambda$ has expected gain $\mathbb{E}[G(\hat\lambda)]$ over the student trained on the training labels alone, and its expected regret is exactly $D\tau_\lambda^{2}$ with $\tau_\lambda^{2}=\mathbb{E}[(\hat\lambda-\lambda^{*})^{2}]$.
Declining to distill therefore dominates exactly when $D\tau_\lambda>|A|$, as in Proposition~\ref{prop:shrink}(i).
\end{corollary}

\paragraph{Proof of Corollary~\ref{cor:split}.}
For the student trained on the training set at a fixed weight $\lambda$, expanding $\|L(y-\lambda h)-\theta^{*}\|_{\Sigma}^{2}$ gives the excess risk $\|Ly-\theta^{*}\|_{\Sigma}^{2}-2\lambda a_{\mathcal{D}}+\lambda^{2}d_{\mathcal{D}}$, where $a_{\mathcal{D}}$ and $d_{\mathcal{D}}$ are the sample quantities above, computed on the training set.
The proof of Proposition~\ref{prop:cond} gives $\mathbb{E}a_{\mathcal{D}}=A$ and $\mathbb{E}d_{\mathcal{D}}=D$.
Since $a_{\mathcal{D}}$ and $d_{\mathcal{D}}$ are functions of the labels and teacher outputs of the training set, the independence gives $\mathbb{E}[\hat\lambda a_{\mathcal{D}}]=A\,\mathbb{E}\hat\lambda$ and $\mathbb{E}[\hat\lambda^{2}d_{\mathcal{D}}]=D\,\mathbb{E}\hat\lambda^{2}$.
Both covariances above therefore vanish, and the expected gain is $2A\,\mathbb{E}\hat\lambda-D\,\mathbb{E}\hat\lambda^{2}=\mathbb{E}[G(\hat\lambda)]$.
Taking the expectation of \eqref{eq:regret} at $\lambda=\hat\lambda$ gives the regret $\mathbb{E}[G(\lambda^{*})-G(\hat\lambda)]=D\tau_\lambda^{2}$, against the abstain regret $G(\lambda^{*})=A^{2}/D$, and $D\tau_\lambda^{2}>A^{2}/D$ exactly when $D\tau_\lambda>|A|$.
When $A\le0$, so that the optimal weight is $0$, the same expectation gives $\mathbb{E}[G(0)-G(\hat\lambda)]=D\,\mathbb{E}\hat\lambda^{2}-2A\,\mathbb{E}\hat\lambda\ge D\,\mathbb{E}\hat\lambda^{2}$.

The guarantee has a price in labels.
Here $A$, $D$ and the supervised baseline belong to the student trained on the smaller training set, so a small regret against this curve does not imply a larger gain than reusing every label at a fixed budget.
}

\begin{remark}[$T$ is measurable under a variance-scaling hypothesis]
\label{prop:dof}
Under the common row-moment conditions of \eqref{eq:kd},
Proposition~\ref{prop:cond} makes the student's variance contribution exactly
$T\sigma_y^{2}$. Fit the student on two disjoint halves of the labeled fold,
giving $f_1$ and $f_2$, for which
\[
  \mathbb{E}\|f_1-f_2\|^{2}=\|\mathbb{E}f_1-\mathbb{E}f_2\|^{2}
  +\operatorname{Var}f_1+\operatorname{Var}f_2
  -2\operatorname{tr}\operatorname{Cov}(f_1,f_2)
\]
in general. Assume (i) $\mathbb{E}f_1=\mathbb{E}f_2$, (ii)
$\operatorname{Var}f_1=\operatorname{Var}f_2=\operatorname{Var}_{n/2}$ with
$\operatorname{Cov}(f_1,f_2)=0$, and (iii)
$\operatorname{Var}_{n/2}=2\operatorname{Var}_{n}$. Then
$\mathbb{E}\|f_1-f_2\|^{2}=2\operatorname{Var}_{n/2}$ and
$T_n=\mathbb{E}\|f_1-f_2\|^{2}/(4\sigma_y^{2})$.
\end{remark}

$T$ can therefore be measured on the deployed student rather than assumed from a proxy, under three hypotheses that are not automatic.
Equal means alone are not enough, and (ii) holds for two disjoint halves only when the fits share no randomness, no nuisance estimate and no group.
A ridge whose penalty is held fixed instead of scaling with $n$ violates (iii), so the measurement is a calibration under a stated scaling rather than an exact reading of $T$ for an arbitrary student.

The measurement costs two extra fits of the student per repetition, four at the default, and no labels beyond the ones it is already training on.
Table~\ref{tab:scale} reports what it decides at $n=20{,}000$.

\begin{proposition}[The pair setting, where the design moves with the weight]
\label{prop:pair}
Put the teacher's targets on $n_u$ unlabeled pairs weighted by $w\ge0$, so that
$\hat\theta(w)=(S_\ell+wS_u+\rho_s P)^{-1}(g_\ell+wg_u)$ with $S_\ell,g_\ell$ the
labeled rows' second moment and cross-moment, $S_u$ the design mass the extra
rows add and $g_u$ the pull their targets exert. Assume $S_\ell+\rho_s P\succ0$
and let $\gamma_1\le\dots\le\gamma_d$ solve the generalized eigenproblem
$S_uv=\gamma(S_\ell+\rho_s P)v$ with $\rho_s$ the student's own penalty, let $V$
collect the eigenvectors, and write $N=V^{\top}\Sigma V$ and $\sigma_j=N_{jj}$.
Normalize $V$ so that $V^{\top}(S_\ell+\rho_s P)V=I$, let
$\mathcal{E}(w)=\mathbb{E}\|\hat\theta(w)-\theta^{*}\|_{\Sigma}^{2}$ be the
expected excess risk, and let
$Q(w)=R_0-2A_{\mathrm{p}}w+D_{\mathrm{p}}w^{2}$ with the coefficients defined in
(i). Then
\begin{enumerate}
\item[(i)] \emph{(the estimator decouples, with no condition on the spectrum)}
 write $u=V^{\top}(g_\ell-(S_\ell+\rho_s P)\theta^{*})$ for the supervised error and
 $r=V^{\top}(g_u-S_u\theta^{*})$ for the teacher's pull, both in the generalized
 coordinates. Then
 $\hat\theta(w)-\theta^{*}=V\zeta$ with $\zeta_j=(u_j+wr_j)/(1+w\gamma_j)$, and
 $\mathcal{E}(w)=\mathbb{E}[\zeta^{\top}N\zeta]$ exactly, for every $N$. The
 coefficients of $Q$ are the pair-specific moments
 $R_0=\mathbb{E}[u^{\top}Nu]$, which is the supervised excess risk,
 $A_{\mathrm{p}}=-\mathbb{E}[u^{\top}Nr]$ and
 $D_{\mathrm{p}}=\mathbb{E}[r^{\top}Nr]$. The coordinatewise form
 $\mathcal{E}(w)=\mathbb{E}\sum_j\sigma_j\zeta_j^{2}$ holds when $N$ is diagonal,
 which is the case when the test metric is proportional to $S_\ell+\rho_s P$ and
 in particular for an isotropic design, and otherwise with a pathwise error of
 \[
   \Big|\zeta^{\top}N\zeta-\sum_j\sigma_j \zeta_j^{2}\Big|\;\le\;
   \big\|N-\operatorname{diag}N\big\|_{2}\,\|\zeta\|_{2}^{2};
 \]
\item[(ii)] \emph{(a two-sided bracket, under the diagonal metric of (i))}
 $Q(w)/(1+\gamma_d w)^{2}\le \mathcal{E}(w)\le Q(w)/(1+\gamma_1 w)^{2}$ for all
 $w\ge0$, since each term of (i) is decreasing in $\gamma_j$; and
\item[(iii)] \emph{(exact collapse)} if the $\gamma_j$ share a common value
 $\gamma$ then $(1+w\gamma_j)^{-1}$ factors out of $\zeta$, so
 $\mathcal{E}(w)=Q(w)/(1+\gamma w)^{2}$ for every $N$, and the $w^{2}$ terms
 cancel in the stationarity condition, whose closed-form root is
 $w^{\star}=(A_{\mathrm{p}}+\gamma R_0)/(D_{\mathrm{p}}+\gamma A_{\mathrm{p}})$.
 That root is the minimizer when $D_{\mathrm{p}}+\gamma A_{\mathrm{p}}>0$ and it
 lands in the admissible range. Otherwise the infimum is at an endpoint of that
 range, and on the unbounded domain $[0,\infty)$ it may be approached only as
 $w\to\infty$.
\end{enumerate}
\end{proposition}

\paragraph{Reading the three parts.}
The generalized coordinates of (i) aggregate rather than coincide with the $u_y$ and $m_h$ of Section~\ref{sec:identity}.
Its error bound splits the two sources cleanly, since $\|N-\operatorname{diag}N\|_{2}$ is built from the two designs and the test moment alone while $\|\zeta\|_{2}^{2}$ carries the labels, the teacher and $\theta^{*}$.
The bracket of (ii) can fail without its diagonal metric, and a two-coordinate metric with off-diagonal $-9/10$ breaks the upper bound already at $w=1$.
The endpoint case of (iii) is why the rule searches a bounded range.

\paragraph{The pair setting is not the labeled-sample one.}
This is a different problem from the one Section~\ref{sec:identity} analyzes, and the two should not be run together.
Labeled-row mixing holds the design fixed and moves the target, which is why the quadratic is exact there.
Pair training adds teacher-supervised rows, so the design moves with the weight.
Taking $\gamma=0$ here does not recover the first, because all the generalized eigenvalues vanish only when $S_u=0$, and then $X_u=0$ and $g_u=0$ as well, so there is no teacher term left.
The two weights are also different parameters: the experiments put weight $w=\lambda/(1-\lambda)$ on the extra rows, so $w$ ranges over $[0,\infty)$ where $\lambda$ ranges over $[0,1)$.

\paragraph{What the measurements add.}
The condition in (i) is not a technicality, and the measurements show its effect directly.
On an isotropic design, where the condition holds by construction, the law fits at $R^{2}=1.000000$, and on real features, where $V^{\top}\Sigma V$ is not diagonal, the best collapse reaches $0.9428$.
Two things separate those numbers, off-diagonal mass and spectral spread, and the second alone is enough, since a spread spectrum is not represented by any single $\gamma$ even when $N$ is diagonal.
The spectrum itself is a property of the two \emph{designs} and costs no labels and no student fit, though the summary the rule picks from it is weighted by the teacher's outputs, so the summary is label-blind rather than design-only.
And part (ii) is what makes a single $\gamma$ usable \emph{under the diagonal metric it assumes}, because there it places the truth between two curves of the same family.
On the real features, where $N$ is not diagonal, that bracket does not apply and the collapse is an empirical approximation, which is what Table~\ref{tab:pairlaw} measures.

\paragraph{The two substitutions the rule makes.}
The shipped rule makes two substitutions on top of that collapse, and neither is a consequence of the proposition.
It estimates $A_{\mathrm{p}}$ and $D_{\mathrm{p}}$ by the labeled-sample scalars $\hat A$ and $\hat D$ of Section~\ref{sec:method}, which are computed on the labeled samples and are not the pair coefficients of (i), and it drops the $R_0$ term in (iii) and uses $\hat A/(\hat D+\gamma\hat A)$.
Dropping $R_0$ is a conservative approximation and not a limit of \eqref{eq:gain}, since $A_{\mathrm{p}}^{2}\le R_0D_{\mathrm{p}}$ forbids sending $R_0$ to zero at fixed $A_{\mathrm{p}}$, and $R_0$ carries the baseline's bias as well as its variance, so what the substitution gives up is not only the variance the extra rows remove.
It is also the side the measurements support, because keeping the term selects a mean weight of $1.063$ against an optimum of $0.160$, so it overshoots by nearly seven times and saturates at the top of the grid.
Table~\ref{tab:pairlaw} reports what the two substitutions together are worth.

\begin{proposition}[A local quadratic surrogate for smooth losses]
\label{prop:metric}
Let the student minimize a twice-differentiable loss $\ell$ with a linear
predictor and population risk $\mathcal{R}_\ell$.
\begin{enumerate}
\item[(i)] \emph{(the population statement)} at a local minimum $\theta_\ell$,
 write $H=\tfrac12\nabla^{2}\mathcal{R}_\ell(\theta_\ell)$, which for a linear
 predictor is half the Gauss--Newton matrix and returns $\Sigma$ for squared
 loss. A local minimum gives $H\succeq0$, which a stationary point does not, and
 the excess risk of $\theta$ is
 $\|\theta-\theta_\ell\|_H^{2}+o(\|\theta-\theta_\ell\|^{2})$.
\item[(ii)] \emph{(the fixed quadratic surrogate)} the rule does not have
 $\theta_\ell$, and freezes the curvature at a pilot fit instead, giving a
 quadratic surrogate $Q$ whose half-Hessian $J$ we require to satisfy
 $J\succeq0$. The optimum is read as in Proposition~\ref{prop:cond} where
 $D>0$. Along the path
 $\hat\theta_\lambda=\hat\theta_0-\lambda Lh$, which is affine in $\lambda$,
 \[
   Q(\hat\theta_0)-Q(\hat\theta_\lambda)
   =\lambda\,\nabla Q(\hat\theta_0)^{\top}Lh-\lambda^{2}\|Lh\|_{J}^{2}
 \]
 \emph{exactly}, with no remainder. Taking expectations recovers
 \eqref{eq:gain} with $2A=\mathbb{E}[\nabla Q(\hat\theta_0)^{\top}Lh]$ and
 $D=\mathbb{E}\|Lh\|_{J}^{2}$, both under the pilot's own conditioning. When
 the pilot sits at the surrogate's minimizer $\theta_Q$ the numerator collapses
 to $b_Q^{\top}J Lm_h+\operatorname{tr}(L^{\top}JL\,\Omega_{yh})$ with
 $b_Q=\mathbb{E}[\hat\theta_0]-\theta_Q$, which is Proposition~\ref{prop:cond}'s
 form centred at $\theta_Q$ rather than at the squared-loss $\theta^{*}$.
\end{enumerate}
The gain in (ii) is the surrogate's, not the loss's, and $J$ need not equal the
$H$ of (i) unless the pilot is at $\theta_\ell$.
\end{proposition}

\paragraph{What $J\succeq0$ buys.}
The condition makes $\|\cdot\|_J$ a seminorm and $D\ge0$.
A population local minimum supplies it and an arbitrary pilot does not, and without it the displayed identity still holds while the norm reading of $\|\cdot\|_J$ and the clipped optimum do not.
The case $D=0$ is then decided by the sign of $A$ at the endpoints, since the squared-risk implication $D=0\Rightarrow A=0$ does not carry over: $Q(\theta)=\theta$ with $J=0$, $\hat\theta_0=0$ and $Lh=1$ gives $D=0$ with $A=1/2$.

\paragraph{Two conditions on the pilot.}
Two conditions are worth separating.
A pilot that is not stationary leaves the linear term in (ii), which is why the numerator is written as a gradient contraction rather than as a bias inner product.
And the pilot in our cross-entropy runs is fitted on the student's own labeled fold, so the moments defining $A$ and $D$ there are conditional on that fit rather than on a fit made independently of that fold, as Section~\ref{sec:identity} assumes for the teacher.
Fitting the pilot on a disjoint fold removes the second condition and we do not do it, because the runs reuse the fold on purpose.

\paragraph{What the shipped cross-entropy rule is.}
The rule we ship for cross-entropy is not an estimator of $A_Q$.
It maps the problem into the working coordinates of a pilot fit and then applies the squared-loss scalars of Section~\ref{sec:method} unchanged, which is a metric-calibrated approximation of (ii) rather than an instance of it, and Section~\ref{sec:exp-beyond} evaluates it as one.
The gap has three parts and not one: the multiclass problem is scalarized, the fitted path is not affine, and the coordinates are taken at $T=1$ while the objective that is optimized carries the teacher at $T_{\mathrm{KD}}=4$, whose gradient $(1-\lambda)(p_1-y)+\lambda T(p_T-q_T)$ and curvature $(1-\lambda)W(p_1)+\lambda W(p_T)$ both move with $\lambda$.
For a binary logistic head the surrogate is one reweighting.
Writing $\eta_i$ for the linear predictor and $p_i$ for its fitted probabilities, the working weights are $\omega_i=p_i(1-p_i)$, the working response is $\tilde y_i=\eta_i+(y_i-p_i)/\omega_i$ and the working teacher is $\tilde t_i=\eta_i+(t_i-p_i)/\omega_i$, so the design scales by $\sqrt{\omega}$ and $\tilde y-\tilde t=(y-t)/\omega$.
Those weights come from a pilot fit and are therefore functions of the labels.
Freezing them makes the map affine in $\lambda$, which is what the surrogate needs, and it does not make the map independent of the training labels, which the identity's conditioning already allows for.

\paragraph{Two ways the surrogate differs from the loss.}
The surrogate is not the loss, and the experiments measure both differences.
The fitted parameters of a smooth loss are not an affine function of its targets, so the surrogate's gain is not the loss's gain, and an intercept-only logistic model with label mean $\tfrac14$ and teacher probability $\tfrac34$ already has $R'''(0)=-\tfrac{32}{9}$.
And for a softmax head with more than two classes the curvature is the block $\operatorname{diag}(p_i)-p_ip_i^{\top}$, which the class-averaged scalar $\overline{p_i(1-p_i)}$ the experiments use approximates rather than reproduces.
The scalar is exact only for the one-logit parameterization of the binary case, where the contrast $\eta=z_1-z_2$ is the single coordinate.
Carrying a scalar weight on each of two logits is already not exact, since at $p=\tfrac12$ the block gives $d^{\top}Wd=1$ along $d=(1,-1)^{\top}$ against $\tfrac12$ for $\tfrac14 I$, and $0$ along $(1,1)^{\top}$ against $\tfrac12$.
Both are why Section~\ref{sec:exp-beyond} reports the cross-entropy regime as a boundary condition rather than as a case the identity covers.

\section{The denominator}
\label{app:denom}

\begin{proposition}[The denominator is a squared norm]
\label{prop:denom}
Let $\hat\psi=MX_\ell^{\top}(y-t)$ be the raw residual put through the learner, with
no smoothing. Then $\mathbb{E}\hat\psi=\psi$ and
$\operatorname{Cov}(\hat\psi)=MX_\ell^{\top}\Omega_{hh} X_\ell M$ with
$\Omega_{hh}=(\sigma_y^{2}-2\sigma_{yt}+\sigma_t^{2})I$, so
$\mathbb{E}\|\hat\psi\|_{\Sigma}^{2}=\delta+(\sigma_y^{2}-2\sigma_{yt}+\sigma_t^{2})T=D$, so the
plug-in is unbiased for $D$ whenever $\Sigma$ is fixed with respect to the
labeled fold.
\end{proposition}

None of $\delta$, $\delta_{\mathrm{raw}}$, $\sigma_t^{2}$ or $\sigma_{yt}$ has to be estimated to obtain $D$ this way.
This matters because $\delta$ is the one quantity the rule does not estimate directly, which is why Section~\ref{sec:method} substitutes $\delta_{\mathrm{raw}}$ for it.
Proposition~\ref{prop:denom} removes the need to estimate it, and measured, it does not help.

\paragraph{The numerator.}
The numerator does not simplify the same way.
$A=b^{\top}\Sigma\psi+T(\sigma_y^{2}-\sigma_{yt})$ contains $b=Lm_y-\theta^{*}$, and $\theta^{*}$ is the unknown optimum.
With ridge, $b=L(m_y-X_\ell\theta^{*})-\rho_s MP\theta^{*}$, which reduces to $-\rho_s MP\theta^{*}$ when the linear model is well specified and is generally nonzero either way.
The asymmetry is the one Theorem~\ref{thm:lower} describes, since the part that reads straight off the data is not the part that carries the sign.
Two further points follow.
The statistic is $A$ rather than the predicted gain $A^{2}/D$.
To first order with the denominator held fixed, the delta method puts the $z$-score on the gain at half the one on $A$, so only one of them comes from the regret comparison.
The uncertainty $\sigma$ is also estimable at no extra labeled cost, by jackknifing $\hat A-\tilde\lambda\hat D$ over five folds of the same samples.
The raw ratio $\tilde\lambda=\hat A/\hat D$ is held at its full-fit value there, so that the contrast does not vanish identically.
The clipped and pair-transformed weights the rule deploys are not $\tilde\lambda$, and the vanishing argument is about the raw ratio alone.
Those folds are not the ones the scalars are cross-fitted on, and refitting on them buys no labels beyond the student's own.

\section{What teacher accuracy is blind to}
\label{app:intuition}

Before any theorem, the identity already determines what kind of object the decision is.
Distillation replaces part of the student's labels with the teacher's predictions, so it alters three quantities at once, namely the label noise the teacher \emph{removes}, the noise the teacher \emph{adds}, and the systematic error the teacher \emph{is}.
The terms of \eqref{eq:kd} name all three.
Here $\sigma_y^{2}-\sigma_{yt}$ carries what the teacher removes, $\sigma_t^{2}$ what it adds, and $\delta_{\mathrm{raw}}$ with $\beta$ what it systematically is, although $\sigma_y^{2}-\sigma_{yt}$ is the slope contribution of those variances rather than a literal amount removed and may be negative.
The optimal weight is where their trade balances.

\paragraph{The two sweeps quoted in Section~\ref{sec:identity}.}
Both are calculations on a synthetic student, reported to show what the terms do rather than to measure anything.
Draw a $d=6$ standard Gaussian design $X$ over $n=400$ samples and a standard Gaussian $\theta^{*}$ from \texttt{numpy} seed $4$, take a well-specified linear mean $m_y=X\theta^{*}$, set $\Sigma=I$ and $\sigma_y^{2}=1$, and fit the student by ridge with penalty $8$, so that $L=(X^{\top}X+8I)^{-1}X^{\top}$ and the student is biased, $b=Lm_y-\theta^{*}\neq0$.
For the same-view sweep, take the teacher $t=X\theta^{*}/2$, scale its discrepancy $m_y-t$ by $s\in\{0.05,0.1,0.25,0.5,1,2\}$ and read $\lambda^{*}=[(T\sigma_y^{2}+\beta)/(T\sigma_y^{2}+\delta)]_{[0,1]}$ at each $s$, which runs from $0.807$ down to $0$.
For the cross-modal sweep, hold $s=0.10$, so that $\beta$ and $\delta$ never move, and evaluate $\lambda^{*}$ from \eqref{eq:kd} at the four pairs $(\sigma_t^{2},\sigma_{yt})\in\{(0,0),(3,0),(0.3,0.30),(1.0,0.45)\}$, which gives $0.547$, $0.180$, $0.430$ and $0.225$.
What is held fixed across those four is the projected teacher mean $q$ and the discrepancy $m_h$ that the weight is supposed to read.
The teacher's own squared risk is not fixed, since $\mathbb{E}[(y-t)^{2}]=\delta_{\mathrm{raw}}+\sigma_y^{2}-2\sigma_{yt}+\sigma_t^{2}$ moves with $\sigma_{yt}$ and $\sigma_t^{2}$, and the point is that the weight moves by more than a third of its range while the quantity the corollary says determines it does not.

\begin{figure}[h]
\centering
\includegraphics[width=0.82\linewidth]{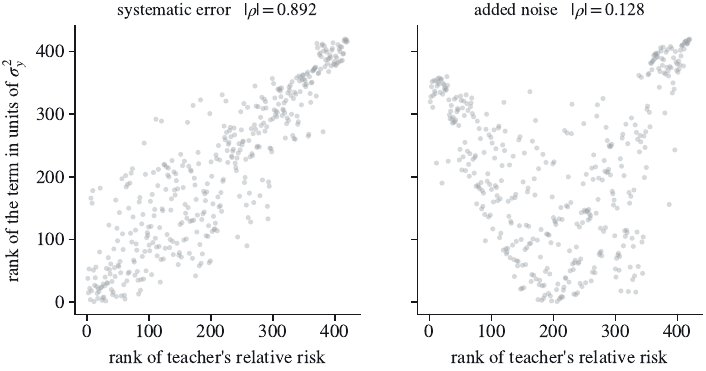}
\caption[Selective blindness]{\textbf{Selective blindness.} Both panels rank the same $420$ settings by the
teacher's relative risk on the horizontal axis. Both terms are taken in units
of the label noise. Against the teacher's risk, the systematic error the teacher
\emph{is} tracks at rank correlation $0.892$ (left) while the noise it
\emph{adds} tracks at $0.128$ (right). The added-noise term is also associated
with the optimal weight, at rank correlation $0.327$. Accuracy is therefore not blind
but blind selectively, which is why two equally accurate teachers can need
opposite weights.}
\label{fig:blind}
\end{figure}

All three appear in the teacher's own risk on the training design, since $n^{-1}\mathbb{E}[\|y-t\|^{2}\mid X^{b}]=\delta_{\mathrm{raw}}+\sigma_y^{2}-2\sigma_{yt}+\sigma_t^{2}$ with $\delta_{\mathrm{raw}}=n^{-1}\|m_h\|_2^2$.
That quantity is a fixed-design average rather than the population teacher risk over the test distribution, and one scalar cannot separate the three terms or read the alignment the weight needs.
Teacher accuracy is therefore not blind but \emph{selectively} blind, and measurably so (Figure~\ref{fig:blind}).
Across $420$ settings the teacher's risk relative to the student's tracks the systematic term at rank correlation $0.892$ and the added-noise term at only $0.128$, and the added-noise term is itself associated with the optimal weight, at rank correlation $0.327$.

The asymmetry replicates on an independent design.
Sweeping only the teacher's training budget across twelve directions, which is $360$ settings in which only the teacher's budget varies, the same three correlations read $0.867$, $0.192$ and $0.399$.
Raw explanatory power, however, does \emph{not} improve.
The rank of the optimal weight is explained at $R^{2}=0.175$ by accuracy and $R^{2}=0.264$ by the three terms in the first design, and at $0.307$ against $0.309$ in the second, where the teacher's budget drives everything so that accuracy proxies the whole state.
We therefore claim the asymmetry and not the improvement.
Accuracy is informative and insufficient, which is precisely what Theorem~\ref{thm:lower} asserts.
We do not claim it is uninformative.

\section{Experimental setup}
\label{app:setup}

\paragraph{Scale of the evaluation.}
The evaluation covers $3{,}906$ distinct settings across twenty runs, reaching all $48{,}755$ clips and $141$ classes of the VGGSound feature release.
It varies the student from ridge regression to a $2.8$M-parameter network, the teacher across five function classes including an ImageNet-pretrained ResNet-50, the label budget from $25$ to $20{,}000$, the representation from frozen to end-to-end, and the loss from squared error to cross-entropy.

\paragraph{The criteria each theorem covers.}
Theorem~\ref{thm:lower2} holds the joint distribution of $(x,t)$ fixed, so it closes every criterion computed from the student's features and the teacher's outputs alone.
Those are teacher confidence, margin and output spread, the Ratio 1-2 criterion \citep{ratio2026} and the secondary-soft-probability metric it improves on \citep{tan2024}, linear CKA between the views, and GRACE \citep{panigrahi2026} in the form we score.
Linear CKA is the one whose input needs saying: the implementation scores $\mathrm{CKA}(X^{a},X^{b})$ between the two raw views, which is not in general a function of $(x,t)$.
In Theorem~\ref{thm:lower2}'s construction the teacher is a function of the student's own view and both problems take $X^{a}=X^{b}=X$, so the joint distribution of the two raw views is shared and any view-similarity score takes the same value in both.
Equating $t$ alone would not do it: a teacher can ignore a coordinate, and two teacher views agreeing on $t$ while differing on an unused coordinate give linear CKA of $1$ and nearly $0$.

The teacher-to-student risk ratio is the eighth baseline.
It reads labels, so it is not label-blind.
Theorem~\ref{thm:lower} equates the \emph{population} risk ratio across its two problems, which closes any selector given that summary.
The empirical ratio a practitioner computes from finite labels is a different statistic: in that construction the two problems put different distributions on it, since the teacher of one predicts $\tfrac12$ everywhere and can never be exactly right while the other's is exactly right with probability $(3/4)^{2}$ on two evaluation labels.
That baseline is therefore answered by measurement in Table~\ref{tab:labelfree} and not by the theorem.
Of the remaining four in Table~\ref{tab:labelfree}, teacher--student agreement, prediction correlation and NTDH \citep{ntdh2024} read the fitted student, and CCH \citep{cch2025} reads the labels.

\paragraph{The gradient-covariance proxy.}
GRACE \citep{panigrahi2026} scores a teacher by the spectrum of the student's gradients on its outputs, taken at a \emph{pretrained} student.
What we score is a proxy in that spirit rather than their statistic, and Table~\ref{tab:labelfree} labels it as such.
With $g_i=-x_i\tau_i^{\top}$ the gradient of a zero-initialized half-squared-loss head, we form $\hat\Sigma_g$ as the \emph{centred} covariance of $\{g_i\}$, stabilize it as $\hat\Sigma_g+\nu d\,I$, and score with the same centred second moment on both sides.
The Kronecker product $-x_i\tau_i^{\top}$ is projected on both factors, so the score depends on the teacher, and it separates the three teachers in all $48$ direction-and-seed groups.
Their definition normalizes each gradient to unit norm on the inverse side, leaves the evaluation side uncentred, and stabilizes with $\nu/d\,I$, which are three separate differences.
No reparameterization of $\nu$ absorbs the first two, so this is a different statistic rather than a tuning of theirs.
Evaluating at initialization is a fourth difference, and the one that matters for the theorem: there the score is available in closed form and is a function of the student's features and the teacher's outputs alone, which places it inside Theorem~\ref{thm:lower2}.
We therefore read its result as a statement about this proxy, not as a verdict on GRACE.

\paragraph{Implementations of the published objectives.}
Plain KD is the convex mixture $(1-\alpha)\mathrm{CE}+\alpha T_{\mathrm{KD}}^{2}\mathrm{KL}$, so $\alpha>1$ leaves that parameterization and makes the cross-entropy coefficient negative.
Whether the objective is then unbounded below depends on the teacher and the temperature as well, the asymptotic slope in the true class's logit being $1-\alpha+\alpha T_{\mathrm{KD}}q_y$.
We sweep each objective only over the range its own form admits, which leaves every number in Table~\ref{tab:modern} unchanged, since the tuned column never selected the region we removed.
Five of the others take $\alpha$ as a positive global scale on a term added to the cross-entropy, where $\alpha>1$ is well posed, and PLD has no such parameter at all.
We implement each objective's loss as its paper writes it and run them all at a common $T_{\mathrm{KD}}=4$ and unit scale, which is not the same as reproducing each paper's tuned hyperparameters: WTTM, for one, reports different $\gamma$ and $\beta$ per teacher-student pair.
CTKD is the exception to the common temperature, since a learned temperature is what it contributes: its Global-T module is initialized at $4$ and trained from there.
DKD, DIST and LSKD are run from the authors' released loss code.
CTKD, WTTM and PLD are implemented from their equations, the contribution in each being a procedure rather than a copyable loss.
Each keeps the internal constants its own paper fixes, while the temperature and the global scale are replaced by the common protocol above, and each is swept over $\alpha\in\{0.1,0.25,0.5,1,2,4\}$, restricted to $\alpha\le1$ for plain KD.
The grid excludes $\alpha=0$, so the tuned column of Table~\ref{tab:modern} reports the best \emph{non-zero} weight rather than the option of not distilling, which none of these objectives contains.

\paragraph{Datasets and views.}
UCI-HAR \citep{anguita2013} supplies three raw inertial streams, namely total acceleration, body acceleration and gyroscope, kept strictly apart, so the $561$-dimensional engineered vector shipped with the dataset is \emph{not} used, since it mixes the sensors and would leak the teacher's view into the student.
The three streams give six ordered directions, split by subject over $30$ subjects in every run but one: the end-to-end 1D-CNN runs split the concatenated windows at random instead, so all $30$ subjects appear on both sides and those runs measure generalization to new windows of the same subjects rather than to new subjects.
They also standardize each channel over all windows rather than over the training samples alone.
Both are properties of that one producer.
The frozen-feature and MLP runs take their splits from the subject identifiers.
RAVDESS \citep{livingstone2018} pairs audio with video over $1{,}440$ clips and $8$ emotions, split by actor.
NYU-Depth v2 \citep{silberman2012} pairs RGB with depth over $1{,}449$ frames, split by scene over $464$ scenes.
The target is the presence of each of the $40$ semantic classes, a $40$-dimensional multilabel vector, and RGB and depth are the two views of it rather than one being predicted from the other.
VGGSound \citep{chen2020} pairs audio with video, and we use its released feature archive in full, $48{,}755$ clips over $141$ classes, which is a subset of the full corpus.
It has no grouping variable, so its splits are random.
MIMIC-CXR \citep{johnson2019} pairs a frontal chest radiograph with its radiology report over $64{,}775$ studies, split by subject.
Parkinsons telemonitoring \citep{tsanas2010} pairs the clinical motor-UPDRS score with the voice-feature vector, split by subject.
Every dataset contributes both directions.
In every one of them the label is held fixed, and what reverses is which view the teacher reads and which the student reads.
The reverse direction is therefore a different transfer problem rather than a relabelling.
What a depth teacher knows about a room's contents that an RGB student cannot recover is not what an RGB teacher knows that a depth student cannot.

\paragraph{Two datasets whose labels depend on one view.} MIMIC-CXR's $14$ CheXpert findings are extracted \emph{from the reports}, so in the frozen-feature direction the teacher's view is the source of the labels, and in the ImageNet-teacher experiment of Table~\ref{tab:mimic} the \emph{student's} view is.
Parkinsons' target is total UPDRS and motor UPDRS is one of its components, so in the forward direction the teacher reads a part of the label.
Neither is an accident of our pipeline, and both are properties of the datasets.
For MIMIC-CXR the label-derived teacher plausibly flatters the customary weight, since it is the direction where distillation helps most, and dropping MIMIC-CXR in Table~\ref{tab:loo} does make that weight look worse.
A single deletion is consistent with that reading rather than an identification of it.
Parkinsons at a relative teacher risk of $0.734$ is the harmed end of Table~\ref{tab:band}, where a
teacher holding part of the label still loses $6.9\%$ at $\lambda=0.5$. RAVDESS is the
complement: its emotion label is the one the clip was acted to, assigned when the corpus was recorded rather than read off either view.

\paragraph{Features.}
The frozen-feature student is ridge on features extracted once, and what ``features'' means differs by dataset, as stated below.
UCI-HAR and Parkinsons use engineered summaries, namely per-channel time statistics and $32$ FFT bands for HAR, and the dataset's own voice descriptors for Parkinsons.
RAVDESS uses the MST-Distill $156$-d audio feature and a CLIP ViT-B/16 video embedding pooled over $15$ frames.
VGGSound pools the released audio and visual features to $128$ and $512$ dimensions.
MIMIC-CXR uses a frozen MedSigLIP-448 image embedding ($1152$-d) and a frozen Bio-ClinicalBERT report embedding ($768$-d).
MedSigLIP's pretraining may overlap MIMIC-CXR, which we could not resolve exactly, and Table~\ref{tab:loo} reports the dataset-deletion sensitivity.
NYU-Depth uses ResNet-34 \texttt{layer3} maps for both views, average-pooled over space to $256$ dimensions each.

\paragraph{Students and teachers.}
The ridge on those features is the student the identity is written for.
The neural students are a $512$--$256$ MLP trained by AdamW and four capacities from $23$K to $2.8$M parameters.
The end-to-end students are 1D CNNs trained from raw signals, on UCI-HAR's inertial channels and on RAVDESS's audio sequence.
Teachers are ridge, gradient boosting, $k$-NN, random forest, an MLP, and an ImageNet-pretrained ResNet-50 \citep{deng2009,he2016}.
Teacher quality is swept in two designs: $50$ to $1600$ labels over twelve directions, and $40$ to $1280$ over the same twelve with five seeds.
Four of the sixteen directions are absent from both, and for an arithmetic reason rather than a chosen one: NYU-Depth and RAVDESS have about $870$ samples in the training pool, and a sweep that must fit $250$ student labels, up to $1280$ teacher labels and $200$ unlabeled pairs into that pool does not fit.
The condition is evaluated before any outcome is seen.

\paragraph{The scope of the label budget $n$.}
For the ridge students $n$ is every label used.
The MLP students of Tables~\ref{tab:policy} and~\ref{tab:generality} are trained with early stopping, and their checkpoint is selected on a group-disjoint validation split
holding $15\%$ of the dataset's groups, drawn from outside the pool $n$ comes
from.
Those labels are outside $n$.
The remaining neural students do not use a validation split at all: the end-to-end CNNs and the pretrained-pair students run a fixed $60$ epochs, and the VGGSound and MIMIC heads a fixed $40$, so for them $n$ is every label used.
Where the split is used it is part of the training pipeline that every arm in those runs shares, including the supervised baseline and the sweep, so it is not an advantage our rule holds over its comparisons.
No label of that split reaches the weight decision, which is what Section~\ref{sec:method} means by costing none.
A comparison held strictly to $n$ would have to fix the epoch count in advance or take the validation split out of $n$ for every arm.
We did neither, and report the budget as $n$ plus that shared early-stopping split.

\paragraph{The populations this paper reports on.}
\revision{Twelve} populations appear, and \revision{two} of them have $144$ cells without being the
same cells, so each is named by where it is reported.

\begin{center}\scriptsize
\begin{tabular}{llp{0.44\linewidth}}
\toprule
Cells & Where & What it is\\
\midrule
$1{,}504$ & Table~\ref{tab:asymmetry} & the six regimes of the asymmetry, every cell swept over the grid\\
$1{,}048$ & Figure~\ref{fig:asymmetry}, Table~\ref{tab:law} & those of the $1{,}504$ in which some weight helps, which the normalized gain needs\\
\midrule
$802$ & Table~\ref{tab:policy} & the pooled policy population, composed below\\
$544$ & Table~\ref{tab:policy}, left block & those of the $802$ in which some weight beats the supervised student\\
\midrule
$340$ & Tables~\ref{tab:betaworth}, \ref{tab:directions} and~\ref{tab:loo} (upper) & the main ridge run at one validation fraction\\
$420$ & Tables~\ref{tab:generality}, \ref{tab:loo} (lower) & the five teacher families\\
$222$ & Tables~\ref{tab:sweep}, \ref{tab:sweepsplit}, \ref{tab:gate} and~\ref{tab:decompose} & the label-budget run at one validation fraction, $n=25$ to $150$, which is not a subset of the $340$\\
\midrule
$144$ & Tables~\ref{tab:labelfree} and~\ref{tab:labelcost}\revision{, Appendix~\ref{app:bridge}} & the criterion comparison, on which every criterion can be computed\revision{, and the bridge-penalty sweep, which reuses its cells}\\
$144$ & Tables~\ref{tab:pairs} and~\ref{tab:pairlaw} & the pair experiment, which shares no cell with the criterion comparison\\
\midrule
\revision{$640$} & \revision{Tables~\ref{tab:split} and~\ref{tab:cited}} & \leavevmode\revision{the cross-modal settings of the revision's runs, on sixteen directions with $n=50$ to $300$ and ten seeds}\\
\revision{$160$} & \revision{Table~\ref{tab:noise} and Figure~\ref{fig:noiseshift}} & \leavevmode\revision{those of the $640$ at $n\in\{100,300\}$ and five seeds, rerun with added label noise}\\
\revision{$84$} & \revision{Tables~\ref{tab:noise} and~\ref{tab:teachernoise}} & \leavevmode\revision{settings of the main neural run at $n\in\{250,1000\}$, rerun with added label or teacher noise}\\
\bottomrule
\end{tabular}
\end{center}

The $802$ cells of Table~\ref{tab:policy} are what remains of $1040$ candidates after $7$ for $\hat D\le 0$, $71$ for a repeat of a setting another run already contributes, and $160$ \revision{from the student-size experiment, designed as a separate study of student size}.

\begin{table}[h]
\centering\footnotesize
\begin{tabular}{lccc}
\toprule
Population & Cells & \textbf{Ours} & $\lambda{=}0.5$\\
\midrule
pooled, as reported & $802$ & $\mathbf{+0.89\%}$ & $-26.47\%$\\
$+$ the $7$ with $\hat D\le0$, at $\lambda=0$ & \revision{$808$} & $\mathbf{+0.88\%}$ & \revision{$-26.26\%$}\\
\revision{$+$ the $160$ of the student-size experiment} & \revision{$936$} & \revision{$\mathbf{+1.00\%}$} & \revision{$-24.32\%$}\\
$+$ the $360$ of the withheld regime & \revision{$1{,}296$} & \revision{$\mathbf{+0.88\%}$} & \revision{$-17.69\%$}\\
\bottomrule
\end{tabular}

\caption[What the pooled design's exclusions are worth]{\textbf{What the
pooled design's exclusions are worth.} The three exclusions above, and the
regime Appendix~\ref{app:withheld} scopes out, restored one group at a time
and cumulatively. The repeats are not restored, since a setting two runs both
evaluate is one setting. Each row adds the previous row's cells back. Our arm stays between $+0.88\%$ and \revision{$+1.00\%$}, and restoring everything returns it to the \revision{$+0.88\%$} the main text reports, while restoring the withheld regime alone gives $+0.79\%$. The customary weight looks less bad as the harder populations come back, so the margin narrows while the sign does not move. On the seven degenerate cells our rule returns $\lambda=0$ and gains nothing while the customary weight gains $+2.27\%$, so restoring them is the direction that costs us, and it costs \revision{$0.22$} points of a $27.4$-point margin.
}
\label{tab:poolsens}
\end{table}

\paragraph{Grids, budgets and seeds.}
Most runs sweep the distillation weight over the seven-point grid $\{0,0.1,0.2,0.3,0.5,0.7,0.9\}$.
Four kinds of run depart from it, each for a stated reason.
The two teacher-quality sweeps use ten points down to $0.05$, because their optima are small.
One run uses seventeen points down to $0.025$ to measure what the coarse grid censors, since a grid cannot report an optimum below its smallest non-zero point.
The MIMIC pair experiment uses ten points down to $0.002$, because its optimum is $0.0056$ and the seven-point grid cannot represent it.
The unlabeled-pair run uses ten evenly spaced points to $0.9$, because it reads the grid through $w=\lambda/(1-\lambda)$ and an even spacing in $\lambda$ is what spreads $w$ over its range.
Appendix~\ref{app:more} reports what that censoring costs.
Student label budgets run from $n=25$ to $n=20{,}000$.
Seeds are three to five per cell in most runs, two in the student-capacity sweep, eight where the student learns its representation, and twenty-four in the two runs with a pretrained teacher, which are small enough to run deep.
The bridge penalty is $\rho_b=100$ throughout, while the student's own ridge penalty is $\rho_s=\max(1,d)$ and is not ours to count, since the practitioner sets it either way.

\section{Additional tables and figures}
\label{app:floats}

\paragraph{Reading the tables.}
Unless a caption states otherwise, every percentage in this appendix is a change in the student's risk against its own supervised risk, with positive meaning the student improved.
\emph{Worst cell} and \emph{worst dir.}\ are the minimum of that quantity over cells and over the sixteen teacher-to-student directions, \emph{best $\lambda$} is the gain the best weight on the grid attains, and \emph{cells} counts evaluated configurations.
Tables~\ref{tab:ce} and~\ref{tab:modern} report accuracy percentage points instead, and their captions state it.

\begin{table}[h]
\centering\footnotesize
\begin{tabular}{lcccc}
\toprule
Setting & Teacher $/$ student risk & Best $\lambda$ & $\lambda^{*}$ & KD at $\lambda=0.5$\\
\midrule
RAVDESS $\leftarrow$ \textbf{ResNet-50} & 0.882 & $+8.23\%$ & 0.70 & $-8.69\%$\\
Parkinsons & 0.734 & $+0.00\%$ & 0.00 & $-6.86\%$\\
HAR tacc$\to$bacc & 0.851 & $+0.00\%$ & 0.00 & $-6.82\%$\\
\multicolumn{5}{c}{\emph{107 further settings in the same band}}\\
RAVDESS $\leftarrow$ \textbf{ResNet-50} & 0.672 & $+30.23\%$ & 0.50 & $+30.23\%$\\
RAVDESS $\leftarrow$ \textbf{ResNet-50} & 0.703 & $+31.82\%$ & 0.50 & $+31.82\%$\\
RAVDESS $\leftarrow$ \textbf{ResNet-50} & 0.608 & $+35.23\%$ & 0.50 & $+35.23\%$\\
\bottomrule
\end{tabular}

\caption[Same teacher accuracy, opposite outcomes]{\textbf{Same teacher
accuracy, opposite outcomes.} \emph{Best $\lambda$} and $\lambda^{*}$ are the
gain the best weight on the grid attains and its location. Percentages are of
the student's own risk. 113 settings whose teacher is 10--40\% more accurate than the student: outcomes span $-8.7\%$ to $+35.2\%$, harmful in 34\% of them.
}
\label{tab:band}
\end{table}

\begin{figure}[h]
\centering
\includegraphics[width=0.86\linewidth]{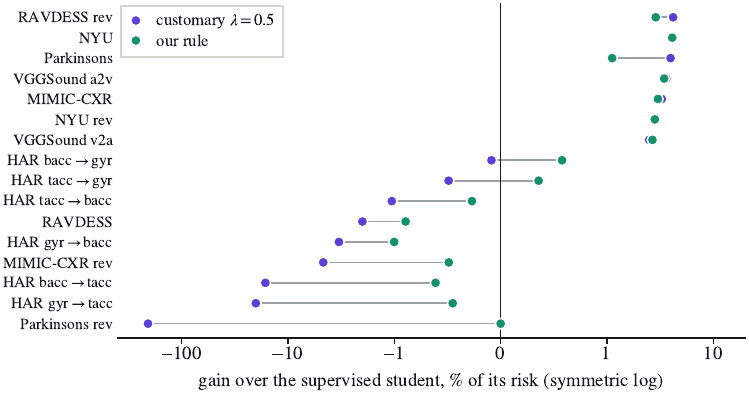}
\caption[Per-direction outcomes]{\textbf{Per-direction outcomes.} One row per direction, the two dots being its
mean under the customary weight and under the rule, as a percentage of the
supervised student's risk with positive meaning better. Rows are ordered by what
the customary weight costs, and the axis is symmetric-log because the two
policies differ by more than two orders of magnitude in what they can cost. The
rule never falls below $-1.00\%$, while the customary weight reaches
$-206.95\%$. Main-ridge run, $340$ cells, which is not the pooled population of
Table~\ref{tab:policy}.}
\label{fig:perdirection}
\end{figure}

\begin{table}[h]
\setlength{\tabcolsep}{6pt}\centering\scriptsize
\begin{tabular}{lc ccc ccc}
\toprule
& & \multicolumn{3}{c}{$544$ live settings} & \multicolumn{3}{c}{all $802$}\\
\cmidrule(lr){3-5}\cmidrule(l){6-8}
Policy & Fits & Mean & Worst dir. & Hurt & Mean & Worst dir. & Hurt\\
\midrule
always, $\lambda=0.5$ & 1 & $-3.72\%$ & $-89.78\%$ & 5/16 & $-26.47\%$ & $-172.50\%$ & 11/16\\
never distill & 1 & $+0.00\%$ & $+0.00\%$ & 0/16 & $+0.00\%$ & $+0.00\%$ & 0/16\\
skip if $\hat G(0.5)<0$ & 1 & $+1.55\%$ & $-2.20\%$ & 1/16 & $+0.61\%$ & $-1.89\%$ & 6/16\\
\textbf{skip if $\hat G(\hat\lambda)\le0$} & \textbf{1} & $+1.77\%$ & $-0.30\%$ & 2/16 & $+0.73\%$ & $-1.32\%$ & 5/16\\
\textbf{ours, shrunk} & \textbf{1} & $+1.55\%$ & $+0.00\%$ & 0/16 & $+0.89\%$ & $-0.47\%$ & 4/16\\
best per cell, grid search & 8 & $+3.64\%$ & $+0.75\%$ & 0/16 & $+2.47\%$ & $+0.32\%$ & 0/16\\
\bottomrule
\end{tabular}

\caption[Policies, with the two intermediate variants]{\textbf{Policies, with
the two intermediate variants of our own rule.} The main text reports the first
two rows, the shrunk rule and the grid-search oracle. Declining on the sign at the
customary weight and declining on the sign at $\hat\lambda$ are the two steps
between them, and on the live subset the shrinkage exchanges $0.2$ points of
mean for a worst direction of zero.}
\label{tab:policyfull}
\end{table}

\begin{table}[h]
\centering\footnotesize
\begin{tabular}{lcccl}
\toprule
Regime & Cells & $\lambda=0.5$ & Ours & \\
\midrule
frozen features, $n=25$--$150$ & 222 & $-14.99$ & $+1.49$ & wins\\
five teacher families & 420 & $-36.94$ & $+0.74$ & wins\\
four student sizes & 160 & $-12.75$ & $+1.69$ & wins\\
teacher on the unlabeled pairs & 144 & $-63.97$ & $+0.23$ & wins\\
cross-entropy, $141$ and $8$ classes & 132 & $-7.40$ & $-0.92$ & limits the loss\\
VGGSound, $141$ classes, $20$k labels & 18 & $+8.12$ & $+8.93$ & wins\\
teacher $3.26\times$ worse, $2500$ pairs & 72 & $-35.76$ & $-10.32$ & \textbf{loses}\\
\bottomrule
\end{tabular}

\caption[Every regime, and what the rule does in it]{\textbf{Every regime, and what the rule does in it.} Our arm against the
customary weight, with five regimes won outright, one where the loss is limited
rather than avoided, and one that is lost. Of these rows, only the teacher-family
one belongs to the pooled design of Table~\ref{tab:policy}. 5 of 7 regimes won outright; units are points of risk except the cross-entropy row, which is accuracy. The two rows the rule does not win are the two with the least available to gain, consistent with the association Table~\ref{tab:whyharm} measures.
}
\label{tab:scorecard}
\end{table}

\begin{table}[h]
\centering\footnotesize
\begin{tabular}{lccc}
\toprule
What an oracle weight could win & Cells & Share of all & Harmed\\
\midrule
under $1\%$ & 247 & 41\% & 87\%\\
$1$--$3\%$ & 134 & 22\% & 5\%\\
$3$--$10\%$ & 163 & 27\% & 1\%\\
over $10\%$ & 61 & 10\% & 3\%\\
\bottomrule
\end{tabular}

\caption[The harm rate against the gain available]{\textbf{The harm rate
against the gain available.} Rows split every setting by what the best weight
on the grid could win in it. At $\lambda=0.5$ the customary weight harms $87\%$
of the band offering under $1\%$ and $5\%$ or less of every band above it.
Across the grid that band's harm rate runs from $60\%$ at $\lambda=0.1$ to
$98\%$ at $\lambda=0.9$, so no fixed weight escapes it.
These cells measure that association rather than Remark~\ref{prop:asym}
implying it, and the low band is $41\%$ of all settings in which distillation
would be attempted. 605 settings whose teacher is the better of the two; Spearman between the gain at the best weight and being harmed is $-0.812$. In the lowest band the oracle could win $0.122\%$, the customary weight loses a median $-1.82\%$, and its harm rate is 86\%, 96\%, 100\% in the 3 datasets that contribute.
}
\label{tab:whyharm}
\end{table}

\begin{table}[h]
\centering\footnotesize
\begin{tabular}{llccc}
\toprule
Teacher accuracy measured on & Which costs & AUC & Transferred & Worst\\
\midrule
a labeled test set & test labels the student does not have & 0.775 & $-0.13\%$ & $-2.02\%$\\
the student's own fold & nothing, but the fit is in-sample & 0.602 & $+0.37\%$ & $-0.33\%$\\
a held-out fifth of $n$ & $20\%$ of the student's labels & 0.738 & $-0.31\%$ & $-2.88\%$\\
\midrule
\textbf{ours: $\hat G(0.5)$} & \textbf{no additional labels} & $\mathbf{0.834}$ & $\mathbf{+0.51\%}$ & $-2.62\%$\\
\bottomrule
\end{tabular}

\caption[What the strongest baseline costs]{\textbf{What the strongest baseline costs.} Teacher accuracy is not one
criterion but three, depending on what one is allowed to measure it on.
\emph{AUC} is for the distill-or-not decision, \emph{transferred} is the mean the
resulting policy realises and \emph{worst} its worst direction. The criterion's
strength is proportional to the labels it is given. The conservative free
version does have the better tail, but it obtains that tail by almost never
distilling, which costs it the mean. Each threshold is calibrated on the other 11 directions and applied to the held-out one; ours is $0$ by construction.
}
\label{tab:labelcost}
\end{table}

\begin{table}[h]
\centering\footnotesize
\begin{tabular}{lccc}
\toprule
Numerator of $\hat A$ & AUC at $\lambda=0.5$ & Mean & Worst cell\\
\midrule
$T(\hat\sigma_y^{2}-\hat\sigma_{yt})$, without $\hat\beta$ & $0.804$ & $-0.40\%$ & $-31.67\%$\\
$T(\hat\sigma_y^{2}-\hat\sigma_{yt})+\hat\beta$ & $0.831$ & $+0.30\%$ & $-31.67\%$\\
\midrule
\textbf{the deployed rule (Algorithm~\ref{alg:rule})} & --- & $\mathbf{+0.88\%}$ & $\mathbf{-6.91\%}$\\
best per cell, grid search & --- & $+2.26\%$ & $+0.00\%$\\
\bottomrule
\end{tabular}

\caption[What the bias alignment is worth]{\textbf{What the bias alignment is
worth.} The numerator of $\hat A$ built up one term at a time, on the same
cells and against the same question. \emph{AUC} is for the decision at
$\lambda=0.5$, and the last two columns are the risk of acting on the weight
each numerator implies. The stored scalars satisfy
$\hat A=T(\hat\sigma_y^{2}-\hat\sigma_{yt})+\hat\beta$ to machine
precision, so the ablation retrains no student.
340 main-ridge cells under the unclipped squared error the rest of the paper reports. Both unshrunk arms use the same denominator, grid and predicted-gain gate, and differ only in the bias-alignment term: adding it is worth $+0.70$ points, $p=2.0\times 10^{-16}$, better on 120 cells and worse on 27, and it changes the sign of $\hat A$ on 43.
}
\label{tab:betaworth}
\end{table}

\begin{table}[h]
\centering\footnotesize
\begin{tabular}{lcccccc}
\toprule
Policy & Fits & $n{=}25$ & $n{=}75$ & $n{=}150$ & Worst cell & Worst dir.\\
\midrule
distill at $\lambda=0.5$ & 1 & $-11.03\%$ & $-15.09\%$ & $-19.97\%$ & $-434.87\%$ & $-215.52\%$\\
\revision{sweep, without refit} & 7 & $+0.39\%$ & $-0.14\%$ & $-0.96\%$ & $-24.84\%$ & $-8.16\%$\\
sweep, then refit on all $n$ & 8 & $+2.37\%$ & $+1.42\%$ & $+0.94\%$ & $-20.77\%$ & $-2.13\%$\\
\textbf{ours} & 1 & $+2.14\%$ & $+1.15\%$ & $+1.09\%$ & $-9.69\%$ & $-1.36\%$\\
\bottomrule
\end{tabular}

\caption[Against a validation sweep]{\textbf{Against a validation sweep, \revision{without refit} and given its labels
back.} A sweep must hold out a validation split, which in the cross-modal regime
comes out of the student's own budget. Held to the same labels it is beaten at
every budget and never clears not distilling at $n\ge75$. Given those labels
back and a final refit, the two means are close and it is twice as bad in the
tail. The \emph{fits} column is what each implementation runs rather than what
a sweep requires. On this student the weight path is affine
(Appendix~\ref{app:sweepcost}). Ours against the \revision{sweep without refit}: $+1.67$ points, $p=1.7\times 10^{-13}$; against the refit sweep: $-0.14$ points, $p=0.554$, at one fit against eight.
}
\label{tab:sweep}
\end{table}

\begin{table}[h]
\centering\footnotesize
\begin{tabular}{llccc}
\toprule
$n$ & Validation split & Sweep, matched & Sweep, then refit & \textbf{Ours}\\
\midrule
25 & $20\%$ & $+0.69\%$ & $+0.68\%$ & $\mathbf{+2.14\%}$\\
 & $33\%$ & $+0.39\%$ & $+2.37\%$ & $\mathbf{+2.14\%}$\\
\midrule
75 & $20\%$ & $-0.03\%$ & $+0.19\%$ & $\mathbf{+1.15\%}$\\
 & $33\%$ & $-0.14\%$ & $+1.42\%$ & $\mathbf{+1.15\%}$\\
\midrule
150 & $20\%$ & $-0.10\%$ & $+0.73\%$ & $\mathbf{+1.09\%}$\\
 & $33\%$ & $-0.96\%$ & $+0.94\%$ & $\mathbf{+1.09\%}$\\
\bottomrule
\end{tabular}

\caption[What the sweep's split fraction is worth]{\textbf{What the sweep's
split fraction is worth.} A sweep must decide how much of $n$ to hold out, and
the two fractions the run covers put its arms more than a point apart at the
same budget. Deciding it would need labels of its own. Our rule holds nothing
out and has no such choice. The same cells as Table~\ref{tab:sweep}, which reports the $33\%$ rows. The fraction is worth up to $1.69$ points to the sweep, and nothing is left over to choose it on. Our rule holds no split out, so its column repeats, and it is ahead of both sweep arms in 4 of the 6 settings.
}
\label{tab:sweepsplit}
\end{table}

\begin{table}[h]
\centering\footnotesize
\begin{tabular}{lcccc}
\toprule
Policy & Mean & Gain $<1\%$ & Gain $>3\%$ & Worst cell\\
\midrule
plug-in $\hat\lambda$, no abstain & $+0.74\%$ & $-3.85\%$ & $+5.06\%$ & $-35.28\%$\\
$+$ hard gate $|\hat A|<\sqrt{\hat\sigma^2+\hat b^2}$ & $+0.85\%$ & $-1.39\%$ & $+3.01\%$ & $-19.29\%$\\
$+$ hard gate $\hat s\le 1/2$ & $+0.85\%$ & $-1.39\%$ & $+3.01\%$ & $-19.29\%$\\
\textbf{shrunk $\hat s\hat\lambda$, no hard gate} & $+1.49\%$ & $-0.93\%$ & $+3.79\%$ & $-9.69\%$\\
\bottomrule
\end{tabular}

\caption[Proposition~\ref{prop:shrink}(ii), measured]{\textbf{Proposition~\ref{prop:shrink}(ii), measured.} Four abstain
policies on the same cells with the same plug-in weight. \emph{Gain $<1\%$}
and \emph{gain $>3\%$} split the cells by what the best weight on the grid
could win. The two hard gates are
the same policy, verified rather than assumed, and the continuous shrinkage
dominates both. The redundant test is the one on the sign of $\hat A$, which the
clip already applies. The confidence gate is not redundant and is not the same
decision as the shrinkage: at $\hat A=0.1$, $\hat D=0.1$ and
$\hat\sigma_{\mathrm{j}}^{2}+\hat b_{\mathrm{j}}^{2}=0.04$ the gate abstains while the
shrinkage returns $0.2$, which survives projection onto the grid. The two hard gates agree on all 222 evaluated cells, the equivalence of Proposition~\ref{prop:shrink}(ii) holding here up to the boundary $|\hat A|=\sqrt{\hat\sigma^2+\hat b^2}$, which no cell reaches; the shrinkage improves the mean over all of them by $+0.64$ points and the worst cell from $-19.29\%$ to $-9.69\%$, and it differs from them on 92 cells, where it is worth $+1.55$ points ($p=3.3\times 10^{-8}$ over all cells).
}
\label{tab:gate}
\end{table}

\begin{table}[h]
\centering\footnotesize
\begin{tabular}{lccccc}
\toprule
Where the teacher's output goes & Best $\lambda$ & KD $\lambda{=}0.5$ & Ratio & Our gate & AUC\\
\midrule
on the student's labeled samples & $+1.83\%$ & $-21.52\%$ & $11.7\times$ & $-0.25\%$ & $0.816$\\
\textbf{on the unlabeled pairs} & $+2.82\%$ & $-63.97\%$ & $22.7\times$ & $+0.23\%$ & $0.821$\\
\bottomrule
\end{tabular}

\caption[The same comparison with the teacher on the unlabeled
pairs]{\textbf{The same comparison with the teacher on the unlabeled pairs.}
Same directions, teachers and budgets, and the only change is whether the
teacher's output lands on the student's $n$ labeled samples or on $1000$
unlabeled pairs. \emph{Ratio} is the loss at $\lambda=0.5$ against the gain at
the best weight, \emph{our gate} the mean our decision realises, and
\emph{AUC} its accuracy on the distill-or-not decision. Using the pairs is
better, as the practice assumes, and the damage is larger too. The asymmetry
roughly doubles, while our decision transfers unchanged with nothing re-derived.
The $R^{2}=1.000$ reported here is a consistency check on the implementation
rather than a proof of Proposition~\ref{prop:cond}'s premise, since a quadratic
risk can come from a predictor that is not affine. The premise itself comes
from the ridge closed form, and the accuracy of the six scalars is measured
separately. The pairs raise the gain at the best weight in 85 of 144 cells, $+0.99$ points, $p=2.3\times 10^{-9}$; the gain curve is exactly quadratic on the labeled samples ($R^2=1.000$) and only approximately so on the pairs ($R^2=0.899$).
}
\label{tab:pairs}
\end{table}

\begin{table}[h]
\setlength{\tabcolsep}{4pt}\centering\footnotesize
\begin{tabular}{llccc}
\toprule
Law for the pair setting & $\gamma$ from & Median $R^2$ & Beats quadratic & $p$\\
\midrule
$Q(w)$, with no design correction & $\gamma=0$ & $0.7504$ & 0/144 & ---\\
$Q(w)/(1+\gamma w)^2$ & the trace ratio & $0.8058$ & 65/144 & $1.1\times 10^{-4}$\\
$Q(w)/(1+\gamma w)^2$ & teacher energy & $-9.2240$ & 40/144 & $8.3\times 10^{-17}$\\
\textbf{$Q(w)/(1+\gamma w)^2$} & \textbf{the spectrum's median} & $0.9428$ & 126/144 & $7.7\times 10^{-15}$\\
\midrule
weight the law implies & & mean & worst cell & share of best\\
\midrule
$\hat w=\hat A/\hat D$, no design correction & & $-0.05\%$ & $-40.72\%$ & $-2\%$\\
\textbf{$\hat w=\hat A/(\hat D+\gamma\hat A)$} & & $+1.05\%$ & $-5.72\%$ & $37\%$\\
oracle weight $w$, from a grid search & & $+2.82\%$ & --- & $100\%$\\
\bottomrule
\end{tabular}

\caption[The pair setting's law, and the summary it needs]{\textbf{The pair
setting's law, and the summary it needs.} The upper block fits four candidate
laws to the same measured weight curves, differing only in which summary of the
spectrum $\gamma$ they use, and the first sets $\gamma=0$, which drops the
design correction and leaves a quadratic in $w$. The lower block scores the
weight each law implies on realized risk. The spectrum is a property of the two
designs, so it costs no labels and no student fit, while the summaries are
weighted by the teacher's outputs. Which summary to use is settled by these
measurements rather than by the law. Where the metric is diagonal in these
coordinates the exact stationarity condition weights coordinate $j$ by
$\sigma_j\mathbb{E}[(u_j+wr_j)(r_j-\gamma_ju_j)]/(1+w\gamma_j)^{3}$, and
otherwise it carries $N$'s off-diagonal terms as well. That weight depends on
the supervised error and on $w$ itself, so no fixed summary locates the optimum
in general. The measurements show that the median tracks the curve's shape and
the teacher-weighted mean tracks the optimum's location on these designs.
Weighting the \emph{curve} by teacher energy is worst, because the risk divides
coordinate $j$ by $(1+w\gamma_j)^{2}$ and suppresses what that weighting
promotes.}
\label{tab:pairlaw}
\end{table}

\begin{table}[h]
\centering\footnotesize
\begin{tabular}{lcccc}
\toprule
Policy & $n{=}1000$ & $n{=}5000$ & $n{=}20000$ & Worst cell\\
\midrule
best $\lambda$, from a grid search & $+10.01\%$ & $+10.36\%$ & $+9.51\%$ & $+7.37\%$\\
\midrule
distill at $\lambda=0.5$ & $+10.01\%$ & $+8.57\%$ & $+5.79\%$ & $+1.39\%$\\
ours, $T$ from the ridge proxy & $+8.67\%$ & $+7.27\%$ & $+1.59\%$ & $+0.00\%$\\
\textbf{ours, $T$ measured on the student} & $+9.40\%$ & $+8.57\%$ & $+8.84\%$ & $+5.86\%$\\
\midrule
\multicolumn{5}{l}{\emph{and the weight each $T$ implies, against an oracle that reads the answer}}\\
$T$ from the ridge proxy & $0.52$ & $0.22$ & $0.07$ & ---\\
\textbf{$T$ measured on the student} & $0.63$ & $0.50$ & $0.46$ & ---\\
oracle weight & $0.50$ & $0.30$ & $0.30$ & ---\\
\bottomrule
\end{tabular}

\caption[All of the VGGSound release]{\textbf{All of the VGGSound release: $48{,}755$ clips, $141$ classes,
up to $20{,}000$ labels, nothing re-tuned.} Distilling helps at every weight
here, so the decision has little to do and the question is the weight. A ridge
proxy holds its penalty fixed and so breaks hypothesis (iii) of
Remark~\ref{prop:dof}: its $T$ collapses with $n$, dragging $\hat A\to\hat\beta$
and $\hat D\to\hat\delta_{\mathrm{raw}}$. These eighteen cells show that on the one
dataset we can run at this scale, and measuring $T$ removes it. The proxy's advantage falls away with the
label budget and the measured version's does not. Two directions and three
seeds per cell is a confirmation, not a scaling law.}
\label{tab:scale}
\end{table}

\begin{table}[h]
\centering\footnotesize
\begin{tabular}{lccc}
\toprule
Policy & Test accuracy & Against no distillation & $p$\\
\midrule
supervised, no distillation & 44.16\% & --- & ---\\
best $(\tau,\lambda)$ from a grid search & 44.62\% & $+0.46$ & ---\\
\midrule
distill at $\lambda=0.5$, $\tau=4$ & 36.77\% & $\mathbf{-7.40}$ & $2.2\times 10^{-22}$\\
ours, scalars under $\Sigma$ (the failure) & 38.37\% & $\mathbf{-5.80}$ & $2.6\times 10^{-19}$\\
\textbf{ours, scalars under the Gauss--Newton metric} & 43.25\% & $\mathbf{-0.92}$ & $1.5\times 10^{-4}$\\
\bottomrule
\end{tabular}

\caption[Cross-entropy, under two metrics]{\textbf{Cross-entropy, under two metrics.} Under $\Sigma$ the rule
loses $5.80$ accuracy points. In the Gauss--Newton working coordinates of
Proposition~\ref{prop:metric} it loses $0.92$, against $7.40$ for the customary
setting. The scored quantity is accuracy, for which the surrogate supplies no
gain identity, so this locates most of the loss with the metric without
establishing it as the only cause. Mean $|\hat\lambda-\lambda^{*}|$: $0.259$ under $\Sigma$, $0.030$ under the Gauss--Newton metric, over 132 cells.
}
\label{tab:ce}
\end{table}

\begin{table}[h]
\centering\footnotesize
\begin{tabular}{lccc}
\toprule
Policy & Mean & Worst cell & Cells made worse\\
\midrule
best $\lambda$, from a grid search & $+1.14\%$ & $+0.00\%$ & 0/72\\
\midrule
distill at $\lambda=0.5$ & $-35.76\%$ & $-53.57\%$ & 72/72\\
\textbf{ours} & $-10.32\%$ & $-26.90\%$ & 69/72\\
\bottomrule
\end{tabular}

\caption[An adversarial teacher]{\textbf{An adversarial teacher.} An ImageNet teacher on chest radiographs, a
neural student on the radiology reports, and the teacher's outputs on $2{,}500$
unlabeled pairs, with the teacher's risk $3.26$ times the student's. The teacher
is far worse than the student, which is the case the decision exists to catch.
The rule holds the loss to $-10.32\%$ against $-35.76\%$ for the customary
weight and does not reach zero, so it limits the damage here rather than
avoiding it. 72 cells; the teacher's risk is $3.26$ times the student's, and the loss at $\lambda=0.5$ is $31\times$ the gain at the best weight, the widest gap in this paper.
}
\label{tab:mimic}
\end{table}

\begin{figure}[h]
\centering
\includegraphics[width=0.82\linewidth]{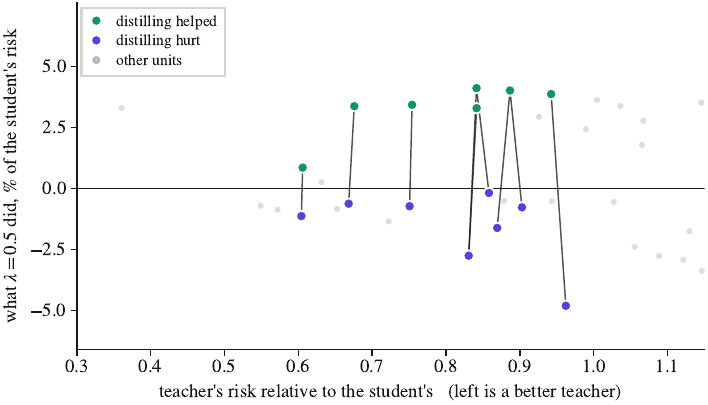}
\caption[The matched pairs after seed averaging]{\textbf{The matched pairs
after seed averaging.} Each point is one of $72$ seed-averaged units, a
direction at a teacher budget, placed by its teacher's risk relative to the
student's and by what the customary weight did to it. The nine joined pairs are those whose
teachers' risks relative to the student differ by at most $0.02$ while their
optimal weights differ by at least $0.4$. \emph{Every pair straddles zero}, so the
horizontal axis, which is all the teacher's risk provides, does not distinguish
the two ends of a pair.}
\label{fig:pairs}
\end{figure}

\begin{table}[htbp]
\setlength{\tabcolsep}{6pt}\centering\scriptsize
\begin{tabular}{lcccc}
\toprule
Objective & $\alpha=1$ & $\alpha$ tuned on the outcome & With our alarm & Dirs. hurt\\
\midrule
plain KD \citep{hinton2015} & $-22.77$ & $-4.33$ & $-11.07$ & 6/6\\
DKD \citep{zhao2022} & $-16.62$ & $-8.78$ & $-8.20$ & 6/6\\
DIST \citep{huang2022} & $-16.63$ & $-6.97$ & $-7.80$ & 6/6\\
CTKD \citep{li2023} & $-11.02$ & $-4.42$ & $-5.90$ & 6/6\\
LSKD \citep{sun2024} & $-3.69$ & $-0.28$ & $-2.04$ & 6/6\\
WTTM \citep{zheng2024} & $-9.89$ & $-5.41$ & $-6.52$ & 6/6\\
\textbf{PLD} \citep{bassam2025} & $-12.19$ & $-12.19$ & $-7.33$ & 6/6\\
\midrule
\textbf{not distilling} & --- & --- & --- & \textbf{0/6}\\
\bottomrule
\end{tabular}

\caption[Seven published distillation objectives]{\textbf{Seven published distillation objectives, as their papers define them.}
Six cross-modal directions. Here $\alpha$ is the mixing parameter for plain KD and a global scale for the five objectives that add a term to the cross-entropy, and PLD has none. ``Dirs.\
hurt'' counts directions harmed at $\alpha=1$, and the third column adds our alarm.
Entries are accuracy percentage points, not the relative risk changes the
other tables report. These objectives were built for same-modality
distillation from strong end-to-end teachers, so the comparison is about
what they contain rather than about their quality. Implementations in Appendix~\ref{app:setup}. 30 cells, against the same student trained without a teacher. PLD has no distillation weight, so its first two columns coincide.
}
\label{tab:modern}
\end{table}

\begin{table}[h]
\setlength{\tabcolsep}{4pt}\centering\scriptsize
\begin{tabular}{llccc}
\toprule
Hypothesis & Population & Raw $p$ & $kp$ & Holm\\
\midrule
\textbf{ours vs always distilling} & the $802$ pooled cells & $6.9\times 10^{-52}$ & $7.6\times 10^{-51}$ & yes\\
\textbf{ours vs never distilling} & the $802$ pooled cells & $6.5\times 10^{-36}$ & $7.1\times 10^{-35}$ & yes\\
\textbf{adding the bias alignment to the numerator} & 340 main-ridge cells & $2.0\times 10^{-16}$ & $2.2\times 10^{-15}$ & yes\\
\textbf{ours vs the \revision{sweep without refit}} & 222 label-budget cells & $1.7\times 10^{-13}$ & $1.9\times 10^{-12}$ & yes\\
\textbf{the unshrunk weight over-distills} & $642$ cells & $3.7\times 10^{-12}$ & $4.0\times 10^{-11}$ & yes\\
pairs raise the best-weight gain over own-sample targets & 144 paired settings & $2.3\times 10^{-9}$ & $2.6\times 10^{-8}$ & yes\\
shrinkage vs the hard gate & 222 cells, 92 of them nonzero & $3.3\times 10^{-8}$ & $3.6\times 10^{-7}$ & yes\\
\textbf{our AUC lead over the affordable accuracy threshold} & $144$ criterion-comparison settings & $5.9\times 10^{-5}$ & $6.5\times 10^{-4}$ & yes\\
the two reuse protocols & $221$ live main-ridge cells & $0.0270$ & $0.297$ & no\\
our AUC lead over the outcome-tuned threshold & $144$ criterion-comparison settings & $0.0750$ & $0.825$ & no\\
\textbf{ours vs the refit sweep} & 222 label-budget cells & $0.554$ & $1$ & no\\
\bottomrule
\end{tabular}

\caption[Eleven comparisons, with a Holm correction]{\textbf{Eleven
comparisons, with a Holm correction.} Each with the population it was tested on,
its raw $p$, the Bonferroni product $kp$ at $k=11$, and whether it survives
Holm at $0.05$. Tables~\ref{tab:pairlaw} and~\ref{tab:ce} print further
within-table comparisons that no claim rests on, and they are not in the
family. The cells within a
population are not independent draws, so these are the same diagnostics
Appendix~\ref{app:tests} describes rather than calibrated tests. The three
that do not survive are the two the paper reports as not separating and the
reuse comparison, and no claim rests on them.}
\label{tab:multiplicity}
\end{table}

\begin{figure}[h]
\centering
\includegraphics[width=0.46\linewidth]{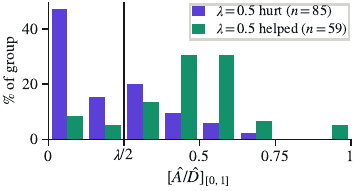}
\caption[The estimated ratio, split by outcome]{\textbf{The estimated ratio,
split by outcome.} $\big[\hat A/\hat D\big]_{[0,1]}$, the clipped ratio the
rule works with, over the $144$ settings of Table~\ref{tab:labelfree}, split by
whether $\lambda=0.5$ helped. The end bins therefore hold the cells the clip
brings in. Right of $\lambda/2$ the alarm calls a gain at that fixed weight,
which is not the rule's own decision.}
\label{fig:separation}
\end{figure}

\section{Additional results}
\label{app:more}

This appendix holds the measurements the main text cites but does not carry: the two regimes with the least available gain, the weight's estimation error, and the checks a reader would run against the rule.

\subsection{The two regimes with the least available gain}
\label{app:tworegimes}

The two are the adversarial-teacher regime of Table~\ref{tab:mimic} and the cross-entropy regime of Table~\ref{tab:ce}, and in both the rule distills and loses.
In the adversarial-teacher regime the rule costs
$-10.32\%$ against $-35.76\%$ for the customary weight, having deployed a
weight well above the optimum.
$\hat A>0$ predicts only that some small weight would help.
Improving at the weight actually chosen needs $2A>\lambda D$, and that is what fails here.
Abstaining is not the right answer there either, since the best weight on the grid is $0.0056$ and earns $+1.14\%$ (Table~\ref{tab:mimic}), so what the rule gets wrong is the size of the weight and not the decision to use one.
Under cross-entropy the picture is the same at a smaller scale.
On those cells the best temperature and weight on the grid are worth $+0.46$ accuracy points while the customary setting costs $-7.40$, so our $-0.92$ is a loss where little was available rather than none.
Table~\ref{tab:ce} separates that loss from the metric: read under $\Sigma$ the rule loses $5.80$ accuracy points, and under the Gauss--Newton metric of Proposition~\ref{prop:metric} it loses $0.92$.
Under $\Sigma$ the weights also sit above the grid optimum, in $114$ of the $132$ cells.
Under the Gauss--Newton metric their mean falls below that optimum.
We read the two regimes as the edge of the rule's reach: it is put into settings where little is available and it spends more than that little.

\paragraph{Two corrections to the gain at the best weight.}
Two corrections pull that gain in opposite directions and the larger one favours the reader.
The best weight is chosen and scored on the same test set, so its gain is optimistic.
Cross-fitting the choice against the score lowers it by $0.011$ points, from $2.315\%$ to $2.304\%$.
Against that, the seven-point grid cannot represent an optimum below its smallest non-zero weight, and a seventeen-point grid raises the mean from $2.735\%$ to $2.905\%$, which is fifteen times the first correction.
The two are measured on different populations and cannot be combined into a net, and each bounds a different sensitivity of that gain.

\subsection{The unlabeled-pair design}
\label{app:pairregime}

Labelling the unlabeled pairs rather than the student's own samples raises the
gain at the best weight from $+1.83\%$ to $+2.82\%$ and the damage from $-21.52\%$ to
$-63.97\%$, so the asymmetry roughly doubles while our decision transfers
unchanged (Table~\ref{tab:pairs}).
Weighting those rows by $w=\lambda/(1-\lambda)$ makes the design depend on $w$, and Proposition~\ref{prop:pair}(i) gives the matrix law that replaces the quadratic.
Table~\ref{tab:pairlaw} measures the single-$\gamma$ collapse of that law, which is the approximation the rule uses, against the curve itself.

\subsection{Per-direction detail}

Table~\ref{tab:directions} gives every direction, Table~\ref{tab:generality} every teacher family and student size, and Table~\ref{tab:loo} the leave-one-dataset-out check.
Figure~\ref{fig:perdirection} plots the two policies side by side per direction of the main-ridge run, where the rule never
falls below $-1.00\%$ while the customary weight reaches $-206.95\%$.

\begin{table}[t]
\centering\footnotesize
\begin{tabular}{lcccc}
\toprule
Direction & $\lambda^{*}$ & Best $\lambda$ & KD $\lambda{=}0.5$ & Ours\\
\midrule
HAR bacc$\to$tacc & 0.02 & $+0.06\%$ & $-16.30\%$ & $-0.61\%$\\
HAR gyr$\to$tacc & 0.02 & $+0.09\%$ & $-20.05\%$ & $-0.45\%$\\
MIMIC-CXR rev & 0.08 & $+0.38\%$ & $-4.66\%$ & $-0.49\%$\\
HAR gyr$\to$bacc & 0.10 & $+0.59\%$ & $-3.32\%$ & $-1.00\%$\\
HAR tacc$\to$bacc & 0.18 & $+0.74\%$ & $-1.05\%$ & $-0.27\%$\\
HAR tacc$\to$gyr & 0.18 & $+0.88\%$ & $-0.49\%$ & $+0.36\%$\\
HAR bacc$\to$gyr & 0.22 & $+1.10\%$ & $-0.09\%$ & $+0.58\%$\\
RAVDESS & 0.16 & $+1.18\%$ & $-2.00\%$ & $-0.89\%$\\
NYU-Depth rev & 0.44 & $+2.88\%$ & $+2.82\%$ & $+2.82\%$\\
VGGSound v$\to$a & 0.37 & $+2.99\%$ & $+2.49\%$ & $+2.68\%$\\
MIMIC-CXR & 0.50 & $+3.28\%$ & $+3.28\%$ & $+3.02\%$\\
VGGSound a$\to$v & 0.51 & $+3.62\%$ & $+3.62\%$ & $+3.45\%$\\
NYU-Depth & 0.52 & $+4.14\%$ & $+4.11\%$ & $+4.11\%$\\
RAVDESS rev & 0.58 & $+4.37\%$ & $+4.19\%$ & $+2.87\%$\\
Parkinsons rev & 0.05 & $+4.59\%$ & $-206.95\%$ & $+0.00\%$\\
Parkinsons & 0.72 & $+7.32\%$ & $+3.96\%$ & $+1.12\%$\\
\midrule
mean & 0.29 & $+2.39\%$ & $-14.40\%$ & $+1.08\%$\\
\bottomrule
\end{tabular}

\caption[All sixteen directions, ordered by the gain at the best
weight]{\textbf{All sixteen directions, ordered by the gain at the best
weight.} Six are worth less than $1\%$ and eight less than $2\%$. The worst
direction under the customary weight is $207$ times worse than the worst under
the rule, but that ratio is carried by one direction, and at the second-worst
it is $22$ times. Main-ridge run, $340$ cells. The final row averages the sixteen
directions equally, which on these cells gives $-14.40\%$ and $+1.08\%$ where
weighting the cells gives $-17.35\%$ and $+0.88\%$.}
\label{tab:directions}
\end{table}

\begin{table}[t]
\centering\footnotesize
\begin{tabular}{llcccc}
\toprule
Axis & Setting & Cells & Best $\lambda$ & KD $\lambda{=}0.5$ & Ours\\
\midrule
teacher & ridge & 84 & $+2.25\%$ & $-17.64\%$ & $+1.06\%$\\
 & grad.\ boosting & 84 & $+1.82\%$ & $-8.71\%$ & $+0.91\%$\\
 & $k$-NN & 84 & $+1.89\%$ & $-13.30\%$ & $+0.92\%$\\
 & random forest & 84 & $+1.97\%$ & $-12.79\%$ & $+0.81\%$\\
 & MLP \emph{(failed fit)} & 84 & $+0.73\%$ & $-132.25\%$ & $+0.03\%$\\
\midrule
student & tiny ($23,148$ params) & 40 & $+4.95\%$ & $-15.48\%$ & $+2.26\%$\\
 & small ($306,739$ params) & 40 & $+4.68\%$ & $-11.79\%$ & $+1.53\%$\\
 & wide ($2,799,820$ params) & 40 & $+5.15\%$ & $-17.12\%$ & $+1.62\%$\\
 & deep ($1,025,177$ params) & 40 & $+5.29\%$ & $-6.61\%$ & $+1.33\%$\\
 & \revision{main run, $512$--$256$ (Table~\ref{tab:policy})} & \revision{120} & \revision{$+5.40\%$} & \revision{$-10.99\%$} & \revision{$+1.27\%$}\\
\midrule
end to end & UCI-HAR, 1D CNN & 96 & $+5.03\%$ & $-21.73\%$ & ---\\
 & RAVDESS, 1D CNN & 8 & $+17.62\%$ & $+14.40\%$ & ---\\
\bottomrule
\end{tabular}

\caption[The same rule across teacher families and student sizes]{\textbf{The same rule across teacher families and student sizes.}
Nothing is re-tuned. The end-to-end rows report the attainable gain and loss
only, which the dash marks, and their HAR splits are not subject-disjoint
(Appendix~\ref{app:setup}), so they bound what is available under a changed
representation rather than isolating the representation. \revision{The main-run row is
the MLP student of Table~\ref{tab:policy}, which has the architecture of the small
student, and the two runs coincide on the settings they share.} The failed MLP teacher is an ordinary configuration whose fit diverged: on its worst cell the teacher's squared error is $153.6$ against the student's $0.95$, where the customary weight costs $-1530\%$ and the rule at worst $-0.78\%$.
}
\label{tab:generality}
\end{table}

\begin{table}[t]
\centering\footnotesize
\begin{tabular}{lcccc}
\toprule
Cells scored & KD $\lambda{=}0.5$ & Ours & Best $\lambda$ & Share of best\\
\midrule
\multicolumn{5}{l}{\emph{ridge student, 340 cells}, 6 datasets}\\
all of them & $-17.35\%$ & $\mathbf{+0.88\%}$ & $+2.26\%$ & 38.9\%\\
drop MIMIC-CXR (the pretraining overlap) & $-20.22\%$ & $\mathbf{+0.81\%}$ & $+2.33\%$ & 34.8\%\\
drop Parkinsons (worst at $\lambda=0.5$) & $-2.84\%$ & $\mathbf{+0.93\%}$ & $+1.62\%$ & 57.7\%\\
worst of all 6 single drops & $-2.84\%$ & $\mathbf{+0.50\%}$ & $+1.62\%$ & 24.1\%\\
\midrule
\multicolumn{5}{l}{\emph{five teacher families, 420 cells}, 6 datasets}\\
all of them & $-36.94\%$ & $\mathbf{+0.74\%}$ & $+1.73\%$ & 43.0\%\\
drop MIMIC-CXR (the pretraining overlap) & $-41.38\%$ & $\mathbf{+0.76\%}$ & $+1.84\%$ & 41.2\%\\
drop Parkinsons (worst at $\lambda=0.5$) & $-28.73\%$ & $\mathbf{+0.87\%}$ & $+1.29\%$ & 66.9\%\\
worst of all 6 single drops & $-18.77\%$ & $\mathbf{+0.54\%}$ & $+1.29\%$ & 33.3\%\\
\bottomrule
\end{tabular}

\caption[Leave one source dataset out]{\textbf{Leave one source dataset out.} A dataset and not a direction:
UCI-HAR's six directions and VGGSound's two leave together with their source.
Our policy stays positive in all twelve fits and $\lambda=0.5$ stays negative in
all twelve. Removing MIMIC-CXR, where a pretraining overlap could not be
resolved exactly, makes the customary weight look \emph{worse}.}
\label{tab:loo}
\end{table}

\subsection{Teacher quality and matched pairs}

Table~\ref{tab:quality} varies only the teacher's quality, and Table~\ref{tab:pairsens} shows that the matched pairs do not depend on the two tolerances that define them.

\begin{table}[t]
\centering\footnotesize
\begin{tabular}{lcccc}
\toprule
Teacher risk $/$ student risk & Settings & Median $\lambda^{*}$ & Range & IQR\\
\midrule
$[0,0.5)$ & 30 & 0.90 & $[0.00,0.90]$ & 0.00\\
$[0.5,0.8)$ & 56 & 0.20 & $[0.00,0.90]$ & 0.50\\
$[0.8,1.0)$ & 66 & 0.40 & $[0.00,0.70]$ & 0.39\\
$[1.0,1.5)$ & 111 & 0.30 & $[0.00,0.50]$ & 0.38\\
$[1.5,\infty)$ & 97 & 0.00 & $[0.00,0.15]$ & 0.05\\
\bottomrule
\end{tabular}

\caption[Vary only the teacher's quality]{\textbf{Vary only the teacher's quality.} Rows band the settings by the
teacher's relative risk. \emph{Range} and \emph{IQR} are of the optimal weight
within each band. Teacher quality does carry information, at Spearman $-0.554$ with the optimal weight, and it does not come close to determining it: knowing the teacher is about a third better than the student leaves the optimal weight anywhere from $0.00$ to $0.90$.
}
\label{tab:quality}
\end{table}

\begin{table}[t]
\centering\footnotesize
\begin{tabular}{lccc}
\toprule
Teacher risk ratios differ by at most & Optimal weights differ by & Pairs & Flip the outcome\\
\midrule
$0.01$ & $\geq0.3$ & 6 & 6/6 (100\%)\\
$0.01$ & $\geq0.4$ & 3 & 3/3 (100\%)\\
$0.02$ & $\geq0.3$ & 16 & 16/16 (100\%)\\
\textbf{$0.02$} & \textbf{$\geq0.4$} & \textbf{9} & \textbf{9/9} (\textbf{100\%})\\
$0.02$ & $\geq0.5$ & 1 & 1/1 (100\%)\\
$0.03$ & $\geq0.3$ & 25 & 25/25 (100\%)\\
$0.03$ & $\geq0.4$ & 12 & 12/12 (100\%)\\
$0.03$ & $\geq0.5$ & 3 & 3/3 (100\%)\\
$0.05$ & $\geq0.3$ & 37 & 36/37 (97\%)\\
$0.05$ & $\geq0.4$ & 16 & 16/16 (100\%)\\
$0.05$ & $\geq0.5$ & 4 & 4/4 (100\%)\\
$0.10$ & $\geq0.3$ & 72 & 71/72 (99\%)\\
$0.10$ & $\geq0.4$ & 30 & 30/30 (100\%)\\
$0.10$ & $\geq0.5$ & 8 & 8/8 (100\%)\\
\bottomrule
\end{tabular}

\caption[The matched pairs do not depend on the thresholds we chose]{\textbf{The matched pairs do not depend on the thresholds we chose.}
Two tolerances define a pair. Across all fourteen settings of the pair of
thresholds, the share that flip the outcome is $97$ to $100\%$, including the
loosest, which admits $72$ pairs rather than nine. These are pairs drawn from
the $72$ seed-averaged units of Figure~\ref{fig:pairs}, not those units
themselves.}
\label{tab:pairsens}
\end{table}

\subsection{The value of the decision}

Three measurements locate it.
At the customary weight the alarm reaches AUC $0.863$ over the $802$ pooled cells, and deleting any one dataset leaves it between $0.830$ and $0.890$.
The alarm holds at every weight on the grid and is sharpest around $\lambda=0.7$ (Table~\ref{tab:alarm}), the regime in which harm is common and being wrong is expensive.
Per dataset it is uneven, RAVDESS sitting at chance and NYU-Depth's $1.000$ resting on six harmed cells, which is why the pooled figure is read through the deletions of Table~\ref{tab:loo} rather than through the six values.
The value is concentrated where the customary weight is catastrophic and there is nothing to gain, which is the association Table~\ref{tab:whyharm} measures.
And Table~\ref{tab:decompose} separates the two contributions, which Appendix~\ref{app:weight} reads in full.
The shrinkage that produces the weight is the plug-in form Proposition~\ref{prop:shrink}(ii) motivates for a fixed oracle $s$, measured against the two hard gates in Table~\ref{tab:gate}.

\begin{table}[t]
\centering\footnotesize
\begin{tabular}{ccccc}
\toprule
$\lambda$ & Settings harmed & AUC of $-\hat G(\lambda)$ & Precision & Recall\\
\midrule
0.1 & 35\% & 0.757 & 63\% & 49\%\\
0.2 & 42\% & 0.798 & 74\% & 57\%\\
0.3 & 49\% & 0.823 & 78\% & 59\%\\
0.5 & 58\% & 0.856 & 84\% & 68\%\\
0.7 & 65\% & 0.870 & 85\% & 79\%\\
0.9 & 76\% & 0.805 & 84\% & 83\%\\
\bottomrule
\end{tabular}

\caption[The alarm at every weight]{\textbf{The alarm at every weight.} One row per candidate weight. AUC
ranks the continuous score $-\hat G(\lambda)$, while precision and recall score
the thresholded alarm $\hat G(\lambda)<0$. The two are different objects, and a
binary score could not reach these AUCs at these recalls. The alarm holds
everywhere and is sharpest at $\lambda=0.7$, in the regime where being wrong is
expensive. By $\lambda=0.9$ three quarters of settings are harmed, so there is
less left to separate even as recall reaches its highest. Across $1{,}229$ run records, including the
teacher-quality sweep and without the deduplication Table~\ref{tab:policy}
applies.}
\label{tab:alarm}
\end{table}

\begin{table}[t]
\centering\footnotesize
\begin{tabular}{llcc}
\toprule
Decision & Weight & Mean & Share of best\\
\midrule
oracle & oracle & $+3.48\%$ & 100\%\\
\textbf{ours} & oracle & $+3.04\%$ & 87\%\\
oracle & \textbf{ours} & $+2.22\%$ & 64\%\\
\textbf{ours} & \textbf{ours} & $+1.49\%$ & 43\%\\
\bottomrule
\end{tabular}

\caption[Which half of the rule costs]{\textbf{Which half of the rule costs.} Swapping one half at a time for
an oracle. The decision is worth $87\%$ of the gain at the best weight and the weight is what
costs. 222 cells, all read under the same unclipped metric. \emph{Decision} is the rule's deployed abstention, not the sign of $\hat A$ alone, and \emph{our weight} is the magnitude it proposes, taken on the positive grid points so that it is defined where the rule abstains. Replacing our weight by the oracle's recovers most of the gap; replacing our decision by the oracle's recovers much less.
}
\label{tab:decompose}
\end{table}

\subsection{The published criteria on the decisions they were built for}

Scored on the decision each was built for rather than ours, the published criteria do work: Ratio 1-2 picks the best of three teachers well above chance while sitting at chance on whether to distill at all (Table~\ref{tab:teacherrank}).
The per-sample reweighting schemes are the same story about a different object, two of them rescued by about fifteen points once the global scale comes from our rule instead of from the fixed $0.5$ (Table~\ref{tab:adaptive}).
Table~\ref{tab:law} is the asymmetry law measured against its own prediction, with no fitted parameter.

\begin{table}[t]
\centering\footnotesize
\begin{tabular}{lccc}
\toprule
Criterion & $\rho$ within direction & Picks best teacher & Usable\\
\midrule
NTDH \citep{ntdh2024} & $+0.113$ & 40\% & 40/48\\
CCH \citep{cch2025} & \multicolumn{2}{c}{constant within a direction} & 0/48\\
Ratio 1-2 \citep{ratio2026} & $+0.475$ & 65\% & 40/48\\
teacher risk (uses test labels) & $+0.510$ & 69\% & 48/48\\
\textbf{ours: $\hat G(0.5)=\hat A-\tfrac14\hat D$} & $+0.656$ & 67\% & 48/48\\
\bottomrule
\end{tabular}

\caption[Each criterion on the decision it was built for]{\textbf{Each criterion on the decision it was built for.} Three teachers
within one direction, trained on $40$, $160$ and $640$ labeled pairs. $\rho$
ranks the three within a direction, \emph{picks best teacher} is how often the
top-ranked one is the best, and \emph{usable} records whether the criterion can
express the choice at all. Ratio 1-2 works here and is at chance on the
distill-or-not decision. CCH cannot express the teacher choice, because it reads
the two modalities and the labels and never the teacher. Our signal does both
jobs from one computation. Chance is $\rho=0$ and 33\% for three candidate teachers per direction.
}
\label{tab:teacherrank}
\end{table}

\begin{table}[t]
\centering\footnotesize
\begin{tabular}{lccc}
\toprule
Per-sample scheme & At a fixed scale $0.5$ & Best scale on the outcome & \textbf{With our scale}\\
\midrule
teacher confidence & $+0.66\%$ & $+1.14\%$ & $\mathbf{+0.47\%}$\\
teacher--student agreement & $+0.30\%$ & $+1.55\%$ & $\mathbf{+0.36\%}$\\
teacher entropy & $-13.89\%$ & $+1.60\%$ & $\mathbf{+0.51\%}$\\
most confident half & $-14.10\%$ & $+1.57\%$ & $\mathbf{+0.54\%}$\\
\midrule
\textbf{no per-sample weighting, our scale} & --- & --- & $\mathbf{+0.97\%}$\\
\bottomrule
\end{tabular}

\caption[Four per-sample reweighting schemes, given our global scale]{\textbf{Four per-sample reweighting schemes, given our global scale.}
Two are rescued outright, by about fifteen points, which is this paper's claim
stated about somebody else's method, since those schemes were wrong about
\emph{how much} to trust rather than about \emph{where}. No scheme reaches our uniform rule once the
scale is right, though they do buy a better tail.
84 cells; the tuned column selects a constant on the outcome, which our column never sees.
}
\label{tab:adaptive}
\end{table}

\begin{table}[t]
\centering\footnotesize
\begin{tabular}{lccc}
\toprule
Predicted $G(\lambda)/G(\lambda^{*})$ & Settings & Predicted (median) & Measured (median)\\
\midrule
$(0,1]$: helps & 662 & $+0.93$ & $+0.97$\\
$(-3,0]$ & 139 & $-1.25$ & $-1.22$\\
$(-15,-3]$ & 19 & $-4.44$ & $-5.66$\\
$(-\infty,-15]$ & 228 & $-15.00$ & $-19.76$\\
\bottomrule
\end{tabular}

\caption[The ordering the law predicts]{\textbf{The ordering the law predicts.} Settings are binned by the
gain Remark~\ref{prop:asym} predicts at the default weight $\lambda=0.5$, read
as a fraction of the gain at $\lambda^{*}_{\mathrm{grid}}$, and the last column
is the fraction measured. Normalizing by the grid optimum rather than
the continuous one makes this an ordering check rather than an exact
evaluation of the law. No fitted parameter.
All 1048 settings, Spearman $0.953$, no free parameter.
}
\label{tab:law}
\end{table}

\subsection{Sensitivity to the bridge penalty}
\label{app:bridge}

The bridge penalty $\rho_b$ is the only constant the rule chooses, and $\hat q$ is the nuisance whose error this sweep can vary directly.
The conditioning argument removes none of the nuisance errors, as Section~\ref{sec:method} and Appendix~\ref{app:weight} both state.
Both are measured on the same sweep, over $144$ cells and five penalties from $1$ to $10{,}000$, at the plug-in weight: the gate and the projection, without the jackknife shrinkage, so that what varies over the sweep is the bridge and not the rest of the rule.

\begin{center}\footnotesize
\begin{tabular}{lccccc}
\toprule
$\rho_b$ & $1$ & $10$ & $100$ & $1{,}000$ & $10{,}000$\\
\midrule
$\hat A\le 0$, the gate fires & $16.0\%$ & $16.0\%$ & $16.7\%$ & $17.4\%$ & $18.1\%$\\
weight $0$, the cell is not distilled & $26.4\%$ & $26.4\%$ & $26.4\%$ & $27.1\%$ & $27.8\%$\\
mean & $+0.911\%$ & $+0.891\%$ & $+0.861\%$ & $+0.708\%$ & $+0.819\%$\\
worst cell & $-3.98\%$ & $-3.98\%$ & $-6.44\%$ & $-6.78\%$ & $-2.83\%$\\
\bottomrule
\end{tabular}

\end{center}

Both rates vary by at most $2.1$ points, three of the $144$ cells change whether they are distilled at all, and the sweep moves the mean by $0.203$ points and leaves it positive at every penalty.
The two rates differ because the gate and the grid abstain separately: $\hat A\le 0$ stops a sixth of the cells, and the projection sends a further tenth to weight zero on its own.
The tail does move, from
$-2.83\%$ to $-6.78\%$, and we report that rather than claiming the worst case
is stable.
The sweep spans bridges from nearly unregularized to nearly constant, so it varies $\hat q$ over a wider range than a single fit would, and the rates stay stable across that range while the worst cell does not.

\subsection{What a validation sweep costs on a fixed linear map}
\label{app:sweepcost}

For the ridge student the weight path is affine, $\hat\theta_\lambda=(1-\lambda)\hat\theta_0+\lambda\hat\theta_1$, so one factorization with two right-hand sides generates every weight on the grid.
The squared-loss validation optimum is then available in closed form as $[\Delta p^{\top}(y_{\mathrm{val}}-p_0)/\|\Delta p\|^{2}]_{[0,1]}$ with $p_0=X_{\mathrm{val}}\hat\theta_0$ and $\Delta p=X_{\mathrm{val}}(\hat\theta_1-\hat\theta_0)$.
It takes $\lambda=0$ when $\Delta p=0$, where every weight gives the same validation loss.
The seven and eight fits in Table~\ref{tab:sweep} are therefore what our implementation runs, not a lower bound, and the rule's advantage on that student is the validation split rather than the compute.
The shortcut does not reach the neural or end-to-end students, whose solution maps are not affine in the targets, nor the pair setting, where the design moves with the weight.

\subsection{The two steps of the policy apart}

Table~\ref{tab:policyfull} separates the gate from the shrinkage on the policy comparison of Table~\ref{tab:policy}, for readers who want the two steps apart.

\subsection{The weight's estimation error}
\label{app:weight}

The estimated weights have a narrower spread than the optimal ones, which we call \emph{compression}, and a compressed $\hat\lambda$ costs less on the decision than on the weight, since the decision needs only the side of the threshold $A/D>\lambda/2$, and a compressed ratio crosses it only where the true ratio is near the threshold or the compression is severe.
Figure~\ref{fig:separation} shows the two populations separating across that threshold at error rates of $38\%$ and $14\%$.
The weight's error is cell-specific, and the one substitution that does reduce it buys almost no risk.
The direct denominator lowers the weight's mean squared error by $11\%$ and moves the mean gain by $0.012$ points.

\paragraph{Where the error comes from.}
Three separable measurements establish that the error is cell-specific.
Averaging the weight over a setting's five seeds removes $7\%$ of its squared error.
Cross-fitting keeps each nuisance out of the samples it is applied to and removes none of their estimation error, in $\hat q$, $\hat m_h$, $\hat b$ or the scalars alike.
Rescaling every weight by the best linear map fitted on the oracle's own answers removes $18\%$, which bounds what an affine recalibration can buy.
A richer one might buy more, but it would have to be fitted on answers a practitioner does not have.
The two-copy estimator gives $\mathbb{E}\hat\sigma_y^{2}=\sigma_y^{2}+\mathrm{bias}(n_{\mathrm f})^{2}$ when the two copies carry the same mean bias, and the product of their biases otherwise, which the lean below reads.

\paragraph{The direct denominator.}
Proposition~\ref{prop:denom} estimates $D$ without that decomposition, and the weight it implies keeps $0.92$ of the oracle's spread against the shipped rule's $0.74$ and ranks with the oracle at $0.52$ against
$0.38$. On the same cells
it returns $+0.890\%$ against the shipped rule's $+0.878\%$. The compression is
real, it is removable, and removing it does not pay.

\paragraph{Which way the estimate leans.}
Where the two copies carry the same mean bias the contamination in $\hat\sigma_y^{2}$ is a squared bias and therefore one-signed.
With unequal biases it is their product and can go either way.
In the one-signed case, held in isolation it enters $\hat A$ and $\hat D$ with the same coefficient, and $\tfrac{d}{dc}\tfrac{A+c}{D+c}=(D-A)/(D+c)^{2}$, so it pulls the ratio toward one: upward where $A<D$, which is where the optimum is interior and where these cells sit.
The observed lean is in that direction, which is consistent with an isolated $\hat\sigma_y^{2}$ perturbation rather than evidence that it causes the lean: the other nuisances move $\hat\sigma_{yt}$, $\hat\delta_{\mathrm{raw}}$ and $\hat\beta$ as well, and their net direction is not fixed by this argument.
Which weight is counted decides what is seen.
On the runs that store the deployed weight, one validation fraction per setting, the clipped proposal $[\hat A/\hat D]_{[0,1]}$
over-distills in $64\%$ of the $642$ cells where it differs from the oracle's
($p=4\times10^{-12}$). After the shrinkage that falls to $52\%$, and the
deployed weight is at $48\%$ of $461$, neither separated from an even split.
The lean is a property of the estimate before shrinkage, and the shrinkage is what removes it, which is the same reading as the failure in Table~\ref{tab:mimic}.
Of the components, $\hat\sigma_y^{2}$ is $\sqrt n$-consistent in simulation against a closed-form truth, and the ratio is not.

\paragraph{The decision against the weight.}
Table~\ref{tab:decompose} separates the decision from the weight by swapping one
half at a time for an oracle. Our decision with an oracle weight reaches $87\%$
of the gain at the best weight, an oracle decision with our weight reaches
$64\%$, and the two together reach $43\%$. Holding our deployed decision fixed, replacing the weight
by the oracle's recovers $78\%$ of the gap that remains. Replacing the decision
first and then the weight attributes $63\%$ to it, so the two are not separable
without choosing an order, and neither isolates compression from the weight's
other errors. In absolute terms we capture $38.9\%$ of that gain,
measured as a mean of relative gains.
Over the $221$ cells where some weight beats the supervised
student, the median recovers $81\%$ of what was available. On the other $119$
there is nothing to recover. The rule abstains on $55$ of them and takes a
positive weight on the remaining $64$, where it costs $1.69\%$ on average and
$6.9\%$ at worst.

\subsection{Reusing the student's labels against a disjoint fold}
\label{app:reuse}

Section~\ref{sec:identity} names the gap between the gain curve at a weight fixed in advance and the risk of a student trained at a weight chosen on its own samples, and nothing in the theory bounds it.
The main ridge run bears on it, because it carries two weights against one grid of trained students, though the two arms differ in more than the reuse.
One weight is cross-fitted on the samples the student trains on, and a second is estimated on a disjoint fold of $400$ labels.
Over the $221$ live cells of that run, the disjoint weight returns
$+2.14\%$ against the own-sample weight's $+1.95\%$, with a worst cell of $-5.01\%$
against $-7.55\%$ and a Wilcoxon $p=0.027$.
Both arms take the weight from the ratio without the shrinkage, so neither is the deployed rule, which returns $+1.84\%$ on the same cells. The two protocols therefore differ
by about a fifth of a point, a twentieth of the $+3.47\%$ the best weight
attains on that population.

Three differences ride along with the reuse: the disjoint arm omits the $\beta$ correction, its scalars are computed against a teacher refitted on that fold, and the extra fold is not paid for out of the student's label budget.
The figure is therefore a comparison of two protocols, not a measurement of the reuse alone, and it does not bound the reuse in either direction.

\revision{%
\paragraph{Holding out labels within the budget.}
Corollary~\ref{cor:split} gives the regret of Proposition~\ref{prop:shrink}(i) exactly for a weight estimated on labels independent of those the student trains on, and at a fixed budget of $n$ labels those labels must come out of the budget.
Table~\ref{tab:split} measures this cost on the sixteen cross-modal directions with $n=50$ to $300$ and ten seeds.
Unlike the disjoint fold above, the estimation set here is paid for out of the student's label budget.
Each split rule takes $20\%$, $33\%$ or $50\%$ of the $n$ labels as the estimation set, estimates the weight on it with the same estimator, and trains the student on the remaining labels as the training set.
The variance factor $T$ uses the inputs of the training set but not its labels, so each split rule satisfies the condition of Corollary~\ref{cor:split} when the estimation and training samples are independent.
A larger estimation set estimates the weight more accurately, and at $50\%$ its error matches the deployed rule's, but the student then trains on half the labels.
On average, each split rule still improves on the supervised student trained on its own training set, but the deployed rule attains a higher gain than every split rule at every budget.
At a fixed label budget, reusing every label therefore yields a higher gain than holding labels out for the guarantee.
}

\begin{table}[!t]
\revision{%
\centering\footnotesize
\setlength{\tabcolsep}{4pt}
\begin{tabular}{lcccccccc}
\toprule
 & \multicolumn{3}{c}{live settings} & \multicolumn{3}{c}{all settings} & Own & Median\\
\cmidrule(lr){2-4}\cmidrule(lr){5-7}
Rule & Mean & Worst dir. & Hurt & Mean & Worst dir. & Hurt & Baseline & $|\hat\lambda-\lambda^{*}|$\\
\midrule
deployed rule & $+2.00\%$ & $-0.04\%$ & 1/16 & $+1.27\%$ & $-0.75\%$ & 5/16 & $+1.27\%$ & $0.114$\\
estimation set, $20\%$ & $+0.57\%$ & $-2.57\%$ & 8/16 & $-0.32\%$ & $-3.51\%$ & 9/16 & $+0.87\%$ & $0.151$\\
estimation set, $33\%$ & $+0.18\%$ & $-4.56\%$ & 9/16 & $-1.23\%$ & $-7.02\%$ & 10/16 & $+1.35\%$ & $0.120$\\
estimation set, $50\%$ & $-1.24\%$ & $-8.09\%$ & 9/16 & $-3.56\%$ & $-13.01\%$ & 10/16 & $+1.58\%$ & $0.113$\\
\bottomrule
\end{tabular}

\caption[Holding out labels within the budget]{\revision{\textbf{Holding out labels within
the budget.} The deployed rule estimates the weight on all $n$ labels and trains
the student on all of them. A split rule estimates the weight on an estimation set
of the stated share of the $n$ labels and trains the student on the rest. Every gain is against the
supervised student trained on all $n$ labels, except \emph{own baseline}, which is
against the supervised student trained on the labels the student trains on. The
live settings are those in which some weight beats the supervised student, and
the weight error is measured against the optimum of the student that each weight
is applied to.}}
\label{tab:split}}
\end{table}

\subsection{The unit of the comparisons}
\label{app:tests}

\paragraph{What a test is over.} The policy comparisons pair two policies on
the same cell and run a Wilcoxon signed-rank test over cells, so the pairing is exact and the alternative is a shift in the paired difference.
The one-sided weight counts use a binomial test instead.
The cell is not an independent draw.
Cells within a direction share the dataset's samples and its train and test split, the two directions of a dataset share its samples, and cells at different label budgets or seeds within one direction share the teacher.
The unit of independence is therefore at most the \emph{dataset}, of which there are six, which is few enough that any interval at that level is wide.
Resampling those six with replacement over $20{,}000$ draws puts the pooled mean at $[+0.29,+2.15]$ for our rule, unchanged to two decimals across seeds, and at $[-65,-4]$ for the customary weight.
Six clusters cannot produce a negative resample once all six are positive, so what the interval adds is its width rather than a test, and the sign is the same information the deletions below carry.

The signed-rank reference distribution assumes the paired differences are independent, and ours are not, so the cell-level $p$-values are diagnostics of how consistent a difference is across cells and not calibrated tests.
We do not rest a claim on one.
Section~\ref{sec:exp-criteria}'s two comparisons against the accuracy threshold read this way, at $p=5.9\times10^{-5}$ against the version bought at $20\%$ of the student's labels and $p=0.075$ against the version tuned on a labeled test set.
Two comparisons carry a leave-one-dataset-out deletion, and the rest have no such check and are read as diagnostics only.
Against the \revision{sweep without refit} the margin survives every deletion but varies widely, from $+0.09$ to $+2.93$ points over the $222$ label-budget cells, while against the refit sweep it changes sign, from $-0.54$ to $+0.26$, which is why no claim rests on that comparison.
Deleting the $84$ cells whose teacher is an MLP leaves the rule at $+0.99\%$ against $-14.09\%$ for $\lambda=0.5$.
Against the customary weight, on the $544$ live pooled cells, the rule stays between
$+1.27\%$ and $+2.04\%$ and the customary weight between $-0.02\%$ and
$-5.25\%$, so each sign survives every deletion. Deletion is a robustness check
and not a calibration either.
Six all-positive clusters give a two-sided sign-flip probability of $2/2^{6}=0.031$, and replicating each cluster ten times would leave every deletion positive while adding no information.
Where the coarser clustering does not support a claim we drop the claim rather than the clustering, which is why Section~\ref{sec:exp-criteria} states the alarm's own accuracy instead of its margin over the accuracy ratio: resampling whole directions puts that margin's interval across zero.

\subsection{A regime withheld after its result was known}
\label{app:withheld}

One regime is not in the main tables and was removed after its result was known, which the sentence in Section~\ref{sec:exp} about dropping nothing does not cover.
We report it here rather than leave the record in the pre-registration ledger alone.

The regime pairs an ImageNet-pretrained ResNet-50 teacher on video with a 1D CNN student on raw audio, with the teacher's targets on the unlabeled pairs.
At $24$
seeds and $72$ cells the rule returned $+2.58\%$ against the customary weight's
$+0.51\%$, separating no pair of policies.
We pre-registered a five-fold increase in seeds, predicting the intervals would tighten around that estimate, and both predictions failed.
At $120$ seeds and
$360$ cells the rule returns $+0.56\%$ against the customary weight's $-0.45\%$,
the seed-clustered interval against never distilling is $[-2.01,+2.95]$ and against the customary weight $[-1.33,+3.15]$, and the rule's worst cell moves from
$-54.66\%$ to $-166.24\%$.

Having separated no pair of policies at either seed count, we scoped the submission to the settings in which the rule is evaluated, after the outcome was known.
What the regime still shows is the stakes rather than the rule. The best
weight attains $+15.42\%$ there and the customary weight's worst cell is
$-100.98\%$. The artifacts are kept.

\subsection{Clipped risk}
\label{app:clipped}

Unclipped squared error lets a handful of catastrophic cells dominate any mean, which is why the main text reports worst-case columns beside every average.
A practitioner would project predictions onto $[0,1]$ instead, a step the identity does not model, so Table~\ref{tab:clipped} repeats the headline comparison under
it. Clipping compresses what there is to gain. The oracle falls from $+2.26\%$ to
$+1.58\%$ on the ridge student and from $+5.40\%$ to $+3.94\%$ on the MLP, while
the customary weight costs more rather than less, $-17.35\%$ to $-18.95\%$ and
$-10.99\%$ to $-14.32\%$. Our arm stays positive on both students.
We report the less favourable metric beside the one the theory matches, because selecting between them after observing which is more favourable would be an instance of the decision this paper is about.

\begin{table}[h]
\centering\footnotesize
\begin{tabular}{llccc}
\toprule
Policy & Student fits & Gain over not distilling & Share of oracle & Directions hurt\\
\midrule
\multicolumn{5}{l}{\emph{ridge student}, 340 cells, clipped squared error}\\
always, $\lambda=0.5$ & 1 & $-18.95\%$ & $-67.6\%$ & 9/16\\
\revision{sweep, without refit} & 7 & $-2.01\%$ & $-77.0\%$ & 10/16\\
sweep, then refit on all $n$ & 8 & $+0.44\%$ & $+67.0\%$ & 9/16\\
\textbf{ours, shrunk} & \textbf{1} & $+0.10\%$ & $+59.0\%$ & 8/16\\
\textbf{ours, then a 3-point sweep} & \textbf{4} & $+0.12\%$ & $+57.6\%$ & 9/16\\
best per cell, grid search & --- & $+1.58\%$ & $+100.0\%$ & 0/16\\
\midrule
\multicolumn{5}{l}{\emph{MLP student}, 120 cells, clipped squared error}\\
always, $\lambda=0.5$ & 1 & $-14.32\%$ & $-61.1\%$ & 8/16\\
\revision{sweep, without refit} & 7 & $-0.77\%$ & $-58.7\%$ & 10/16\\
sweep, then refit on all $n$ & 8 & $+0.94\%$ & $+60.7\%$ & 6/16\\
\textbf{ours, shrunk} & \textbf{1} & $+0.34\%$ & $+46.3\%$ & 4/16\\
\textbf{ours, then a 3-point sweep} & \textbf{4} & $+0.90\%$ & $+60.3\%$ & 6/16\\
best per cell, grid search & --- & $+3.94\%$ & $+100.0\%$ & 0/16\\
\bottomrule
\end{tabular}

\caption[The same comparison under clipped squared error]{\textbf{The same comparison under clipped squared error.} Predictions
projected onto $[0,1]$, the metric a practitioner deploys, which the identity
does not model. \emph{Ours, then a 3-point sweep} is an arm reported only
here: it takes the three grid points nearest the unshrunk $\hat\lambda$,
picks among them on a validation split, and refits on all $n$, at four student
fits. There is less to gain under clipping and the customary weight
costs more, while our arm stays positive on both students. Reported beside the
theory-matched metric rather than in place of it. \emph{Share of oracle} pools
absolute reductions, $\sum(\text{sup}-\text{arm})/\sum(\text{sup}-\text{oracle})$,
so it weights the high-risk directions and is not the ratio of the preceding
column to the oracle's.}
\label{tab:clipped}
\end{table}

\clearpage
\revision{%
\subsection{Prior analyses implemented as policies}
\label{app:cited}

We implement four prior analyses as policies and compare them with our rule in Table~\ref{tab:cited}, in the format of Table~\ref{tab:policy} and on the settings of Table~\ref{tab:split}.
\citet{menon2021} give no rule for choosing the weight, so the teacher-risk gate distills at $\lambda=0.5$ when the teacher has a lower squared risk than the student.
For \citet{das2023understanding}, the policy computes the optimal self-distillation weight of the same student, clipped to $[0,1]$, and applies it to the cross-modal teacher.
This policy tests whether the self-distillation weight remains reliable with the cross-modal teacher, rather than the method of \citet{das2023understanding} in its own setting.
For \citet{borup2021even}, the validation split comes from the student's $n$ labels, and the clipped variant also clips the weight to $[0,1]$, as they suggest, and refits the student on all $n$ labels.
For PPI++, the policy computes its plug-in weight with the student's ridge in place of least squares, and uses it as the distillation weight, clipped to $[0,1]$ as \citet{angelopoulos2023} suggest.
In our implementation, the first two policies use test labels, which gives them an advantage unavailable in practice.

The self-distillation weight of \citet{das2023understanding} is derived for a teacher from the same modality as the student, and it is not reliable with the cross-modal teacher, degrading the student on average and harming many directions even with test labels.
The teacher-risk gate avoids most harm but attains a lower mean gain than our rule, even with test labels.
The validation weight of \citet{borup2021even} uses part of the label budget and degrades the student on average when used directly.
With clipping and a refit on all labels, it attains a mean gain comparable to ours but harms more directions in both the live and all settings.
The PPI++ weight and our rule require neither test labels nor additional fits, and the two trade off gain and harm differently.
The PPI++ weight has a slightly better worst direction, whereas our rule attains a higher mean gain in both settings.
Both avoid most of the harm of the label-blind policy that always distills at $\lambda=0.5$, which is consistent with Theorem~\ref{thm:lower2}.
Overall, the first three policies use test labels or part of the label budget, and in this comparison they are less suited to the cross-modal setting than our rule.
\citet{angelopoulos2023} set the PPI++ weight for statistical inference rather than for distillation.
}

\begin{table}[!htbp]
\revision{%
\centering\footnotesize
\setlength{\tabcolsep}{2.8pt}
\begin{tabular}{llccccccc}
\toprule
 & & & \multicolumn{3}{c}{live settings} & \multicolumn{3}{c}{all settings}\\
\cmidrule(lr){4-6}\cmidrule(lr){7-9}
Policy & Extra labels & Fits & Mean & Worst dir. & Hurt & Mean & Worst dir. & Hurt\\
\midrule
always, $\lambda=0.5$ & none & 1 & $-4.67\%$ & $-192.21\%$ & 5/16 & $-17.07\%$ & $-259.51\%$ & 7/16\\
never distill & none & 1 & $+0.00\%$ & $+0.00\%$ & 0/16 & $+0.00\%$ & $+0.00\%$ & 0/16\\
\revision{teacher-risk gate} & test labels & 2 & $+1.16\%$ & $+0.00\%$ & 0/16 & $+0.68\%$ & $-0.49\%$ & 2/16\\
\revision{self-distillation transfer} & test labels & 2 & $-37.84\%$ & $-1088.24\%$ & 7/16 & $-57.09\%$ & $-915.89\%$ & 7/16\\
\revision{validation weight}, $20\%$ & split of $n$ & 3 & $-0.91\%$ & $-14.34\%$ & 10/16 & $-1.86\%$ & $-8.98\%$ & 10/16\\
\revision{validation weight}, $33\%$ & split of $n$ & 3 & $-0.63\%$ & $-8.03\%$ & 9/16 & $-1.71\%$ & $-5.94\%$ & 9/16\\
\quad clipped and refit, $20\%$ & split of $n$ & 3 & $+2.12\%$ & $-0.29\%$ & 4/16 & $+1.11\%$ & $-1.65\%$ & 9/16\\
\quad clipped and refit, $33\%$ & split of $n$ & 3 & $+2.06\%$ & $-0.18\%$ & 3/16 & $+1.30\%$ & $-0.62\%$ & 8/16\\
\revision{PPI++ weight} & none & 1 & $+1.55\%$ & $+0.00\%$ & 0/16 & $+0.93\%$ & $-0.54\%$ & 5/16\\
\textbf{ours} & none & \textbf{1} & $+2.00\%$ & $-0.04\%$ & 1/16 & $+1.27\%$ & $-0.75\%$ & 5/16\\
best per cell, grid search & test labels & 8 & $+3.74\%$ & $+0.66\%$ & 0/16 & $+2.83\%$ & $+0.14\%$ & 0/16\\
\bottomrule
\end{tabular}

\caption[Prior analyses implemented as policies]{\revision{\textbf{Prior
analyses implemented as policies.} The change in the student's risk under
each policy, in the format of Table~\ref{tab:policy}, on the sixteen cross-modal
directions with $n=50$ to $300$ and ten seeds. The teacher-risk gate, the self-distillation transfer,
the validation weight and the PPI++ weight are adapted from \citet{menon2021},
\citet{das2023understanding}, \citet{borup2021even} and \citet{angelopoulos2023}, respectively. \emph{Extra labels} are the labels a
policy uses beyond the student's $n$ labels, and a \emph{split of $n$} takes its
validation labels out of them. The live settings are those in which some weight
beats the supervised student.}}
\label{tab:cited}}
\end{table}

\clearpage
\revision{%
\subsection{A controlled label-noise study}
\label{app:noise}

\Eqref{eq:kd} predicts how the gain responds to label noise.
Adding independent zero-mean noise to the student's labels alone, while the teacher's outputs and the test labels stay clean, raises $\sigma_y^{2}$ by the noise variance $s^{2}$, summed over the outputs, and leaves $\sigma_{yt}$, $\sigma_t^{2}$, $\beta$, $\delta$ and $T$ unchanged.
Both $A$ and $D$ then rise by $Ts^{2}$, so the gain curve shifts by $Ts^{2}\lambda(2-\lambda)$, with no fitted parameter.
We add Gaussian noise with $c$ times the standard deviation of the labels, for $c\in\{0.5,1,2\}$, on the sixteen cross-modal directions with $n\in\{100,300\}$ and five seeds, and average two noise draws per setting.
For the ridge student, on which the identity is exact, the measured shift matches the predicted shift over all settings, noise levels and weights of the grid, with a least-squares slope through the origin of $1.002$ and $R^{2}=0.997$ (Figure~\ref{fig:noiseshift} in Section~\ref{sec:exp-noise}).
The median ratio of measured to predicted shift is $0.99$, with an interquartile range of $0.87$ to $1.08$.

Table~\ref{tab:noise} in Section~\ref{sec:exp-noise} reports what the added noise does to the weight and the gain.
As the label noise grows, the optimal weight rises and our weight before shrinkage follows it.
The gain of our rule rises with the gain at the best weight.
The MLP student of Table~\ref{tab:policy}, whose weight our rule sets from the ridge proxy (Algorithm~\ref{alg:rulefull}), shows the same trend with $n\in\{250,1000\}$ and three seeds, although the identity is not exact for it.
}

\clearpage
\revision{%
\subsection{Teacher error the student can and cannot represent}
\label{app:teachernoise}

\Eqref{eq:kd} separates two kinds of teacher error that the teacher's risk does not.
Variation in the teacher's outputs that the student's input cannot predict enters $D$ through $\sigma_t^{2}$, at a cost of $\lambda^{2}T\sigma_t^{2}$, which is small when $T$ is small.
A systematic error that the student's input can predict enters through the mean discrepancy $\psi$, and the student fits it almost entirely.
We add both to the teacher's outputs with the same variance per output, $k^{2}$ times the variance of the teacher's outputs for $k\in\{0.5,1\}$.
The first is a draw $e$ of i.i.d.\ Gaussian noise independent of every input, with variance $s^{2}$.
The second is a random linear function $g$ of the student's input, scaled to the same standard deviation.
Each is added with both signs and averaged, which cancels the first-order terms, and Proposition~\ref{prop:cond} then gives the shifts $-\lambda^{2}\|Le\|_{\Sigma}^{2}$ and $-\lambda^{2}\|Lg\|_{\Sigma}^{2}$ exactly.
The first shift has expectation $-\lambda^{2}Ts^{2}$ over the noise, the cost of a teacher residual of variance $s^{2}$ in \eqref{eq:kd}.
The students are the ridge student and the $512$--$256$ MLP trained for $60$ fixed epochs, for which our rule uses the measured variance factor, on fourteen cross-modal directions with $n\in\{250,1000\}$, three seeds and no label noise.

For the ridge student, both measured shifts match these predictions with a slope of $1.000$ and $R^{2}=1.000$.
At $\lambda=0.5$, the systematic error costs a median of $19$ to $20$ times more than the teacher residual of the same variance.
The two perturbations change the teacher's risk by nearly the same amount, so the teacher's risk cannot tell them apart, which is consistent with Theorem~\ref{thm:lower}.
For a nonlinear student such as the MLP, the identity does not give the shifts exactly, but the measured costs follow the same trend.
The systematic error still costs a median of $4.2$ to $4.9$ times more than the teacher residual of the same variance, and more in at least $96\%$ of the settings.
The gap is smaller than for the ridge student, since the network can partly fit noise that a linear student averages out.
Our weight before shrinkage falls further under the systematic error than under the teacher residual in $83\%$ of the ridge settings and in at least $92\%$ of the MLP settings, and the mean gain of our rule stays positive in every arm (Table~\ref{tab:teachernoise}).
}

\begin{table}[!htbp]
\revision{%
\centering\footnotesize
\setlength{\tabcolsep}{4pt}
\begin{tabular}{llccccc}
\toprule
Student & Added to the teacher & Harmed at $\lambda{=}0.5$ & $\lambda{=}0.5$ & Best weight & Our weight & \textbf{Ours}\\
\midrule
ridge & nothing & $52\%$ & $-15.99\%$ & $+2.32\%$ & $0.27$ & $+0.95\%$\\
 & teacher residual & $54\%$ & $-16.84\%$ & $+1.93\%$ & $0.18$ & $+0.70\%$\\
 & systematic error & $91\%$ & $-28.76\%$ & $+1.25\%$ & $0.06$ & $+0.41\%$\\
\midrule
MLP & nothing & $52\%$ & $-12.11\%$ & $+4.88\%$ & $0.40$ & $+2.34\%$\\
 & teacher residual & $62\%$ & $-15.00\%$ & $+3.88\%$ & $0.25$ & $+1.70\%$\\
 & systematic error & $76\%$ & $-26.63\%$ & $+2.88\%$ & $0.10$ & $+0.60\%$\\
\bottomrule
\end{tabular}

\caption[Teacher error the student can and cannot represent]{\revision{\textbf{Teacher
error the student can and cannot represent.} The added variation has the standard
deviation of the teacher's outputs ($k=1$) and is averaged over both signs. Gains are
against the supervised student, \emph{harmed} is the share of settings in which
$\lambda=0.5$ hurts, and our weight is the weight before shrinkage.}}
\label{tab:teachernoise}}
\end{table}

\clearpage
\revision{%
\section{Notation}
\label{app:notation}

The table below lists the main symbols of Sections~\ref{sec:identity} to~\ref{sec:method}, each with its definition and its meaning for the transfer.

\begin{center}\small
\renewcommand{\arraystretch}{1.15}
\begin{tabular}{>{\raggedright\arraybackslash}p{0.13\linewidth}>{\raggedright\arraybackslash}p{0.38\linewidth}>{\raggedright\arraybackslash}p{0.37\linewidth}}
\toprule
Symbol & Definition & Meaning\\
\midrule
\multicolumn{3}{l}{\emph{Data and student}}\\
$X^{a}$, $X^{b}$ & the teacher's and the student's inputs on the $n$ training samples & the two modalities\\
$y$, $t$ & the labels and the teacher's outputs on the training samples & the two targets the student can be trained on\\
$\lambda$ & the weight on the teacher's outputs & $\lambda=0$ trains on labels alone, $\lambda=1$ on teacher outputs alone\\
$L$ & the student's linear solution map, $\hat\theta_\lambda=L((1-\lambda)y+\lambda t)$ & how the student turns targets into a fit\\
$\theta^{*}$, $\Sigma$ & the best linear predictor on the student's input, and the second moment of the test input & the target of the student and the metric of its risk\\
\midrule
\multicolumn{3}{l}{\emph{Decomposition and gain}}\\
$m_y$, $u_y$ & $m_y=\mathbb{E}[y]$ given $X^{b}$, and the label residual $u_y=y-m_y$ & the part of the label the student's input can predict, and the rest\\
$q$, $u_t$ & $q=\mathbb{E}[t\mid X^{b}]$, and the teacher residual $u_t=t-q$ & the part of the teacher's output the student's input can predict, and the rest\\
$h$, $m_h$ & $h=y-t$, and its mean $m_h=m_y-q$ & the label--teacher difference and its predictable part\\
$\sigma_y^{2}$, $\sigma_t^{2}$, $\sigma_{yt}$ & the per-sample variances of $u_y$ and $u_t$, and their covariance & label noise, teacher noise for the student, and how much the teacher repeats the label noise\\
$K$, $T$ & $K=L^{\top}\Sigma L$ and $T=\operatorname{tr}(K)$ & how much of the noise in its targets the student fits\\
$b$ & $b=Lm_y-\theta^{*}$ & the bias of the student trained on labels alone\\
$\psi$ & $\psi=Lm_h$ & the teacher's systematic error as the student learns it\\
$\delta$, $\delta_{\mathrm{raw}}$ & $\delta=\psi^{\top}\Sigma\psi$, and $\delta_{\mathrm{raw}}=n^{-1}\|m_h\|_{2}^{2}$ & the size of that error, after and before the student's filter\\
$\beta$ & $\beta=b^{\top}\Sigma\psi$ & whether that error offsets or enlarges the student's own bias\\
$R(\lambda)$, $G(\lambda)$, $R_0$ & the expected risk at $\lambda$, the gain $G(\lambda)=R(0)-R(\lambda)$, and the supervised excess risk & what distilling at $\lambda$ is worth against labels alone\\
$A$, $D$ & the coefficients of $G(\lambda)=2\lambda A-\lambda^{2}D$ in Proposition~\ref{prop:cond}, which take the form of \eqref{eq:kd} under per-sample moments & the benefit and the cost of distilling\\
$\lambda^{*}$ & $\lambda^{*}=[A/D]_{[0,1]}$ & the optimal weight\\
\midrule
\multicolumn{3}{l}{\emph{Estimation}}\\
$X_u$, $t_u$ & the unlabeled pairs and the teacher's outputs on them & data the rule uses besides the $n$ labels\\
$\hat q$, $\rho_b$ & the ridge of $t_u$ on $X_u$, and its penalty & the bridge that estimates $q$\\
$\hat A$, $\hat D$, $\hat\lambda$ & the estimates of $A$ and $D$, and $\hat\lambda=[\hat A/\hat D]_{[0,1]}$ & the plug-in weight, before shrinkage\\
$\hat s$ & the jackknife shrinkage factor of Algorithm~\ref{alg:rule} & how far the rule shrinks the plug-in weight\\
$\hat G(\lambda)$ & $\hat G(\lambda)=2\lambda\hat A-\lambda^{2}\hat D$ & the estimated gain, whose sign is the alarm\\
\bottomrule
\end{tabular}
\end{center}
}

\end{document}